\documentclass{article} 
\usepackage{iclr2027_conference,times}

\usepackage{amsmath,amsfonts,bm}
\usepackage{amssymb}

\usepackage{enumitem}
\usepackage{graphicx}

\usepackage{amsthm} 
\theoremstyle{plain}
\newtheorem{theorem}{Theorem}
\newtheorem{corollary}{Corollary}
\newtheorem{lemma}{Lemma}
\newtheorem{proposition}{Proposition}
\newtheorem{remark}{Remark}

\usepackage{xcolor}
\definecolor{purple}{RGB}{128, 0, 128}

\def\eqref#1{Eq.~(\ref{#1})}

\def\1{\bm{1}}

\DeclareMathAlphabet{\mathsfit}{\encodingdefault}{\sfdefault}{m}{sl}
\SetMathAlphabet{\mathsfit}{bold}{\encodingdefault}{\sfdefault}{bx}{n}

\newcommand{\E}{\mathbb{E}}

\usepackage{hyperref}
\usepackage{url}

\title{Beyond Stability: Attention-to-MLP \\ Interaction in Infinite-Depth Transformers}

\author{Zihan Yao  \\
School of Computing\\
DePaul University\\
\texttt{zyao8@depaul.edu} \\
\And
Ruoyu Wu \\
Department of Mathematics \\
Iowa State University \\
\texttt{ruoyu@iastate.edu} \\
\And
Tianxiang Gao \thanks{Corresponding author.}\\
School of Computing \\
DePaul University \\
\texttt{tgao9@depaul.edu}
}

\iclrfinalcopy 
\begin{document}

\maketitle

\begin{abstract}
Standard Transformer blocks pass the attention output to the MLP. However, we find that the depth scaling used to stabilize residual accumulation can make this interaction \emph{vanish} as depth increases, even though the architecture remains computationally sequential. We study this effect under Depth-$\mu$P and CompleteP residual scalings at initialization and during training (one gradient-descent update). By jointly controlling representation moments and weight-reuse responses, we identify sufficient stability conditions under which the interaction coefficient can remain order one independently of residual scaling. As a result, the accumulated interaction can remain order one as depth increases. By contrast, under the standard tied choice, the accumulated interaction decays as $O(L^{-1/2})$ for Depth-$\mu$P and $O(L^{-1})$ for CompleteP, where $L$ is the model depth. Consistent with this analysis, experiments support the predicted depth trends and show that suitable independent coefficients can retain interaction and improve learning over the tied baseline. However, we also observe that the performance gains are sensitive to the interaction coefficient. This leads us to explore input-dependent gates that adapt the interaction strength during training. In our comparisons, these adaptive gates indeed further improve performance, with signed SiLU and linear gates outperforming positive-only sigmoid gates. These findings motivate separating the interaction coefficient from residual scaling, enabling a model design choice between retaining interaction when beneficial for representation learning and using explicitly parallel blocks for concurrent computation.
\end{abstract}

\section{Introduction}
\label{sec:introduction}

Recent advances in deep learning have been driven largely by scaling Transformers \citep{vaswani2017attention} along two architectural axes: \textit{width} and \textit{depth}. Studies of width scaling show that neural-network parameterization determines whether training exhibits lazy or rich learning as the width tends to infinity \citep{chizat2019lazy,jacot2018neural,yang2021feature}. The maximal-update parameterization ($\mu$P), for example, maintains order-one feature updates in the infinite-width limit for fixed-depth networks and enables hyperparameter (HP) transfer from narrow to wide Transformers \citep{yang2021feature,yang2021tuning}. Rich learning at fixed depth, however, does not guarantee rich learning as depth increases. In particular, some residual scalings introduced for stability\footnote{By \emph{stability}, we mean that the scale of the residual stream remains uniformly bounded across layers as network depth increases.} can suppress higher-order parameter updates, making learning lazy with respect to a subset of parameters \citep{bordelon2024infinite,dey2025completep}. Depth scaling therefore matters not only for stability but also for whether a learning mechanism survives.

Building on this perspective, we study a distinct effect of depth scaling that is particularly relevant to Transformers whose blocks contain separate attention and MLP sublayers, namely its influence on the \emph{within-block attention-to-MLP interaction}. In the standard sequential structure, the attention output is added to the residual representation before entering the MLP \citep{vaswani2017attention}. To control accumulation across a depth-$L$ Transformer, Depth-$\mu$P and CompleteP use residual multipliers $L^{-1/2}$ and $L^{-1}$, respectively \citep{yang2024depth,dey2025completep}. However, these multipliers also reduce the attention contribution to the MLP input. We show that the resulting within-block interaction vanishes with depth under both scalings. The block then behaves as if attention and MLP were \textit{parallel}, even though the computation remains sequential. This differs from true parallel blocks, which can achieve competitive performance with greater training efficiency \citep{chowdhery2023palm}. The tied sequential block instead pays the sequential computation cost but loses both the interaction benefit and the parallelism benefit. This raises two questions: 
\begin{quote}
\emph{How can we preserve within-block interaction in the large-depth limit while maintaining stable training? Does preserving it improve learning?}
\end{quote}

We address these questions by separating the interaction coefficient from the residual multipliers:
\begin{equation}
\begin{aligned}
X_{\ell+1}
= X_\ell+a_L\mathcal A_\ell(X_\ell)
   +b_L\mathcal M_\ell(H_\ell),
   \qquad
H_\ell= X_\ell+c_L\mathcal A_\ell(X_\ell),
\end{aligned}
\label{eq:intro-residual-block}
\end{equation}
where $X_\ell$ is the residual-stream representation entering block $\ell$, and $\mathcal A_\ell$ and $\mathcal M_\ell$ are its attention and MLP maps. Here $a_L$ and $b_L$ control residual accumulation, while $c_L$ governs how much attention contributes to the MLP input. The standard sequential choice ties these scales together ($c_L=a_L$). Our analysis shows that this tying is not required for stability: both the initialization analysis and the formal one-update analysis, subject to appropriate learning-rate conditions, permit $c_L=\Theta(1)$. Setting $c_L=\Theta(1)$ thereby removes the additional decay factor induced by the tied choice, allowing the accumulated interaction to remain order one under both residual scalings. 

We next test whether preserving this interaction improves learning. We compare independent interaction coefficients against the tied baseline and find improved performance across models of varying depth. We also find that these gains are sensitive to the choice of $c_L$: the best coefficient varies across depth and training. This leads us to explore input-dependent gates that adapt the interaction coefficient during training. In our tests, adapting the interaction coefficient further improves performance. Signed SiLU and linear gates outperform positive-only sigmoid gates, which suggests that both the sign and the magnitude of the interaction matter.

Our contributions are summarized as follows:
\begin{itemize}[leftmargin=*]
    \item \textbf{Stability at initialization and after one update.}
    We establish sufficient conditions for stability at initialization and, through a formal mean-field analysis, derive additional learning-rate conditions for stability after one parameter update. 
    Both sets of conditions allow $c_L=\Theta(1)$.
    For causal attention, the initialization condition is also necessary under standard nondegeneracy assumptions on the inputs and activations; see Appendix~\ref{app:initialization} for the precise statement.

    \item \textbf{Quantitative bounds on accumulated interaction.}
    We derive accumulated-interaction bounds at initialization and after one update. Under Depth-$\mu$P with $c_L=a_L$, the accumulated interaction decays as $O(L^{-1/2})$ both at initialization and after one update. Under CompleteP, it decays as $O(L^{-3/2})$ at initialization and $O(L^{-1})$ after one update. By contrast, setting $c_L=\Theta(1)$ independently of $a_L$ removes these decay factors, permitting order-one interaction in both cases.

    \item \textbf{Empirical evaluation of within-block interaction.} We test the predicted depth scalings and compare fixed and input-dependent interaction coefficients. Independent coefficients improve over the tied baseline, while adaptive gates improve further. Signed SiLU and linear gates outperform the positive-only sigmoid gate, suggesting that allowing attention to reinforce and oppose the MLP input improves learning. Interestingly, sigmoid coefficients increasingly concentrate near zero in deeper blocks and later in training, whereas signed gates retain both positive and negative values across depth, enabling richer modulation of the attention contribution to the MLP input.
\end{itemize}

\section{Related Work}
\label{sec:related-work}

\paragraph{Width and depth parameterization.}
Under $\mu$P, feature updates remain order-one in the infinite-width limit, and HPs transfer across width \citep{yang2021feature,yang2021tuning}. Depth-$\mu$P extends this analysis to depth by scaling residual branches by $L^{-1/2}$, yielding a stable infinite-depth limit with feature diversity and depthwise HP transfer for one-layer residual blocks \citep{yang2024depth}. It also identifies limitations when a residual block contains multiple layers, as in Transformers. CompleteP instead uses $L^{-1}$ residual scaling together with corresponding parameter and optimizer scalings, showing that HP transfer alone does not prevent lazy learning with respect to subsets of parameters \citep{dey2025completep}. In contrast, our question is distinct from whether parameter updates remain non-lazy. We quantify the accumulated effect of the attention output on the subsequent MLP and show that this interaction can vanish under both depth scalings even when the parameterization supports stable and active feature learning.

\paragraph{Mean-field feature-learning dynamics.}
Classical mean-field theory provides nonlinear feature-learning limits for two-layer neural networks, with rigorous descriptions of the training dynamics and convergence guarantees under suitable assumptions \citep{mei2018mean,chizat2018global}. Extending such feature-learning limits to deep architectures is more subtle. Tensor Programs provide a rigorous framework for infinite-width feature learning in finite-depth networks and form the theoretical basis of $\mu$P \citep{yang2021feature}; its extension to Depth-$\mu$P further establishes an infinite-depth limit for one-layer residual networks \citep{yang2024depth}. Complementary work based on dynamical mean-field theory (DMFT) studies depthwise scaling in residual networks and various limits of Transformers through covariance kernels and response functions \citep{bordelon2024depthwise,bordelon2024infinite}. Our width-limit derivation follows the TP frameworks, whereas the subsequent depth analysis directly controls representation moments and weight-reuse responses for the Transformer interaction studied here. This yields stability conditions and accumulated-interaction bounds without treating the DMFT description itself as the basis of our theoretical guarantees.

\paragraph{Residual pathways and gating.}
Several works modify residual propagation across layers. ReZero and
LayerScale introduce learned residual multipliers
\citep{bachlechner2021rezero,touvron2021going}, while
Hyper-Connections and mHC generalize residual pathways across multiple
streams \citep{zhu2025hyper,xie2025mhc}. Attention Residuals replaces
fixed residual accumulation with input-dependent aggregation over
preceding layers \citep{team2026attention}. These methods primarily
change how information is propagated across depth. Our focus is instead
the within-block attention-to-MLP interaction and how depth scaling
affects it. Relatedly, \citep{qiu2026gated} introduce gates within the attention module, whereas our gates control only how much
attention enters the subsequent MLP while leaving its residual
contribution unchanged. Thus, we separate within-block interaction
strength from the residual scaling that governs accumulation across
depth.

\section{Setup and Interaction Measure}
\label{sec:preliminaries}

\paragraph{Theoretical setup.}
To isolate the effect of depth scaling on attention-to-MLP interaction, we analyze a depth-$L$, width-$n$ Transformer with single-head attention and no normalization. This simplified model retains the sequential attention--MLP structure of each Transformer block, which is the mechanism we study, while removing architectural details that would otherwise obscure the analysis. Our experiments return to standard multi-head Transformers with normalization.

Let $X_\ell\in\mathbb R^{T\times n}$ denote the residual-stream
representation entering layer $\ell$, with fixed sequence length $T$. The attention and MLP maps in \eqref{eq:intro-residual-block} are
\begin{align}
    \mathcal A_\ell(X)
    =
    \operatorname{softmax}\!\left(
        Q_\ell K_\ell^\top/n
    \right)V_\ell,
    \qquad
    \mathcal M_\ell(H)
    =
    \phi(HW_{1,\ell}^\top)W_{2,\ell}^\top,
    \label{eq:theoretical-maps}
\end{align}
where $Q_\ell=XW_{Q,\ell}^\top$, $K_\ell=XW_{K,\ell}^\top$,
and $V_\ell=XW_{V,\ell}^\top$. The softmax is applied rowwise, and the activation function $\phi$ is applied elementwise. Following $\mu$P, we use $1/n$ attention-logit
scaling \citep{yang2021feature}, initialize all hidden weight entries independently as $\mathcal N(0,n^{-1})$. For simplicity, we absorb the attention output projection into the value map and omit all bias terms. We defer details of the embedding and readout parameterizations and the backward adjoints to Sections~\ref{app:init-setup} and~\ref{app:train-setup}.

\paragraph{Within-block interaction.}
To isolate the effect of the current attention output on the subsequent MLP, we compare the MLP outputs with and without this contribution while holding the residual input and MLP parameters fixed. We define the
\emph{within-block attention-to-MLP interaction} as
\begin{align}
    \mathcal I_\ell(X)
    :=
    \mathcal M_\ell\!\left(
        X+c_L\mathcal A_\ell(X)
    \right)
    -
    \mathcal M_\ell(X).
    \label{eq:within-block-interaction}
\end{align}
Thus, $\mathcal I_\ell(X)$ measures the change in the MLP output induced by the current attention output. 

A small interaction within each block need not vanish after
accumulation across depth. To quantify its accumulated contribution, we sum the residual updates and obtain the exact decomposition
\begin{align}
    X_L
    &=
    X_0
    +a_L\sum_{\ell=0}^{L-1}\mathcal A_\ell(X_\ell)
    +b_L\sum_{\ell=0}^{L-1}\mathcal M_\ell(X_\ell)
    +b_L\sum_{\ell=0}^{L-1}\mathcal I_\ell(X_\ell).
    \label{eq:accumulated-interaction-decomposition}
\end{align}
The final term is the \emph{accumulated interaction}, which is the central quantity studied in this paper.\footnote{This is a within-block comparison at fixed residual input and parameters, not a comparison between two separately propagated networks.}

We first characterize stable depth scaling and accumulated interaction at initialization. We then analyze the first gradient-descent (GD) update as a tractable model for training-time behavior. This is the first point at which learning-induced corrections appear, allowing us to isolate their local and accumulated scaling with depth and learning rate. The main analysis considers GD; Appendix~\ref{app:train-adam-signsgd}
discusses the corresponding scaling intuition for Adam
\citep{kingma2015adam} through a signSGD approximation
\citep{bernstein2018signsgd}. Finally, the experiments test
whether separating $c_L$ from the outer residual multipliers improves learning in standard Transformers.

\section{Interaction at Initialization}
\label{sec:initialization-analysis}

In this section, we analyze the initialized Transformers. In particular, we first characterize the depth scaling required for stable representations at initialization and then quantify how the same scaling affects the accumulated attention-to-MLP interaction. The key distinction is that stability only requires the interaction coefficient $c_L$ to remain bounded, but does not force it to vanish with depth.

\paragraph{Stable depth scaling.}

At initialization, each weight matrix is centered, so the attention and MLP residual increments are conditionally centered, and their cross terms vanish in expectation. Stability can therefore be measured by the second moments of the residual stream, which accumulate across $L$ layers at scale $L(a_L^2+b_L^2)$. Additionally, the MLP input
$H_\ell=X_\ell+c_L\mathcal A_\ell(X_\ell)$ has bounded second moment only if $c_L\mathcal A_\ell(X_\ell)$ does, which requires $c_L=O(1)$. These are the required stability conditions, and the following proposition makes this intuition precise.

\begin{proposition}[Initialization stability]
\label{prop:init-stability-main}
Assume a bounded input $\sup_{n\ge1} \frac{1}{nT}\mathbb E\|X_0\|_F^2 <\infty$, and let $\phi$ be Lipschitz continuous. If $c_L=O(1)$ and
\begin{align}
    L(a_L^2+b_L^2)=O(1),
    \label{eq:init-stability-main}
\end{align}
then
\begin{align}
    \sup_{L\ge1}\sup_{n\ge1}
    \sup_{0\le \ell\le L}
    \left(
        \frac{1}{nT}
        \mathbb E\|X_\ell\|_F^2
    \right)
    <\infty.
    \label{eq:init-uniform-stability-main}
\end{align}
\end{proposition}

\begin{remark}
\label{rem:cL-not-required}
Proposition~\ref{prop:init-stability-main} shows that $a_L$ and $b_L$ control depthwise accumulation along the residual stream, whereas $c_L$ governs only the attention contribution to the MLP input. Stability does not require $c_L\to 0$; $c_L=\Theta(1)$ remains admissible under stable residual scaling. Standard Transformers instead tie $c_L=a_L$, forcing
it to decay with depth. We show below that this tying is what causes the accumulated interaction to vanish, and that $c_L=\Theta(1)$ preserves it
while maintaining stability.
\end{remark}

The sufficient condition in Proposition~\ref{prop:init-stability-main} is also necessary under causal attention and mild nondegeneracy assumptions on the input and activation. These assumptions are satisfied by standard language-model inputs and commonly used activations. Therefore, the stable depth scaling identified above is sharp within the bounded-$c_L$ regime and does not require $c_L\to0$. A detailed discussion of the nondegeneracy assumptions, their verification, and the proof is deferred to Appendix~\ref{app:initialization}.

\begin{theorem}[Necessary and sufficient initialization stability]
\label{thm:init-stability-iff}
Assume causal self-attention and the input and activation
nondegeneracy conditions in Appendix~\ref{app:init-necessity}.
If $c_L=O(1)$, then the uniform initialization stability in
\eqref{eq:init-uniform-stability-main} holds if and only if the
depth-scaling condition \eqref{eq:init-stability-main} holds.
Equivalently, for $a_L=L^{-\alpha}$ and $b_L=L^{-\beta}$,
stability holds if and only if $\alpha,\beta\geq\frac12$.
\end{theorem}

\paragraph{Accumulated interaction.}
Stable representations alone do not determine whether the within-block interaction survives as depth increases. For intuition, a first-order Taylor expansion gives 
\begin{align}
    \mathcal I_\ell(X)
    \approx c_L D\mathcal M_\ell(X)[\mathcal A_\ell(X)],
\end{align}
where $D\mathcal M_\ell(X)[\cdot]$ denotes the directional derivative of $\mathcal{M}_{\ell}$ at $X$. Therefore, the per-layer interaction is proportional to $c_L$. By \eqref{eq:accumulated-interaction-decomposition},  its accumulated contribution is controlled jointly by the residual multiplier $b_L$ and the interaction coefficient $c_L$. Whether the interaction survives therefore depends on its depth scaling and requires separate analysis.

\begin{theorem}[Accumulated interaction at initialization]
\label{thm:init-interaction-scaling}
Under the assumptions of
Proposition~\ref{prop:init-stability-main},
\begin{align}
    \sup_{n\geq1}
    \left(
        \frac1{nT}
        \E\left\|
            b_L\sum_{\ell=0}^{L-1}\mathcal I_\ell(X_\ell)
        \right\|_F^2
    \right)^{1/2}
    =
    O\!\left(
        \sqrt{L}\,b_L c_L
    \right).
    \label{eq:init-interaction-scaling}
\end{align}
\end{theorem}
The factor $\sqrt L$ in \eqref{eq:init-interaction-scaling} arises from second-moment accumulation across depth. Although $\mathcal I_\ell(X_\ell)$ depends on the preceding residual trajectory, the current-layer MLP output weight $W_{2,\ell}$ is independent and centered, so cross-layer interaction terms vanish in expectation. The squared magnitudes therefore add across the $L$ blocks, giving a factor $L$ in the second moment and hence $\sqrt L$ in the root-mean-square interaction magnitude. The complete proof is deferred to Appendix~\ref{app:initialization}.

For $a_L=b_L=L^{-\alpha}$, Theorem~\ref{thm:init-interaction-scaling} gives an accumulated interaction of $O(L^{\frac12-\alpha}c_L)$. Under the standard tied choice $c_L=a_L=L^{-\alpha}$, this reduces to $O(L^{\frac12-2\alpha})$, which vanishes for every stable $\alpha\geq \frac12$ allowed by Proposition~\ref{prop:init-stability-main}. Thus, tying the interaction coefficient to the residual multiplier contributes an additional factor $L^{-\alpha}$, forcing the accumulated interaction to vanish at initialization across all stable power-law residual scalings.

Choosing $c_L=\Theta(1)$ removes this additional decay while remaining compatible with initialization stability. With $L^{-1/2}$ residual scaling, the accumulated interaction can remain $O(1)$; with $L^{-1}$ scaling, it is $O(L^{-1/2})$ and therefore vanishes at initialization. This latter decay arises because the initialized interaction contributions are centered: their second moments accumulate at scale $Lb_L^2$, yielding a root-mean-square magnitude $\sqrt{L} b_L=L^{-1/2}$. After a parameter update, however, learning introduces response and learning corrections that need not obey the same centered accumulation. We examine these contributions next through the first gradient-descent update. Table~\ref{tab:interaction-scaling} summarizes the initialization rates and the corresponding one-update rates derived below.

\begin{table}[t]
\centering
\caption{
Accumulated-interaction scaling at initialization and after one gradient update. The effective learning-rate coefficient $\eta_c>0$ is fixed independently of width and depth.
}

\label{tab:interaction-scaling}
\begin{tabular}{l c|cc|cc}
\hline
& & \multicolumn{2}{c|}{Initialization}
& \multicolumn{2}{c}{After one update} \\
Scaling
& $\eta_L$
& $c_L=a_L$
& $c_L=\Theta(1)$
& $c_L=a_L$
& $c_L=\Theta(1)$ \\
\hline
Depth-$\mu$P: $L^{-1/2}$
& $\eta_c$
& $O(L^{-1/2})$
& $O(1)$
& $O((1+\eta_c)L^{-1/2})$
& $O(1+\eta_c)$ \\

CompleteP: $L^{-1}$
& $\eta_c L$
& $O(L^{-3/2})$
& $O(L^{-1/2})$
& $O(L^{-3/2}+\eta_c L^{-1})$
& $O(L^{-1/2}+\eta_c)$ \\
\hline
\end{tabular}
\end{table}

\vspace{-0.5em}
\section{Interaction after One Parameter Update}
\label{sec:training-analysis}

At initialization, conditional centering controls residual accumulation and within-block interaction. After a parameter update, however, the weights become coupled to the forward features and backward adjoints that generated their gradients, introducing additional response and learning terms. Using Tensor Programs, we derive the infinite-width learning dynamics of these terms and then analyze stability and accumulated interaction after one gradient-descent update as depth increases.

\vspace{-0.5em}
\paragraph{Mean-field learning dynamics.}
The key step in deriving the mean-field description is to characterize the learned linear maps in the attention and MLP sublayers together with their induced backward fields. These are the only components that directly contain trainable hidden weights; attention mixing, elementwise nonlinearities, and residual additions then couple the resulting fields deterministically. For $\theta\in\{Q,K,V,U,M\}$, write
\begin{equation}
    Y_{\theta,\ell}^k
    =Z_{\theta,\ell}^kW_{\theta,\ell}^{k\top},
    \qquad
    \delta Z_{\theta,\ell}^k
    =\delta Y_{\theta,\ell}^kW_{\theta,\ell}^k.
    \label{eq:linear-field-maps-main}
\end{equation}
Here $Z_{\theta,\ell}^k$ is the input to the linear map, while
$\delta Y_{\theta,\ell}^k$ and $\delta Z_{\theta,\ell}^k$ are its scaled output and input adjoints. For example, the query, key, and value projections all take $Z_{\theta,\ell}^k=X_\ell^k$. As introduced in Section~\ref{app:train-setup}, we relabel $W_{U,\ell}:=W_{1,\ell}$ and $W_{M,\ell}:=W_{2,\ell}$ to align the weight names with their associated fields. Thus $U_\ell$ is the preactivation with input $H_{\ell}$, and $M_\ell$ is the MLP output with input $\Phi_\ell:=\phi(U_{\ell})$.

To simplify the presentation, all hidden matrices share the same learning rate $\eta_L$ with gradient update
\begin{equation}
    W_{\theta,\ell}^{k+1}
    =W_{\theta,\ell}^k
     -\eta_L\nabla_{W_{\theta,\ell}}\mathcal L^k.
\end{equation}
The embedding, readout, loss, and scaled-adjoint
definitions are given in
Appendix~\ref{app:train-setup}--\ref{app:train-gradients}.

Substituting the parameter updates into the forward and backward equations yields a Tensor Program, as established in Proposition~\ref{prop:app-train-tp-convergence}. The TP's Master Theorem then characterizes the infinite-width limit through jointly constructed mean-field variables. We use a bar to denote the mean-field variable associated with a typical width coordinate of the corresponding finite-width quantity. Thus, $\bar y_{\theta,\ell}^k\in\mathbb R^T$ corresponds to a typical width coordinate of $Y_{\theta,\ell}^k$, viewed jointly across the $T$ tokens. Applying the TP limiting rules gives the following representation for the learned linear fields.

\begin{proposition}[Mean-field learning dynamics]
\label{prop:mean-field-learning-main}
Fix the depth $L$ and training horizon $K$. Under the assumptions of
Proposition~\ref{prop:app-train-tp-convergence}, for every
$\theta\in\{Q,K,V,U,M\}$, $0\leq \ell<L$, and $0\leq k\leq K$,
\begin{align}
    \bar y_{\theta,\ell}^k
    &=\xi_{\theta,\ell}^k
      +\sum_{s<k}
       \left[
          R_{z_\theta,\zeta_\theta,\ell}^{k,s}
          -\eta_L\rho_{\theta,L}\bar C_{z_\theta,\ell}^{k,s}
       \right]\delta\bar y_{\theta,\ell}^s,
    \label{eq:linear-field-forward-main}\\
    \delta\bar z_{\theta,\ell}^k
    &=\zeta_{\theta,\ell}^k
      +\sum_{s\leq k}
       R_{\delta y_\theta,\xi_\theta,\ell}^{k,s}
       \bar z_{\theta,\ell}^s
      -\eta_L\rho_{\theta,L}\sum_{s<k}
       \bar C_{\delta y_\theta,\ell}^{k,s}
       \bar z_{\theta,\ell}^s.
    \label{eq:linear-field-backward-main}
\end{align}
where $\rho_{\theta,L}$ are the residual multipliers. Here $\bar C_{z_\theta,\ell}^{k,s}=\mathbb E[\bar z_{\theta,\ell}^k\bar z_{\theta,\ell}^{s\top}]$ and $\bar C_{\delta y_\theta,\ell}^{k,s}=\mathbb E[\delta\bar y_{\theta,\ell}^k\delta\bar y_{\theta,\ell}^{s\top}]$ are uncentered moment kernels. The Gaussian components $(\xi_{\theta,\ell}^k, \zeta_{\theta,\ell}^k)$ are jointly centered
and satisfy
\begin{equation}
    \mathbb E[
    \xi_{\theta,\ell}^k
    \xi_{\theta,\ell}^{s\top}]
    =\bar C_{z_\theta,\ell}^{k,s},
    \qquad
    \mathbb E[
    \zeta_{\theta,\ell}^k
    \zeta_{\theta,\ell}^{s\top}]
    =\bar C_{\delta y_\theta,\ell}^{k,s}.
    \label{eq:linear-field-Gaussian-covariances-main}
\end{equation}
Gaussian families associated with distinct initialized matrices or opposite
multiplication orientations are independent. The response matrices are
defined by
\begin{equation}
R_{z_\theta,\zeta_\theta,\ell}^{k,s}
:=
\mathbb E[
D_{\zeta_{\theta,\ell}^s}
\bar z_{\theta,\ell}^k],
\quad s<k;
\qquad
R_{\delta y_\theta,\xi_\theta,\ell}^{k,s}
:=
\mathbb E[
D_{\xi_{\theta,\ell}^s}
\delta\bar y_{\theta,\ell}^k],
\quad s\leq k,
\end{equation}
and vanish outside the indicated ranges.
\end{proposition}

\begin{proof}[Proof sketch]
The full derivation is given in
Appendix~\ref{app:train-mean-field}. Proposition~\ref{prop:app-train-tp-convergence} first casts the complete forward--backward training computation as a Tensor Program and establishes
its joint infinite-width limit via its Master Theorem. Applying the \textnormal{ZHat}/\textnormal{ZDot}
rules to reused initialized weights, together with the empirical-average
rule for the accumulated parameter updates, yields the generic linear-field
representation of Lemma~\ref{lem:app-train-generic-linear-mf}. Specializing
that representation to $\eta_\theta=\eta_L$ gives
\eqref{eq:linear-field-forward-main}--\eqref{eq:linear-field-backward-main}.
\end{proof}

The representation in \eqref{eq:linear-field-forward-main}--\eqref{eq:linear-field-backward-main} decomposes each learned linear field into three distinct components: a Gaussian term capturing the contribution of the initialized weight matrix, with cross-step correlations preserved via \eqref{eq:linear-field-Gaussian-covariances-main}; a response term accounting for the dependence introduced by reusing initialized weight matrices across forward and backward orientations; and a direct learning correction resulting from accumulated parameter updates, governed by the scaling factor $\eta_L\rho_{\theta,L}$. Causally, while the backward response term may depend on the current forward evaluation ($s\leq k$), the direct learning correction strictly reflects earlier parameter updates ($s<k$).

The learned linear fields close the forward dynamics through
\begin{align}
\bar P_\ell^k
&=\operatorname{softmax}\!\left(
\mathbb E[\bar q_\ell^k\bar k_\ell^{k\top}]
\right),
&\bar a_\ell^k&=\bar P_\ell^k\bar v_\ell^k,
&\bar h_\ell^k&=\bar x_\ell^k+c_L\bar a_\ell^k,
\nonumber\\
\bar\phi_\ell^k
&=\phi(\bar u_\ell^k),
&\bar x_{\ell+1}^k
&=\bar x_\ell^k+a_L\bar a_\ell^k+b_L\bar m_\ell^k.
\label{eq:residual-mean-field-main}
\end{align}
Together with the backward, embedding, and readout relations, these equations
define the joint Transformer dynamics; the full system is given in Proposition~\ref{prop:app-train-joint-transformer-limit}. We next specialize to the first parameter update and derive conditions under which the representation moments and responses remain jointly controlled as depth increases.

\vspace{-0.5em}
\paragraph{Joint stability of representations and responses.}
Setting $k=1$ and increasing depth yields the local learning coefficients $\eta_La_L$ and $\eta_Lb_L$ in Equation~\eqref{eq:linear-field-forward-main}. Their contributions to the residual stream acquire another residual multiplier, producing
the accumulated scales $L\eta_La_L^2$ and $L\eta_Lb_L^2$. Thus, the field moments and responses must be controlled jointly as each enters the other's recursion.

We use the primary response
$R_\ell^1:=\mathbb E[D_{\delta\bar x_\ell^0}\bar x_\ell^1]$
with the fixed-law derivative defined in
\eqref{eq:app-train-second-forward-primary-response-def}.
Lemma~\ref{lem:app-train-second-forward-response-closure} derives its
recursion and expresses the remaining one-update responses through it.

\begin{proposition}[Joint mean-field stability after one update]
\label{prop:one-update-stability-main}
Assume the setup of Proposition~\ref{prop:mean-field-learning-main}, $c_L=O(1)$, and
$L(a_L^2+b_L^2)=O(1)$. Suppose the embedding and readout learning-rate
coefficients are bounded independently of depth. If
\begin{equation}
    \eta_L(a_L+b_L)=O(1),
    \qquad
    L\eta_L(a_L^2+b_L^2)=O(1),
    \label{eq:one-update-learning-conditions}
\end{equation}
then
\begin{equation}
    \sup_{L\geq1}\max_{0\leq\ell\leq L}
    \left[
        \frac1T\mathbb E\|\bar x_\ell^1\|_2^2
        +\|R_\ell^1\|_{\mathrm{op}}^2
    \right]<\infty.
    \label{eq:one-update-uniform-stability-main}
\end{equation}
All internal updated forward fields have uniformly bounded second
moments as well.
\end{proposition}

The two conditions in \eqref{eq:one-update-learning-conditions} control the local correction to each learned linear field and its accumulation across depth, respectively. For $a_L=b_L=L^{-\alpha}$, they reduce to
\begin{equation}
\alpha\geq\tfrac12,
\qquad
\eta_L\lesssim\min\{L^\alpha,L^{2\alpha-1}\}.
\label{eq:one-update-common-rate-main}
\end{equation}
Hence, with a depth-independent effective learning-rate coefficient $\eta_c>0$, the choices
$\eta_L=\eta_c$ for $\alpha=1/2$ and
$\eta_L=\eta_cL$ for $\alpha=1$ are admissible hidden-weight learning rates. These conditions are sufficient for depth stability after one parameter update and, as at initialization in Proposition~\ref{prop:init-stability-main}, remain compatible with an independent interaction coefficient $c_L=\Theta(1)$.

\vspace{-0.5em}
\paragraph{Accumulated interaction.}
Let $\bar{\mathcal I}_\ell^1\in\mathbb R^T$ denote the representative interaction from \eqref{eq:within-block-interaction} after one parameter update. To isolate the effect of attention on the MLP, we compare the MLP evaluated at the full input $\bar h_\ell^1=\bar x_\ell^1+c_L\bar a_\ell^1$ with the same MLP evaluated after removing the attention contribution, so that its input is just $\bar x_\ell^1$. The two evaluations therefore use the same updated MLP weights and residual representation and differ only by $c_L\bar a_\ell^1$. Lemma~\ref{lem:app-train-one-update-interaction-representation}
places them in the same Tensor Program and decomposes the resulting
interaction into Gaussian, response, and learning components.

\begin{theorem}[Accumulated mean-field interaction after one update]
\label{thm:one-update-interaction-main}
Under the assumptions of Proposition~\ref{prop:one-update-stability-main}, let
$a_L=b_L=L^{-\alpha}$ with $\alpha\geq1/2$. Then
\begin{align}
    \left(
        \frac1T\mathbb E\left\|
            b_L\sum_{\ell=0}^{L-1}\bar{\mathcal I}_\ell^1
        \right\|_2^2
    \right)^{1/2}
    =
    O\!\left(
        c_L
        \left[
            L^{\frac12-\alpha}
            +\eta_L L^{1-2\alpha}
        \right]
    \right).
    \label{eq:one-update-interaction-main}
\end{align}
\end{theorem}
The two terms in \eqref{eq:one-update-interaction-main} have different origins. The first, $O(c_L L^{\frac12-\alpha})$, comes from the Gaussian component. These interaction terms are orthogonal across layers in the mean-field construction, so their second moments add over depth and give the same $\sqrt{L}$ accumulation as at initialization. The second, $O(c_L \eta_L L^{1-2\alpha})$, arises from the response and learning corrections introduced by the parameter update. Their accumulation is controlled using the joint stability bound in Proposition~\ref{prop:one-update-stability-main}. The complete derivation is given in Appendix~\ref{app:training-analysis}.

Table~\ref{tab:interaction-scaling} compares the accumulated-interaction bounds at initialization and after one parameter update. The tied choice $c_L=a_L$ introduces an additional decay factor and can force the interaction magnitude to vanish. By contrast, an independent $c_L=\Theta(1)$ remains compatible with the sufficient stability conditions and can preserve an $O(1)$ interaction after learning. In particular, under $L^{-1}$ residual scaling, the initialization bound is
$O(L^{-1/2})$, whereas after one update it becomes
$O(L^{-1/2}+\eta_c)$. Thus, even when the initialized interaction vanishes, training can generate a non-vanishing interaction if its coefficient is decoupled from the residual multiplier. The same conclusion holds under Adam, with only the scaling constants changing; see Appendix~\ref{app:train-adam-signsgd}. The experiments next examine whether preserving this interaction improves learning over longer training runs.

\newcommand{\empiricalperformancepanel}[2]{%
    \begin{minipage}[t]{0.46\textwidth}
        \centering
        \IfFileExists{#1}{%
            \includegraphics[width=\linewidth,height=0.15\textheight,keepaspectratio]{#1}%
        }{%
            \fbox{\parbox[c][0.11\textheight][c]{0.9\linewidth}{%
                \centering\small Placeholder for #2 plot}}%
        }%
        \par\vspace{2pt}
        \small #2
    \end{minipage}%
}

\section{Empirical Studies}
\label{sec:experiments}
In the previous sections, our theoretical analysis shows that stable
residual scaling allows an independent interaction coefficient
$c_L=\Theta(1)$ as depth increases, while the standard tied choice causes the accumulated within-block interaction to vanish. In this section, we empirically examine whether this decay appears in standard Transformers, whether retaining the interaction improves learning, and how different fixed and adaptive choices of the interaction coefficient affect
performance.

\begin{figure*}[t]
    \centering
    \begin{minipage}[t]{0.46\textwidth}
        \centering
        \includegraphics[width=\linewidth]{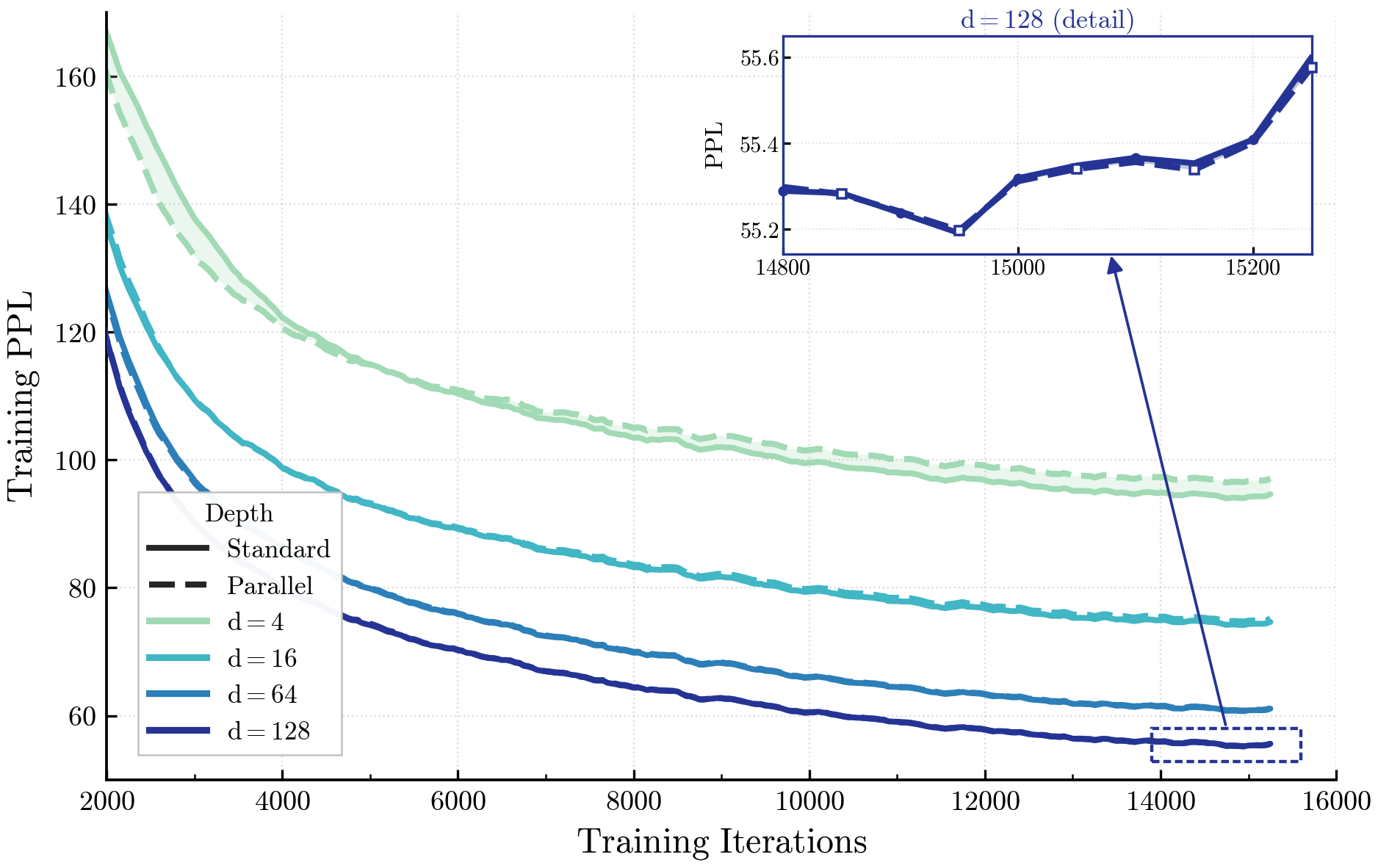}
        \par\vspace{2pt}
        \small (a) Training
    \end{minipage}
    \hfill
    \begin{minipage}[t]{0.46\textwidth}
        \centering
        \includegraphics[width=\linewidth]{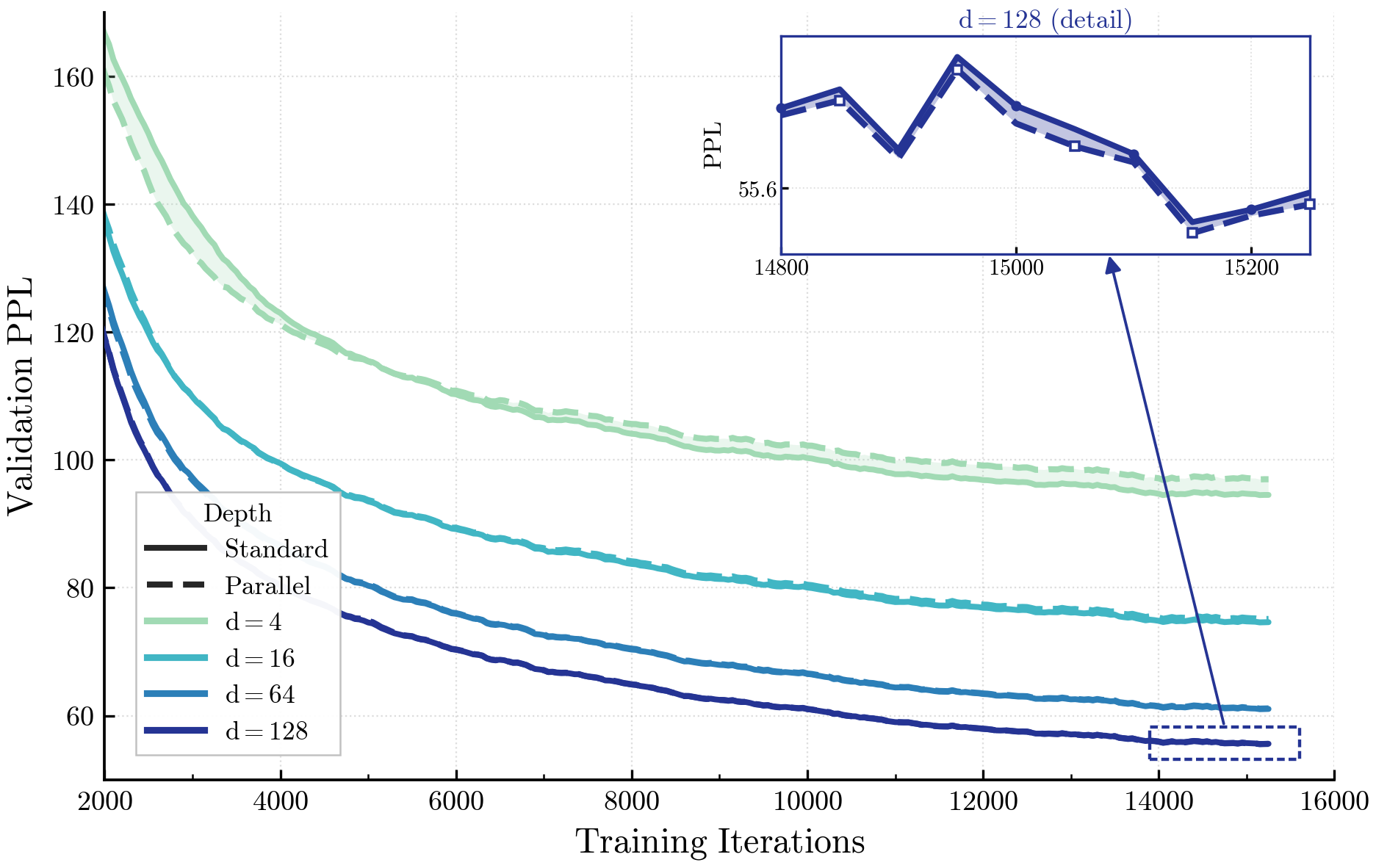}
        \par\vspace{2pt}
        \small (b) Validation
    \end{minipage}
    \caption{
        \textbf{Tied sequential versus parallel blocks.}
        The tied--parallel gap narrows with depth in both training and
        C4-en validation. Curves show means over two random seeds.
    }
    \label{fig:tied-parallel-performance}
\end{figure*}

\begin{figure*}[t]
    \centering
    \begin{minipage}[t]{0.46\textwidth}
        \centering
        \includegraphics[width=\linewidth]{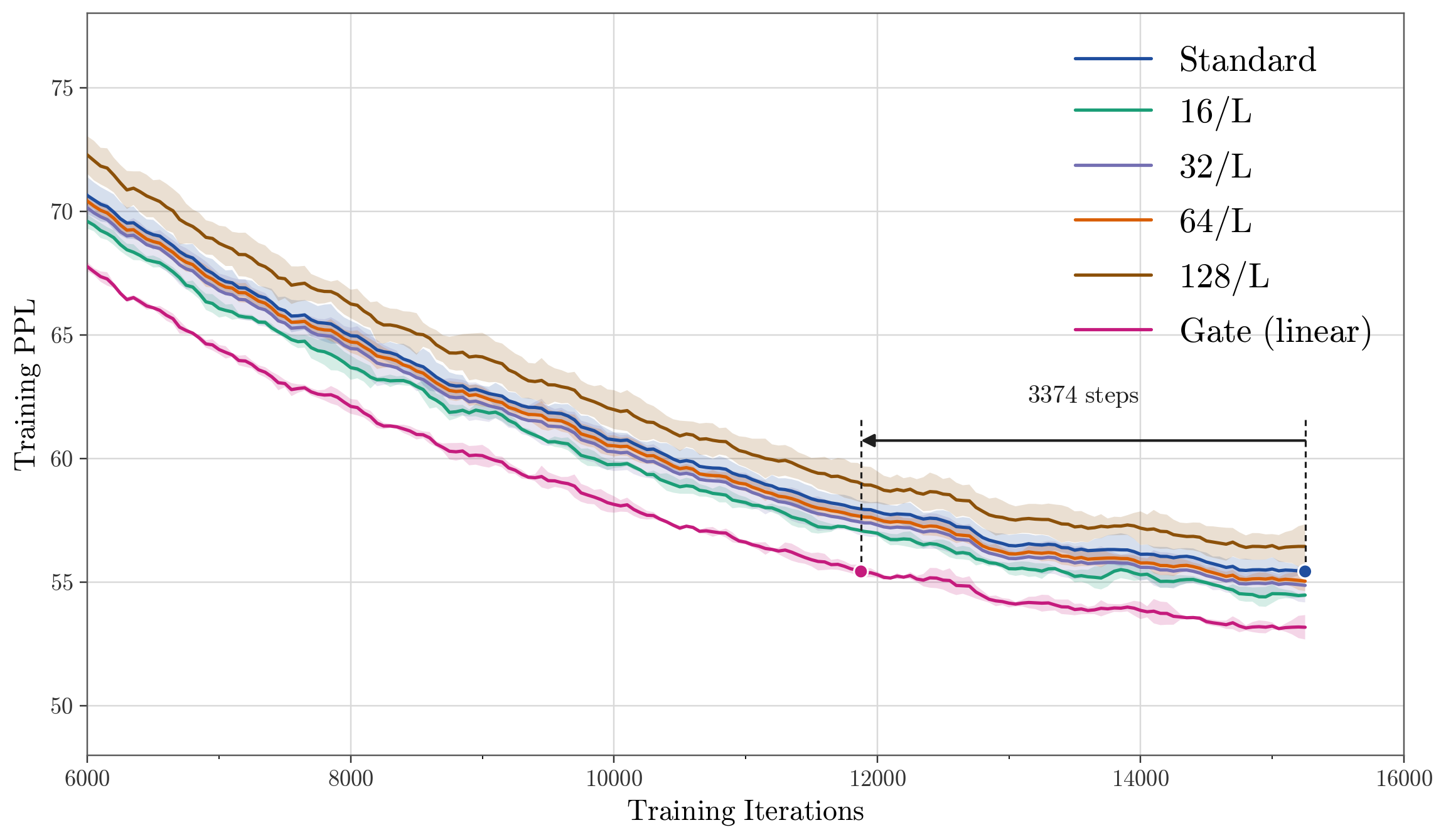}
        \par\vspace{2pt}
        \small (a) Training
    \end{minipage}
    \hfill
    \begin{minipage}[t]{0.46\textwidth}
        \centering
        \includegraphics[width=\linewidth]{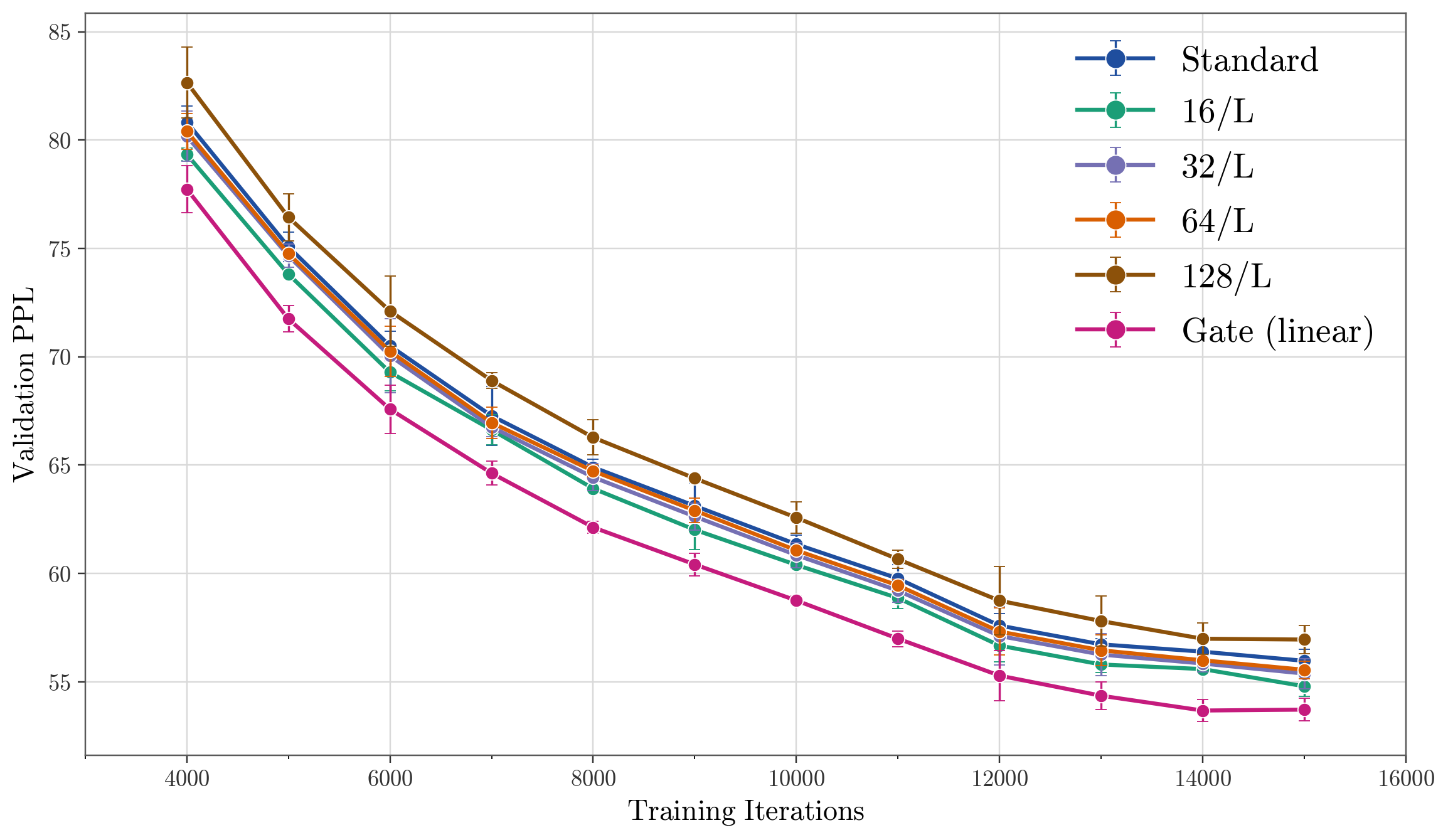}
        \par\vspace{2pt}
        \small (b) Validation
    \end{minipage}
    \caption{
        \textbf{Fixed interaction coefficients at depth $L=128$.}
        Suitable independent coefficients outperform the tied baseline,
        with gains depending on interaction strength.
    }
    \label{fig:fixed-interaction-performance}
\end{figure*}

\begin{figure*}[t]
    \centering
    \begin{minipage}[t]{0.46\textwidth}
        \centering
        \includegraphics[width=\linewidth]{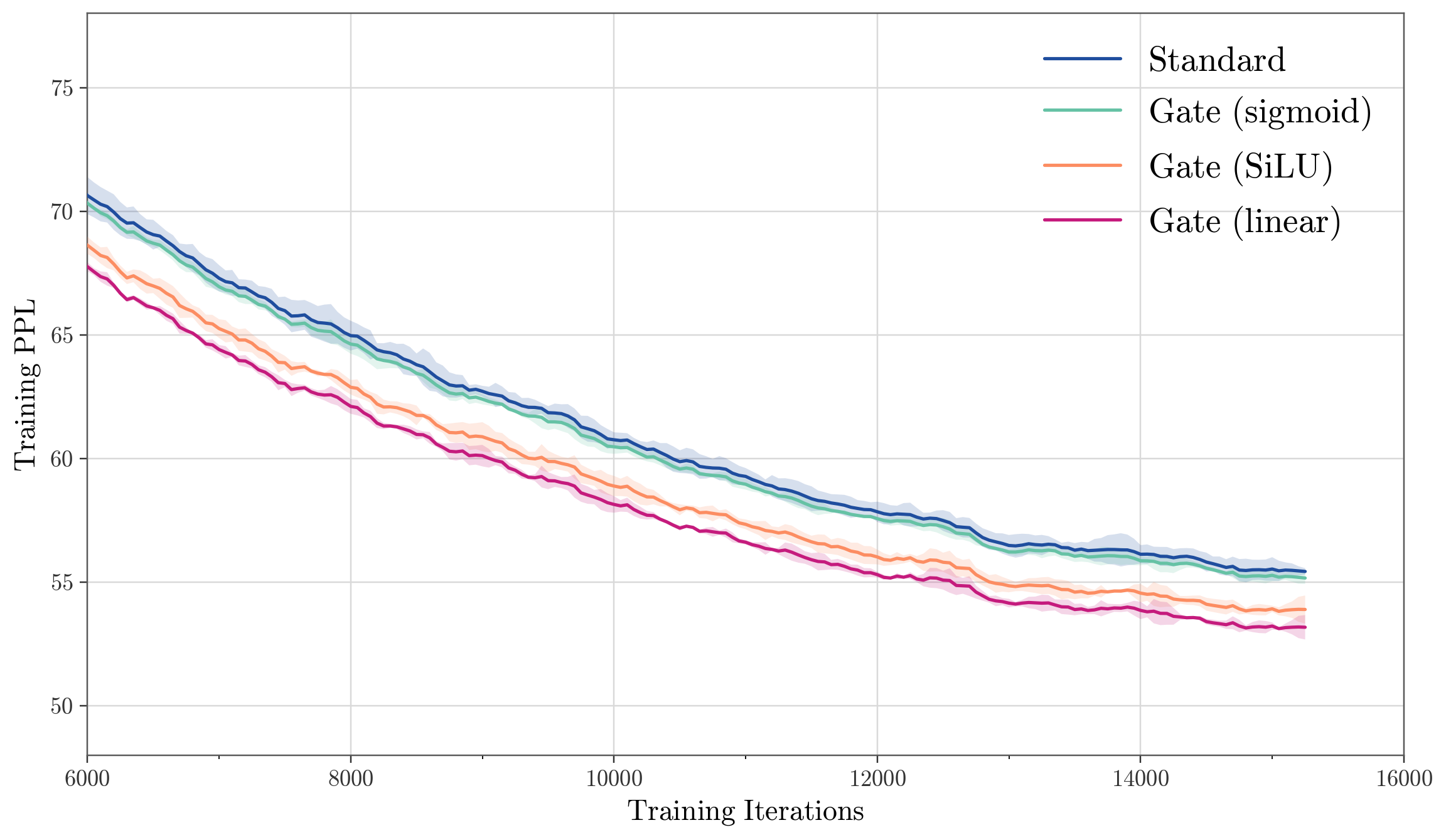}
        \par\vspace{2pt}
        \small (a) Training
    \end{minipage}
    \hfill
    \begin{minipage}[t]{0.46\textwidth}
        \centering
        \includegraphics[width=\linewidth]{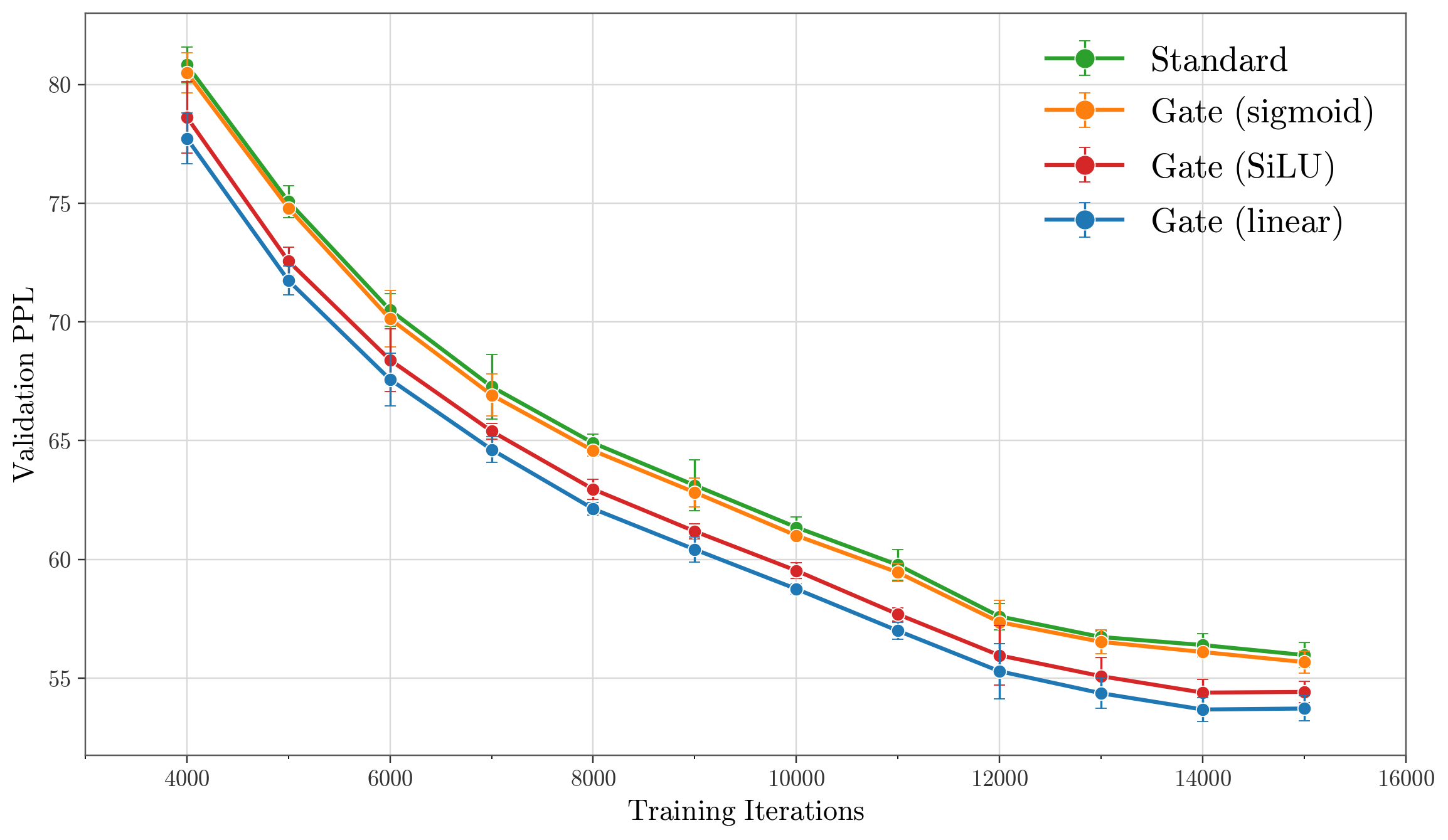}
        \par\vspace{2pt}
        \small (b) Validation
    \end{minipage}
    \caption{
        \textbf{Adaptive attention-to-MLP interaction.}
        The signed SiLU and linear gates improve training and C4-en
        validation performance over the tied baseline and the sigmoid
        gate in the reported comparison. Curves show means over three
        random seeds.
    }
    \label{fig:adaptive-interaction-performance}
\end{figure*}

\paragraph{Experimental setup.}
All experiments use standard dense Transformers with multi-head self-attention and pre-norm, rather than the simplified model used in our theoretical analysis. We primarily follow the experimental setup of \citep{dey2025completep} and compare interaction variants under both Depth-$\mu$P and CompleteP residual scalings. We train models with depths $L\in\{4,16,64,128\}$ and widths $n\in\{128,256,384\}$ on the English subset of the open-source C4 corpus \citep{dodge2021documenting} using AdamW. Each model is trained on $1\text{B}$ tokens, and we evaluate on the full C4-en validation split. For each depth, width, and residual parameterization, all variants share the same backbone, optimization setup, and data budget. The main text reports results at width $n=128$. The training and validation curves in Figures~\ref{fig:tied-parallel-performance}--\ref{fig:adaptive-interaction-performance} show means over random seeds at matched checkpoints. Appendix~\ref{app:experimental-details} provides full experimental details and additional results at widths $n\in\{256,384\}$.

\begin{figure*}[t]
    \centering

    \begin{minipage}[t]{0.32\textwidth}
        \centering
        \includegraphics[width=\linewidth]{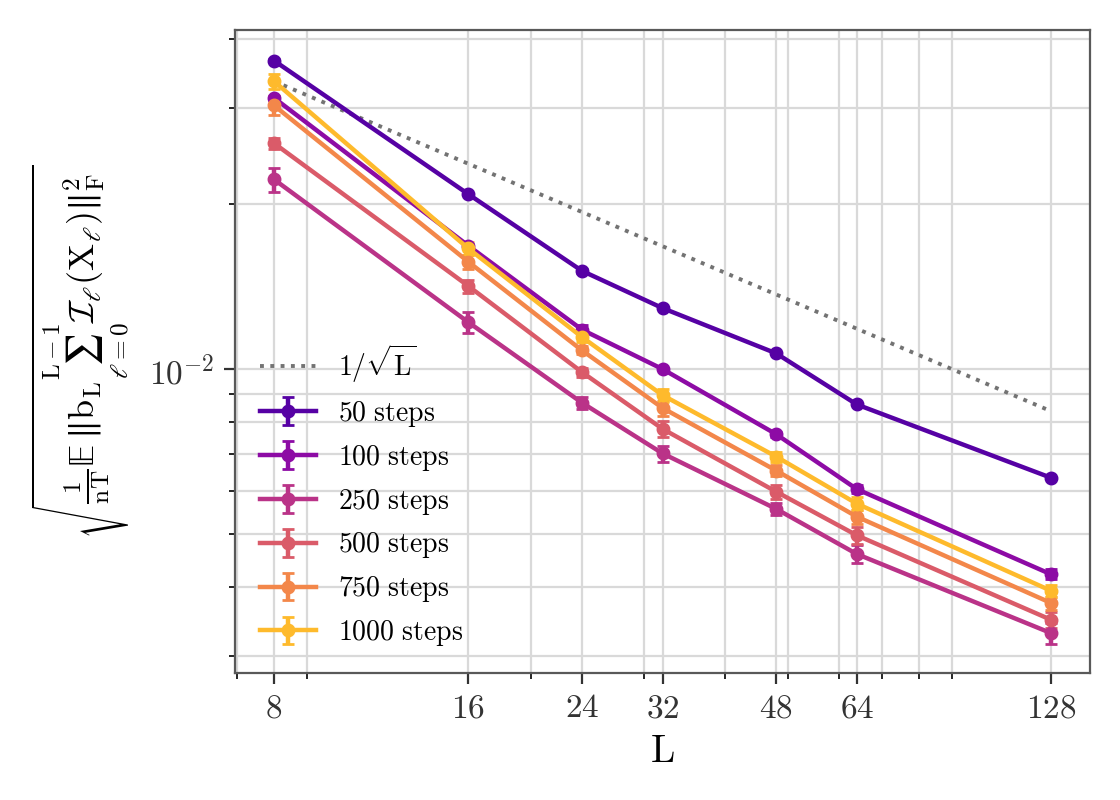}
        \small (a) Depth-$\mu$P, tied interaction.
    \end{minipage}
    \hfill
    \begin{minipage}[t]{0.32\textwidth}
        \centering
        \includegraphics[width=\linewidth]{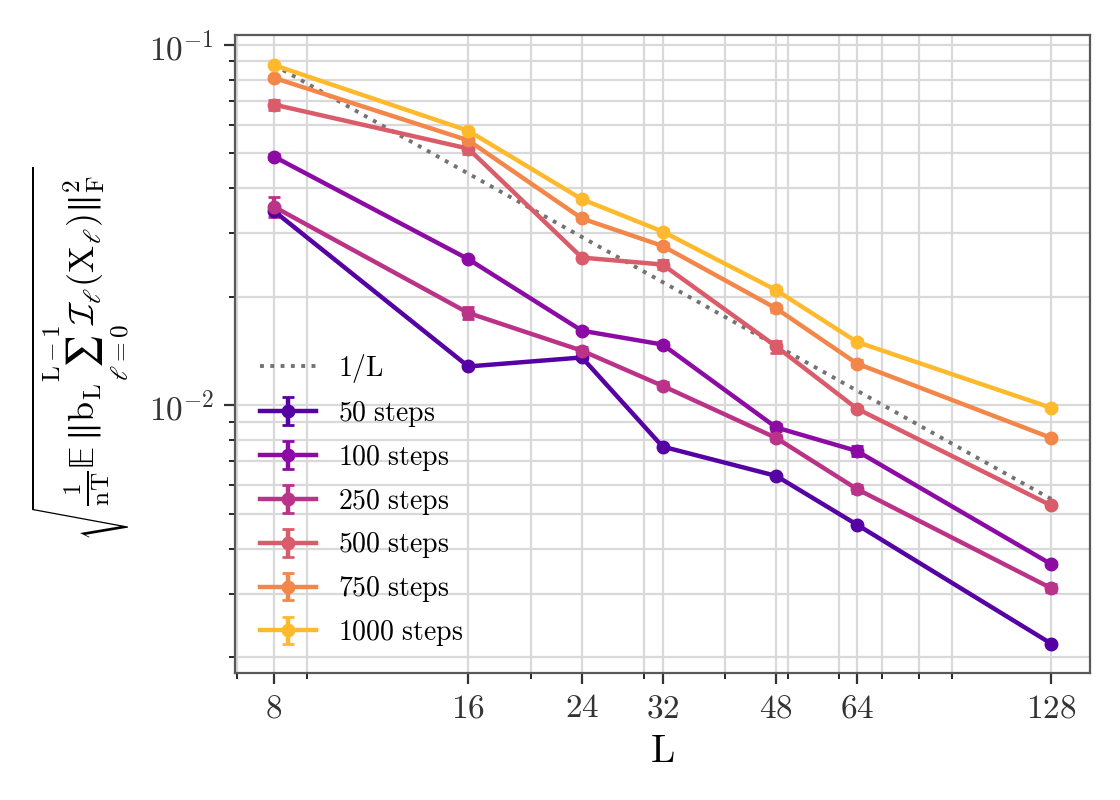}
        \small (b) CompleteP, tied interaction.
    \end{minipage}
    \hfill
    \begin{minipage}[t]{0.32\textwidth}
        \centering
        \includegraphics[width=\linewidth]{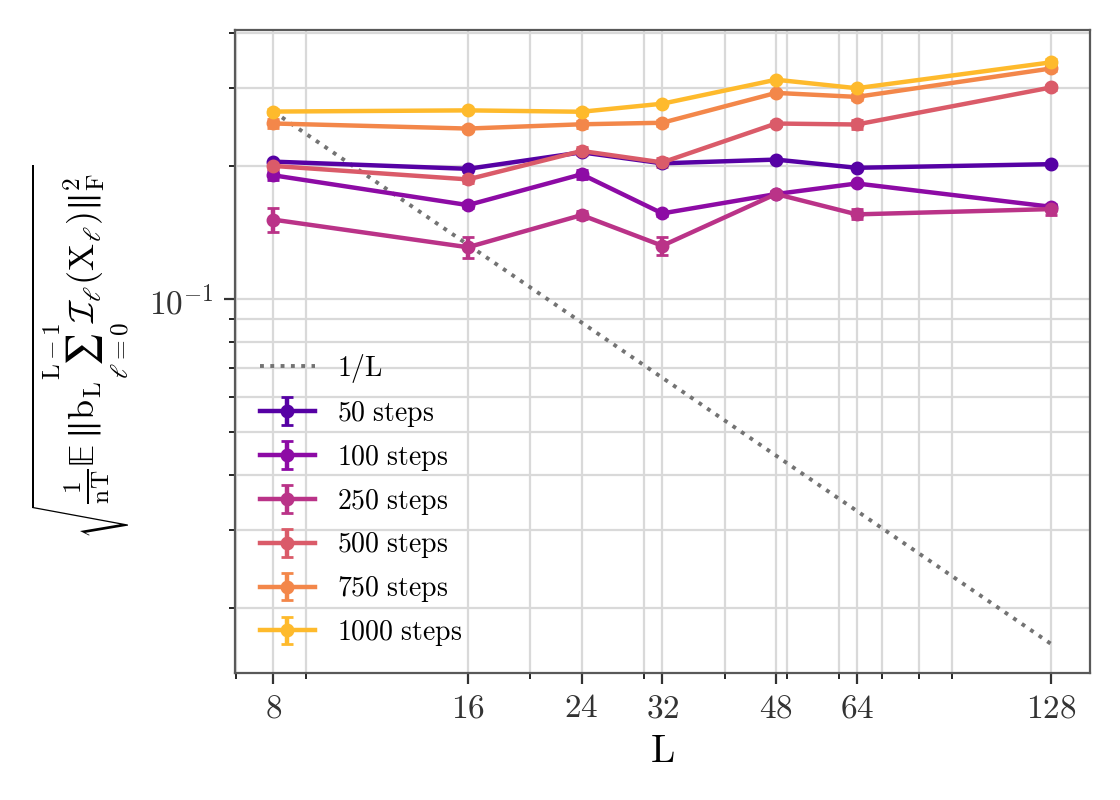}
        \small (c) Independent $c_L=\Theta(1)$.
    \end{minipage}

    \caption{
    \textbf{Accumulated interaction across depth and training.} With $c_L=a_L$, interaction decreases with depth at rates consistent with the bounds for Depth-$\mu$P and CompleteP. With $c_L=\Theta(1)$, the measured interaction remains substantial across the tested depths. These empirical trends persist beyond the first parameter update covered by the theory.
    }
    \label{fig:interaction-depth}
\end{figure*}

\vspace{-0.5em}
\paragraph{Interaction scaling at finite width.}
We first test whether the predicted interaction scaling persists in finite-width Transformers. We evaluate the accumulated interaction across model depths and training checkpoints, comparing the tied choice $c_L=a_L=L^{-\alpha}$ with $c_L=\Theta(1)$. The effective learning rate $\eta_c$ is fixed across depths using the corresponding Depth-$\mu$P and CompleteP scalings. Figure~\ref{fig:interaction-depth} shows that, once training begins, the tied variants decay approximately as $L^{-1/2}$ and $L^{-1}$ under Depth-$\mu$P and CompleteP residual scaling, respectively, consistent with Table~\ref{tab:interaction-scaling}. In contrast, the independent-coefficient variants maintain substantial interaction across the tested depths. Although tied interactions grow during training, their decay with depth persists—matching predicted scaling rates closely—even though the theory is established only for the first gradient update.

\vspace{-0.5em}
\paragraph{Learning Benefits of Independent Interaction}
We next examine how interaction strength relates to learning performance. Figure~\ref{fig:tied-parallel-performance} compares the tied sequential model with a parallel-block variant ($c_L=0$). The tied model performs better at shallow depths, but the gap narrows with depth and nearly disappears for the deepest models in both training and validation, consistent with similar observations in \citep{chowdhery2023palm}. This suggests that the benefit of the sequential structure weakens as its within-block interaction decreases.

We therefore test whether preserving this interaction through an independent $c_L$ improves learning. We fix the depth at $L=128$ and sweep $c_L=x/L$ for $x\in\{16,32,64,128\}$, holding the chosen coefficient fixed throughout each run. Figure~\ref{fig:fixed-interaction-performance} shows all four settings alongside the tied baseline. Suitable choices outperform the tied baseline in training and validation, but these gains are sensitive to the chosen interaction strength. We observe similar trends at larger widths $n\in \{256, 384\}$. This sensitivity to fixed choices requires tuning, naturally motivating an adaptive coefficient.

\paragraph{Adaptive and Signed Interaction}
We replace the fixed coefficient with an input-dependent gate $g_\ell(X_\ell)$, using
$H_\ell=X_\ell+g_\ell(X_\ell)\odot\mathcal A_\ell(X_\ell)$ while leaving the residual multipliers unchanged. We compare sigmoid, SiLU, and linear gates with the same predictor. The sigmoid gate restricts the coefficients to $(0,1)$, whereas SiLU and linear gates permit both signs. The gate predictor is a single linear projection followed by the gate activation, as defined in \eqref{eq:adaptive-interaction-gate} in Appendix~\ref{app:experimental-details}. Figure~\ref{fig:adaptive-interaction-performance} shows that adaptive gates improve performance over the tied and fixed-coefficient variants, with the signed SiLU and linear gates outperforming the positive-only sigmoid gate. At $n=384$, the SiLU and linear gates still outperform the tied baseline, while the sigmoid gate yields negligible gains. 

\begin{figure*}[t]
    \centering

    \begin{minipage}[t]{0.22\textwidth}
        \centering
        \includegraphics[width=\linewidth]{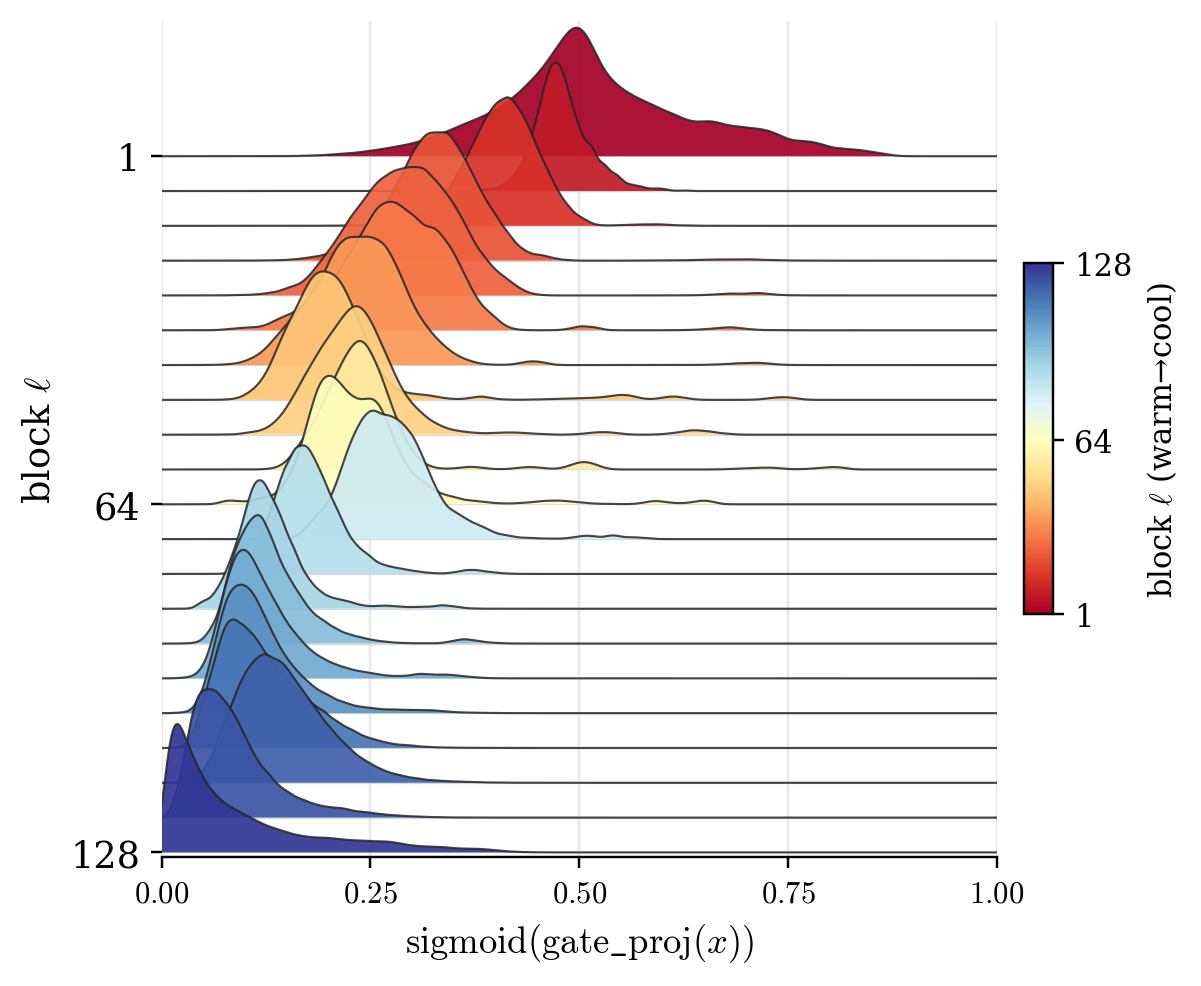}
        \vspace{2pt}
        \small (a) Sigmoid: blocks
    \end{minipage}
    \hfill
    \begin{minipage}[t]{0.25\textwidth}
        \centering
        \includegraphics[width=\linewidth]{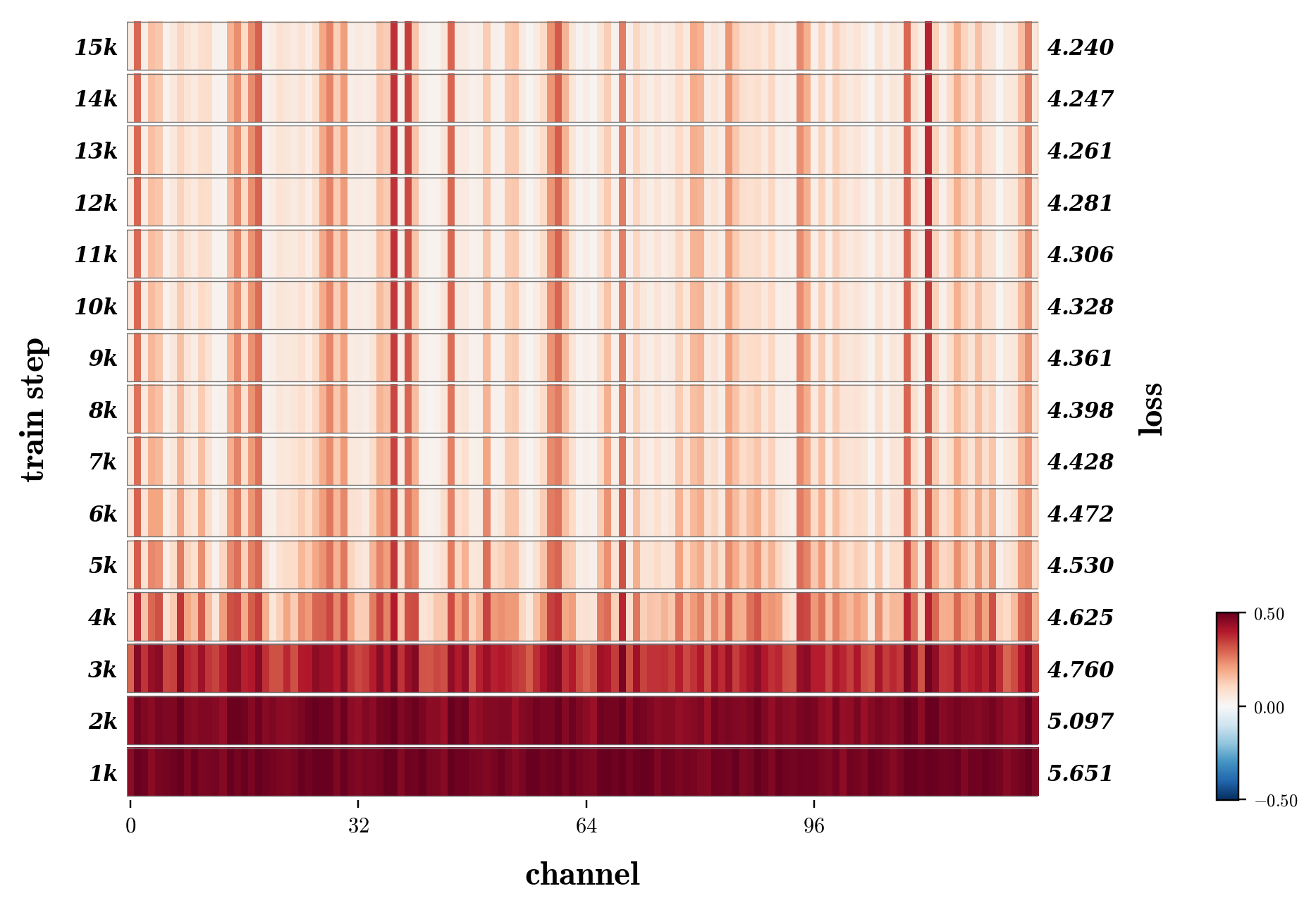}
        \vspace{2pt}
        \small (b) Sigmoid: training
    \end{minipage}
    \hfill
    \begin{minipage}[t]{0.22\textwidth}
        \centering
        \includegraphics[width=\linewidth]{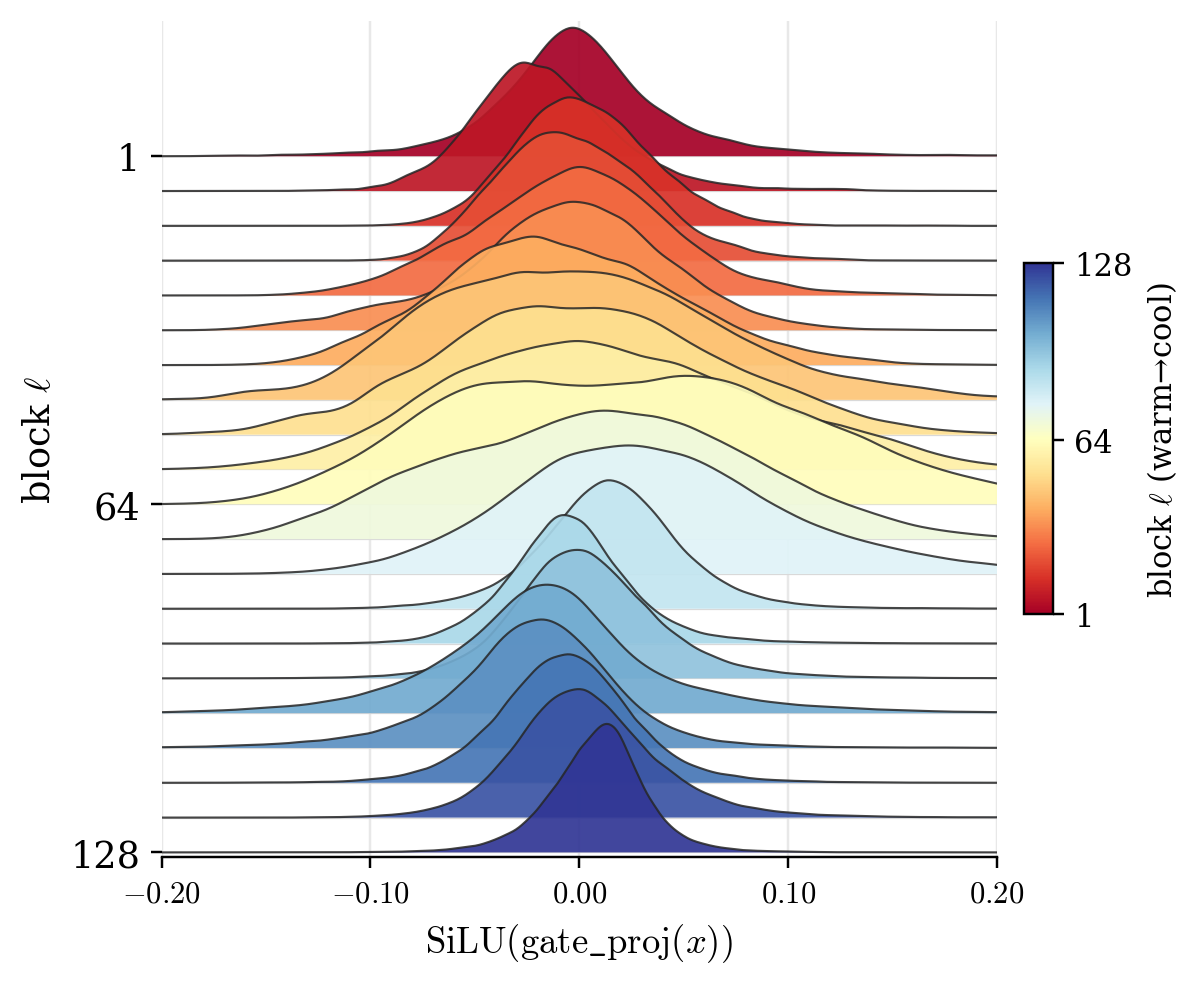}
        \vspace{2pt}
        \small (c) SiLU: blocks
    \end{minipage}
    \hfill
    \begin{minipage}[t]{0.25\textwidth}
        \centering
        \includegraphics[width=\linewidth]{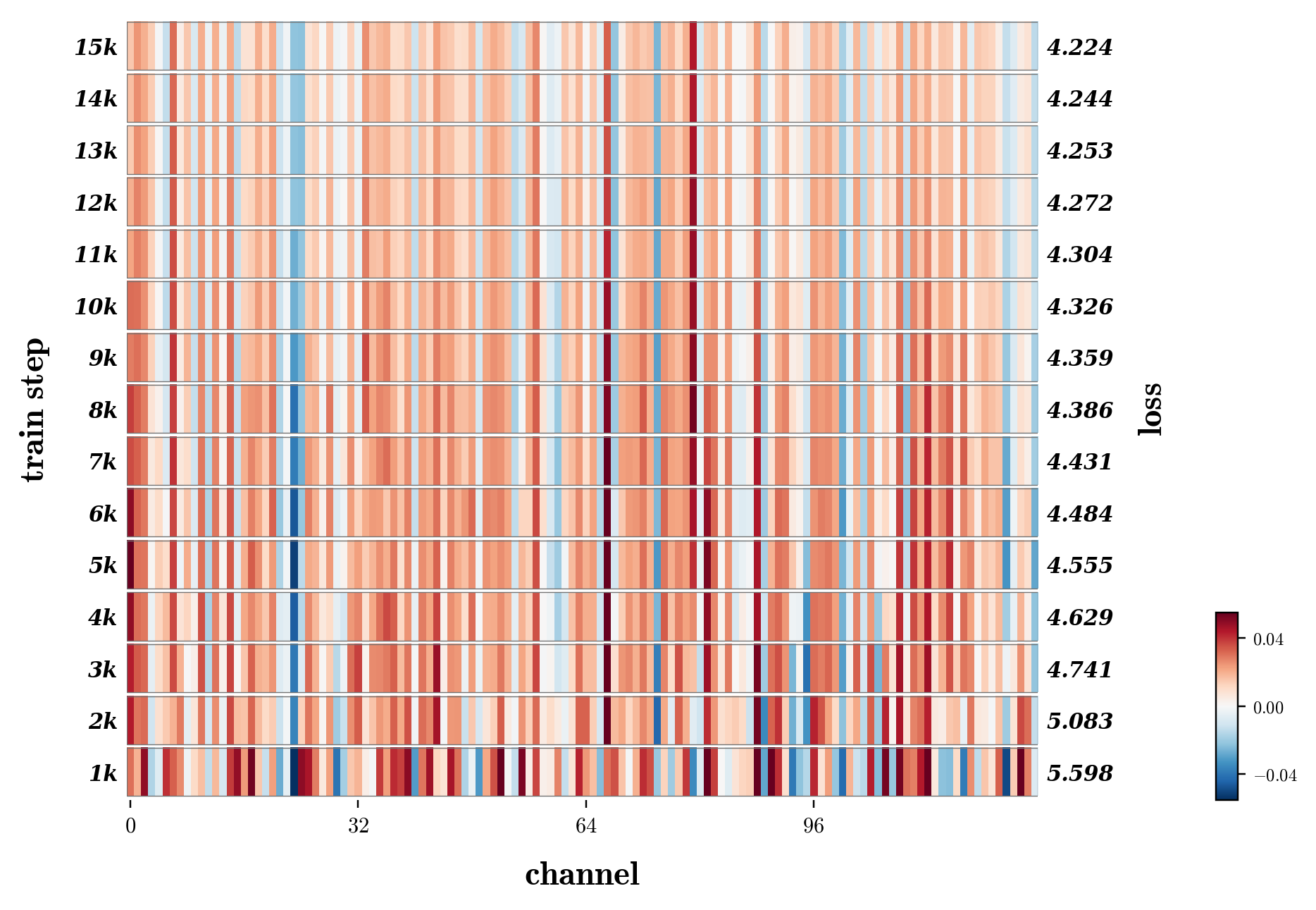}
        \vspace{2pt}
        \small (d) SiLU: training
    \end{minipage}

    \caption{
    \textbf{Adaptive interaction gates across blocks and training.}
    Sigmoid gates increasingly concentrate near zero in deeper blocks and later in training, reducing the effective interaction, whereas SiLU gates retain substantial positive and negative values across depth and training.
    }
    \label{fig:gate-dynamics}
\end{figure*}

\paragraph{Interaction Across Blocks and Training}
To examine how adaptive interaction evolves across depth and training, we track gate distributions over block positions and checkpoints. Figure~\ref{fig:gate-dynamics} shows that sigmoid gates become increasingly concentrated near zero in deeper blocks and later training, reducing the attention contribution to the MLP input and making these blocks more parallel-like along the interaction pathway. In contrast, SiLU and linear gates retain substantial positive and negative values across depth and training. These models therefore adapt not only the interaction magnitude but also its sign across blocks and training stages.

Overall, the experiments show that separating the interaction coefficient from residual scaling improves learning. Moreover, adaptive gates yield further gains by varying their strength and sign across inputs, blocks, and training steps. These results support treating within-block interaction as an independent architectural choice rather than tying it to residual scaling.

\section{Conclusion}
\label{sec:conclusion}
In this paper, we studied how depth scaling affects accumulated attention-to-MLP interaction in Transformers. Our initialization analysis and one-update mean-field bounds show that the standard tied choice causes this interaction to vanish under both Depth-$\mu$P and CompleteP residual scalings. We identify stability conditions allowing $c_L=\Theta(1)$ independently of $a_L$ and $b_L$. Experiments with multi-head normalized Transformers show that suitable fixed coefficients retain interaction and improve learning over the tested depths, with further gains from signed adaptive gates. These gains do not imply universal superiority over parallel blocks, which allow concurrent attention and MLP computation. The choice therefore involves a trade-off between learning performance and training efficiency. By contrast, the standard tied design retains the sequential dependency while its explicit within-block interaction becomes negligible as depth increases. Our findings therefore motivate treating residual scaling and within-block interaction as separate design choices.

\paragraph{Limitations.}
The theory uses single-head attention without normalization and deterministic interaction coefficients. Its quantitative training-time bounds concern the first single-sample gradient update in a width-first mean-field description; they do not establish guarantees for longer training or other optimizers. Although our experiments use multi-head normalized Transformers trained with AdamW, they cover a limited range of model sizes and data budgets (up to width 384 and 5B tokens) rather than industrial-scale training. The observed gains from independent coefficients and signed gates should therefore be interpreted within these empirical settings.

\paragraph{Future directions.}
Extending the joint representation-response analysis to multiple updates, learned gates, and normalized multi-head Transformers trained with adaptive optimizers would connect the theory more directly to practice. Larger-scale, compute-matched experiments would also help determine when retaining interaction justifies its sequential execution cost. More broadly, our findings motivate studying the reciprocal influence of MLP outputs on subsequent attention inputs, as well as the joint stability and interactions of both pathways, to better understand how depth scaling shapes cross-sublayer feature learning beyond the accumulation of standard residuals.

\clearpage
\subsection*{AI use statement}

We used generative AI tools to check and proofread mathematical derivations and proofs and to improve the clarity and organization of the manuscript. The theoretical framework, mathematical claims, primary derivations, and proof arguments were developed by the authors without generative AI. We also used generative AI for brainstorming and literature exploration; all references and related-work claims were verified against the original sources.

For the empirical study, generative AI was used to brainstorm practical experimental choices, such as datasets, model widths, depths, and training scales under our available computational resources, and to assist with debugging code. The research questions, experimental design and execution, and interpretation of results were conducted by the authors. Generative AI was also used to revise descriptions of the results for clarity and structure. All AI-assisted work was reviewed by the authors, with mathematical content independently checked and code changes tested for correctness. We take responsibility for the final content of this work.

\subsection*{Reproducibility statement}

The main text presents the core model setup, theoretical results, and representative experiments needed to follow the paper's central argument. The appendix provides the complete specification and supporting analysis required for reproduction and verification. In particular, it includes the full model parameterization and training setup, including embedding and readout layers, scaled backward variables, gradient updates, and learning-rate conventions; the complete joint mean-field dynamics and proofs underlying the main theoretical results; and detailed experimental configurations, including architectures, datasets, hyperparameters, training procedures, and evaluation protocols. The appendix also reports complementary results and experiments at width $128$, which show the same qualitative trends as the width-$256$ results presented in the main text.



\bibliography{iclr2027_conference}
\bibliographystyle{iclr2027_conference}

\appendix

\section{Initialization Analysis}
\label{app:initialization}

This appendix provides the full stability and interaction bounds at initialization, allowing separate residual multipliers and making their finite-width dependence explicit. We first establish the moment identities used in both arguments, then prove the stability and interaction bounds. We subsequently derive the matching necessary condition for causal attention and verify the input and activation assumptions. The final subsection treats full self-attention and Vision Transformer inputs. All variables in this appendix are evaluated at initialization, so we omit training-step superscripts.

\subsection{Model and assumptions}
\label{app:init-setup}

We consider a depth-$L$, width-$n$ Transformer with single-head attention
and no normalization. The sequence length $T$ is fixed. Blocks are indexed
by $\ell=0,\ldots,L-1$, with residual-stream representations
$X_0,\ldots,X_L\in\mathbb R^{T\times n}$. For
$X\in\mathbb R^{T\times n}$, define
\begin{align}
    Q_\ell(X)&=XW_{Q,\ell}^{\top}, &
    K_\ell(X)&=XW_{K,\ell}^{\top}, &
    V_\ell(X)&=XW_{V,\ell}^{\top},
    \label{eq:app-QKV-definition}\\
    P_\ell(X)
    &=\operatorname{softmax}\!\left(
        \frac{Q_\ell(X)K_\ell(X)^\top}{n}
    \right),
    &
    \mathcal A_\ell(X)&=P_\ell(X)V_\ell(X).
    \label{eq:app-attention-definition}
\end{align}
The softmax is applied rowwise, and a deterministic attention mask may be
included. Following $\mu$P, we use $1/n$ attention-logit scaling and absorb
the attention output projection into the value map.

The MLP map is
\begin{align}
    \mathcal M_\ell(H)
    =\phi(HW_{1,\ell}^{\top})W_{2,\ell}^{\top},
    \label{eq:app-MLP-definition}
\end{align}
where $\phi$ is applied entrywise. The residual block is
\begin{align}
    H_\ell
    &=X_\ell+c_L\mathcal A_\ell(X_\ell),
    \label{eq:app-H-definition}\\
    X_{\ell+1}
    &=X_\ell+a_L\mathcal A_\ell(X_\ell)
      +b_L\mathcal M_\ell(H_\ell).
    \label{eq:app-X-definition}
\end{align}
The coefficients $a_L,b_L,c_L$ are deterministic and may depend on the
total depth $L$. The standard sequential parameterization sets
$c_L=a_L$; we keep them separate throughout the analysis.

Following $\mu$P, for
$\theta\in\{Q,K,V,1,2\}$, the entries of $W_{\theta,\ell}$ are initialized
independently as $\mathcal N(0,n^{-1})$, independently across matrices and
blocks. Biases are omitted.

\paragraph{Standing assumptions.}
We assume that $\phi$ is $C_\phi$-Lipschitz:
\begin{align}
    |\phi(x)-\phi(y)|
    \leq C_\phi|x-y|,
    \qquad x,y\in\mathbb R.
    \label{eq:app-activation-lipschitz}
\end{align}
Consequently,
\begin{align}
    |\phi(x)|^2
    \leq 2C_\phi^2|x|^2+2|\phi(0)|^2.
    \label{eq:app-activation-linear-growth}
\end{align}
We further assume that $X_0$ is independent of the hidden weights and has
uniformly bounded normalized second moment:
\begin{align}
    \sup_{L,n\geq1}\frac{1}{nT}
    \mathbb E\|X_0\|_F^2<\infty.
    \label{eq:app-bounded-input-energy}
\end{align}
Throughout, $T$ and $C_\phi$ are fixed, and asymptotic constants are
independent of $n$, $L$, and the block index. The input condition covers
the standard language-modeling and ViT realizations considered here; see
Sections~\ref{app:input-realization} and~\ref{app:full-attention}.

\subsection{Initialized sublayer moments}
\label{app:init-moments}

The proofs use conditional centering of the value weights and the MLP
output weights. The value weights suffice for the attention argument
because $P_\ell(X)$ does not depend on $W_{V,\ell}$.

\begin{lemma}[Initialized sublayer moments]
\label{lem:app-initialized-moments}
Let $X\in\mathbb R^{T\times n}$ have finite second moment and be
independent of the parameters of block $\ell$. Then
\begin{align}
    \mathbb E\langle X,\mathcal A_\ell(X)\rangle_F&=0,
    \label{eq:app-attention-cross-zero}\\
    \mathbb E\|\mathcal A_\ell(X)\|_F^2
    &\leq T\mathbb E\|X\|_F^2.
    \label{eq:app-attention-upper}
\end{align}
For any $H\in\mathbb R^{T\times n}$ with finite second moment that is
independent of $W_{1,\ell}$ and $W_{2,\ell}$,
\begin{align}
    \mathbb E\langle H,\mathcal M_\ell(H)\rangle_F&=0,
    \label{eq:app-MLP-cross-zero}\\
    \mathbb E\|\mathcal M_\ell(H)\|_F^2
    &\leq 2C_\phi^2\mathbb E\|H\|_F^2
      +2nT|\phi(0)|^2.
    \label{eq:app-MLP-upper}
\end{align}
\end{lemma}

\begin{proof}
Condition on $X,W_{Q,\ell},W_{K,\ell}$. Then $P_\ell(X)X$ is fixed,
while $W_{V,\ell}$ is independent and centered. Hence
\begin{align}
    \mathbb E\!\left[
        \mathcal A_\ell(X)
        \mid X,W_{Q,\ell},W_{K,\ell}
    \right]=0,
    \label{eq:app-attention-conditional-centering}
\end{align}
which gives \eqref{eq:app-attention-cross-zero}.
For each output coordinate $j$, the $j$th row of $W_{V,\ell}$ has
covariance $n^{-1}I_n$. Therefore,
\begin{align}
    \mathbb E\!\left[
        \|\mathcal A_\ell(X)\|_F^2
        \mid X,W_{Q,\ell},W_{K,\ell}
    \right]
    =\sum_{j=1}^{n}\frac1n\|P_\ell(X)X\|_F^2
    =\|P_\ell(X)X\|_F^2.
    \label{eq:app-attention-exact-second-moment}
\end{align}
Each row of $P_\ell(X)$ is a probability vector, so
\begin{align}
    \|P_\ell(X)\|_{\mathrm{op}}^2
    \leq\|P_\ell(X)\|_F^2\leq T.
    \label{eq:app-attention-matrix-bound}
\end{align}
Taking expectation in \eqref{eq:app-attention-exact-second-moment}
therefore proves \eqref{eq:app-attention-upper}.

For the MLP, condition on $H,W_{1,\ell}$. The output is linear in the
independent centered matrix $W_{2,\ell}$, which gives
\begin{align}
    \mathbb E[\mathcal M_\ell(H)\mid H,W_{1,\ell}]&=0,
    \label{eq:app-MLP-conditional-centering}\\
    \mathbb E\!\left[
        \|\mathcal M_\ell(H)\|_F^2\mid H,W_{1,\ell}
    \right]
    &=\|\phi(HW_{1,\ell}^\top)\|_F^2.
    \label{eq:app-MLP-exact-second-moment}
\end{align}
The first identity proves \eqref{eq:app-MLP-cross-zero}.
For the second, \eqref{eq:app-activation-linear-growth} implies
\begin{align}
    \mathbb E\|\phi(HW_{1,\ell}^\top)\|_F^2
    &\leq 2C_\phi^2\mathbb E\|HW_{1,\ell}^\top\|_F^2
         +2nT|\phi(0)|^2\nonumber\\
    &=2C_\phi^2\mathbb E\|H\|_F^2+2nT|\phi(0)|^2.
\end{align}
This proves \eqref{eq:app-MLP-upper}.
\end{proof}

\subsection{Sufficient initialization stability}
\label{app:init-stability}

We first state the finite-depth bound without imposing $c_L=O(1)$.
The bounded-coefficient specialization then gives the main-text result.

\begin{proposition}[Uniform forward stability at initialization]
\label{prop:app-forward-stability}
Under the activation and input conditions
\eqref{eq:app-activation-lipschitz} and
\eqref{eq:app-bounded-input-energy}, for every
$0\leq\ell\leq L$,
\begin{align}
    \frac1{nT}\mathbb E\|X_\ell\|_F^2
    &\leq
    \exp\!\left\{
        \ell\left[Ta_L^2+2C_\phi^2b_L^2(1+Tc_L^2)\right]
    \right\}
    \times
    \left[\frac1{nT}\mathbb E\|X_0\|_F^2
          +2\ell b_L^2|\phi(0)|^2\right].
    \label{eq:app-forward-uniform-bound}
\end{align}
For every $0\leq\ell<L$,
\begin{align}
    \frac1{nT}\mathbb E\|H_\ell\|_F^2
    \leq (1+Tc_L^2)\frac1{nT}\mathbb E\|X_\ell\|_F^2.
    \label{eq:app-H-forward-bound}
\end{align}
Consequently, if
\begin{align}
    L\left[a_L^2+b_L^2(1+c_L^2)\right]=O(1),
    \label{eq:app-stable-depth-scaling}
\end{align}
then
\begin{align}
    \sup_{L,n\geq1}\max_{0\leq\ell\leq L}
    \frac1{nT}\mathbb E\|X_\ell\|_F^2<\infty.
    \label{eq:app-X-uniform-stability}
\end{align}
If, in addition, $c_L=O(1)$, then the residual-stream representation $X_{\ell}$ and MLP inputs $H_{\ell}$ satisfy the combined bound
\begin{align}
    \sup_{L,n\geq1}\frac1{nT}
    \left(
        \max_{0\leq\ell\leq L}\mathbb E\|X_\ell\|_F^2
        +\max_{0\leq\ell<L}\mathbb E\|H_\ell\|_F^2
    \right)<\infty.
    \label{eq:app-XH-uniform-stability}
\end{align}
\end{proposition}

\begin{proof}
Since $X_\ell$ depends only on the input and preceding blocks, it is
independent of the parameters of block $\ell$.
Expanding \eqref{eq:app-H-definition} and applying
\eqref{eq:app-attention-cross-zero} gives
\begin{align}
    \mathbb E\|H_\ell\|_F^2
    &=\mathbb E\|X_\ell\|_F^2
      +c_L^2\mathbb E\|\mathcal A_\ell(X_\ell)\|_F^2
      \leq(1+Tc_L^2)\mathbb E\|X_\ell\|_F^2.
    \label{eq:app-H-exact-energy}
\end{align}
This proves \eqref{eq:app-H-forward-bound}.

For the residual update, the cross term between $X_\ell$ and the
attention output vanishes by conditional centering of $W_{V,\ell}$.
The cross terms involving the MLP vanish after conditioning on
$X_\ell$, the current attention parameters, and $W_{1,\ell}$, because
$W_{2,\ell}$ is independent and centered. Hence
\begin{align}
    \mathbb E\|X_{\ell+1}\|_F^2
    &=\mathbb E\|X_\ell\|_F^2
      +a_L^2\mathbb E\|\mathcal A_\ell(X_\ell)\|_F^2
      +b_L^2\mathbb E\|\mathcal M_\ell(H_\ell)\|_F^2.
    \label{eq:app-exact-forward-energy}
\end{align}
Combining Lemma~\ref{lem:app-initialized-moments} with
\eqref{eq:app-H-forward-bound} yields
\begin{align}
    \frac1{nT}\mathbb E\|X_{\ell+1}\|_F^2
    &\leq
    \left[1+Ta_L^2+2C_\phi^2b_L^2(1+Tc_L^2)\right]
    \frac1{nT}\mathbb E\|X_\ell\|_F^2
    +2b_L^2|\phi(0)|^2.
    \label{eq:app-one-layer-forward-bound}
\end{align}
Let $r_L=1+Ta_L^2+2C_\phi^2b_L^2(1+Tc_L^2)\geq1$.
Iteration gives
\begin{align}
    \frac1{nT}\mathbb E\|X_\ell\|_F^2
    &\leq r_L^\ell\frac1{nT}\mathbb E\|X_0\|_F^2
      +2b_L^2|\phi(0)|^2\sum_{j=0}^{\ell-1}r_L^j\nonumber\\
    &\leq r_L^\ell
       \left[\frac1{nT}\mathbb E\|X_0\|_F^2
             +2\ell b_L^2|\phi(0)|^2\right].
\end{align}
Using $1+x\leq e^x$ gives \eqref{eq:app-forward-uniform-bound}.
Under \eqref{eq:app-stable-depth-scaling}, the exponential factor
and $Lb_L^2|\phi(0)|^2$ are uniformly bounded. Together with
\eqref{eq:app-bounded-input-energy}, this gives
\eqref{eq:app-X-uniform-stability}. If $c_L=O(1)$,
\eqref{eq:app-H-forward-bound} also gives
\eqref{eq:app-XH-uniform-stability}.
\end{proof}

\begin{corollary}[Bounded interaction coefficients]
\label{cor:app-bounded-interaction-stability}
Assume \eqref{eq:app-activation-lipschitz} and
\eqref{eq:app-bounded-input-energy}, with $c_L=O(1)$. The condition $L(a_L^2+b_L^2)=O(1)$ is sufficient
for the combined uniform bound \eqref{eq:app-XH-uniform-stability}.
In particular, if $a_L=O(L^{-\alpha})$ and $b_L=O(L^{-\beta})$,
then $\alpha,\beta\geq1/2$ are sufficient.
\end{corollary}

\begin{proof}
For bounded $c_L$,
$a_L^2+b_L^2\leq a_L^2+b_L^2(1+c_L^2)
\leq C(a_L^2+b_L^2)$ for a depth-independent constant $C$.
The result follows from Proposition~\ref{prop:app-forward-stability}.
\end{proof}

\begin{remark}[Residual scaling and the interaction coefficient]
\label{rem:app-internal-multiplier}
The sufficient stability condition permits an independent order-one coefficient $c_L=\Theta(1)$ without requiring the standard tying $c_L=a_L$. This statement concerns stability; the accumulated
interaction is quantified separately below.
\end{remark}

\subsection{Within-block and accumulated interaction}
\label{app:init-interaction}

For a fixed residual input $X$, define
\begin{align}
    \mathcal I_\ell(X)
    :=\mathcal M_\ell\!\left(X+c_L\mathcal A_\ell(X)\right)
      -\mathcal M_\ell(X).
    \label{eq:app-interaction-definition}
\end{align}
Both terms use the same MLP parameters. Summing the residual updates
in \eqref{eq:app-X-definition} gives the exact decomposition
\begin{align}
    X_L
    &=X_0+a_L\sum_{\ell=0}^{L-1}\mathcal A_\ell(X_\ell)
          +b_L\sum_{\ell=0}^{L-1}\mathcal M_\ell(X_\ell)
          +b_L\sum_{\ell=0}^{L-1}\mathcal I_\ell(X_\ell).
    \label{eq:app-interaction-decomposition}
\end{align}
The last term is the accumulated explicit within-block interaction.
The decomposition is evaluated at the same residual inputs $X_\ell$;
it does not compare two separately propagated networks.

\begin{proposition}[Local and accumulated interaction bounds]
\label{prop:app-interaction-upper}
Under the conditions of Proposition~\ref{prop:app-forward-stability}, for every $0\leq\ell<L$,
\begin{align}
    \frac1{nT}\mathbb E\|\mathcal I_\ell(X_\ell)\|_F^2
    \leq C_\phi^2Tc_L^2\frac1{nT}\mathbb E\|X_\ell\|_F^2.
    \label{eq:app-local-interaction-upper}
\end{align}
For distinct blocks $k,\ell$,
\begin{align}
    \mathbb E\langle
        \mathcal I_k(X_k),\mathcal I_\ell(X_\ell)
    \rangle_F=0.
    \label{eq:app-interaction-orthogonality}
\end{align}
Consequently,
\begin{align}
    \frac1{nT}\mathbb E\left\|
        b_L\sum_{\ell=0}^{L-1}\mathcal I_\ell(X_\ell)
    \right\|_F^2
    =\frac{b_L^2}{nT}\sum_{\ell=0}^{L-1}
      \mathbb E\|\mathcal I_\ell(X_\ell)\|_F^2
    \leq C_\phi^2Tb_L^2c_L^2
       \sum_{\ell=0}^{L-1}\frac1{nT}\mathbb E\|X_\ell\|_F^2.
    \label{eq:app-accumulated-interaction-upper}
\end{align}
\end{proposition}

\begin{proof}
By \eqref{eq:app-MLP-definition},
\begin{align}
    \mathcal I_\ell(X_\ell)
    =\bigl[
        \phi((X_\ell+c_L\mathcal A_\ell(X_\ell))W_{1,\ell}^{\top})
        -\phi(X_\ell W_{1,\ell}^{\top})
      \bigr]W_{2,\ell}^{\top}.
    \label{eq:app-interaction-expanded}
\end{align}
Taking expectation over $W_{2,\ell}$ and using the Lipschitz property
of $\phi$ gives
\begin{align}
    \mathbb E\|\mathcal I_\ell(X_\ell)\|_F^2
    &\leq C_\phi^2c_L^2
        \mathbb E\|\mathcal A_\ell(X_\ell)W_{1,\ell}^{\top}\|_F^2
        \nonumber\\
    &=C_\phi^2c_L^2\mathbb E\|\mathcal A_\ell(X_\ell)\|_F^2
        \nonumber\\
    &\leq C_\phi^2Tc_L^2\mathbb E\|X_\ell\|_F^2.
\end{align}
The equality uses independence of the attention output and
$W_{1,\ell}$. Division by $nT$ proves
\eqref{eq:app-local-interaction-upper}.

For $k<\ell$, let $\mathcal F_\ell$ be the sigma-algebra generated by
$X_0$, all parameters in blocks $0,\ldots,\ell-1$, and the
current-block matrices $W_{Q,\ell},W_{K,\ell},W_{V,\ell},W_{1,\ell}$.
Then $\mathcal I_k(X_k)$ and the factor multiplying
$W_{2,\ell}^{\top}$ in \eqref{eq:app-interaction-expanded} are
$\mathcal F_\ell$-measurable. Since $W_{2,\ell}$ is independent and
centered,
\begin{align}
    \mathbb E[\mathcal I_\ell(X_\ell)\mid\mathcal F_\ell]=0.
\end{align}
The tower property gives
\begin{align}
    \mathbb E\langle\mathcal I_k(X_k),\mathcal I_\ell(X_\ell)\rangle_F
    =\mathbb E\!\left\langle
        \mathcal I_k(X_k),
        \mathbb E[\mathcal I_\ell(X_\ell)\mid\mathcal F_\ell]
      \right\rangle_F=0.
\end{align}
The case $k>\ell$ follows by symmetry.
Expanding the squared norm of the sum and applying
\eqref{eq:app-local-interaction-upper} proves
\eqref{eq:app-accumulated-interaction-upper}.
\end{proof}

\begin{theorem}[Accumulated interaction under stable depth scaling]
\label{thm:app-interaction-scaling}
Assume the conditions
\eqref{eq:app-activation-lipschitz} and
\eqref{eq:app-bounded-input-energy}, with
$L[a_L^2+b_L^2(1+c_L^2)]=O(1)$. Then, uniformly in width,
\begin{align}
    \frac1{nT}\mathbb E\left\|
        b_L\sum_{\ell=0}^{L-1}\mathcal I_\ell(X_\ell)
    \right\|_F^2
    =O(Lb_L^2c_L^2).
    \label{eq:app-interaction-stable-order}
\end{align}
\end{theorem}

\begin{proof}
Applying \eqref{eq:app-forward-uniform-bound} to
\eqref{eq:app-accumulated-interaction-upper} gives
\begin{align}
    \frac1{nT}\mathbb E\left\|
        b_L\sum_{\ell=0}^{L-1}\mathcal I_\ell(X_\ell)
    \right\|_F^2
    &\leq C_\phi^2TLb_L^2c_L^2
       \exp\!\left\{L\left[Ta_L^2
       +2C_\phi^2b_L^2(1+Tc_L^2)\right]\right\}\nonumber\\
    &\qquad\times
       \left[\frac1{nT}\mathbb E\|X_0\|_F^2
             +2Lb_L^2|\phi(0)|^2\right].
    \label{eq:app-interaction-explicit-upper}
\end{align}
The exponential and bracketed factors are uniformly bounded under the assumptions. This proves \eqref{eq:app-interaction-stable-order}.
\end{proof}

\begin{corollary}[Tied and independent interaction coefficients]
\label{cor:app-interaction-power}
Assume the conditions in Theorem~\ref{thm:app-interaction-scaling}. Let $a_L=O(L^{-\alpha})$ and
$b_L=O(L^{-\beta})$ with $\alpha,\beta\geq1/2$.
For the standard choice $c_L=a_L$,
\begin{align}
    \left(\frac1{nT}\mathbb E\left\|
        b_L\sum_{\ell=0}^{L-1}\mathcal I_\ell(X_\ell)
    \right\|_F^2\right)^{1/2}
    =O(L^{1/2-\alpha-\beta}).
    \label{eq:app-standard-interaction-rate}
\end{align}
For an independent order-one coefficient $|c_L|=\Theta(1)$,
\begin{align}
    \left(\frac1{nT}\mathbb E\left\|
        b_L\sum_{\ell=0}^{L-1}\mathcal I_\ell(X_\ell)
    \right\|_F^2\right)^{1/2}
    =O(L^{1/2-\beta}).
    \label{eq:app-order-one-interaction-rate}
\end{align}
\end{corollary}

\begin{proof}
Both coefficient choices satisfy \eqref{eq:app-stable-depth-scaling}.
Taking the square root of \eqref{eq:app-interaction-stable-order}
gives the bound $O(\sqrt L\,|b_Lc_L|)$; substituting the respective
coefficient scalings gives the result.
\end{proof}

\begin{table}[tb]
\centering
\caption{Normalized $L^2$ accumulated-interaction upper bounds at
initialization.}
\label{tab:app-init-interaction-bounds}
\begin{tabular}{@{}lll@{}}
\hline
$a_L=b_L$ & $c_L=a_L$ & $|c_L|=\Theta(1)$\\
\hline
$L^{-1/2}$ & $O(L^{-1/2})$ & $O(1)$\\
$L^{-1}$   & $O(L^{-3/2})$ & $O(L^{-1/2})$\\
\hline
\end{tabular}
\end{table}

As summarized in Table~\ref{tab:app-init-interaction-bounds}, the tied choice yields a vanishing bound under both residual scalings. An independent $c_L=\Theta(1)$ removes the additional decay from tying $c_L$ to $a_L$, although the initialization bound still vanishes under $L^{-1}$ scaling. The $O(1)$ bound for $L^{-1/2}$ is only an upper bound and does not establish a nonvanishing lower bound.

\subsection{Matching necessity for causal attention}
\label{app:init-necessity}

We next show that the sufficient depth scaling from
Proposition~\ref{prop:app-forward-stability} is also necessary under causal attention, given two additional nondegeneracy conditions.

\paragraph{Additional nondegeneracy conditions.}
Assume first that there exists a constant $c_\phi>0$, independent of
width and depth, such that
\begin{align}
    \mathbb E_{Z\sim\mathcal N(0,1)}
    \bigl[\phi(\sqrt q Z)^2\bigr]
    \geq c_\phi q,
    \qquad q\geq0.
    \label{eq:app-activation-nondegeneracy}
\end{align}
We also assume nonvanishing first-token input energy:
\begin{align}
    \inf_{L,n\geq1}\frac1n
    \mathbb E\|[X_0]_{1,:}\|_2^2
    \geq c_0>0.
    \label{eq:app-first-token-input-nondegenerate}
\end{align}
These conditions are verified for the input construction and activations considered in Appendix~\ref{app:input-realization}.

\begin{lemma}[Attention lower bound under causal masking]
\label{lem:app-attention-nondegenerate-causal}
Assume the initialization setup in Section~\ref{app:init-setup}, causal masking, and
\eqref{eq:app-first-token-input-nondegenerate}. For every
$0\leq\ell<L$,
\begin{align}
    \frac1{nT}\mathbb E\|\mathcal A_\ell(X_\ell)\|_F^2
    \geq\frac{c_0}{T}.
    \label{eq:app-attention-nondegenerate-causal}
\end{align}
\end{lemma}

\begin{proof}
Write $P_\ell=P_\ell(X_\ell)$. Under causal masking,
$(P_\ell)_{ts}=0$ for $s>t$, and the first row is
$(P_\ell)_{1,:}=(1,0,\ldots,0)$. Therefore,
\begin{align}
    \|P_\ell X_\ell\|_F^2\geq\|[X_\ell]_{1,:}\|_2^2.
    \label{eq:app-attention-first-token-lower}
\end{align}
The same conditional-centering argument as in
\eqref{eq:app-exact-forward-energy}, applied only to the first row,
gives
\begin{align}
    \mathbb E\|[X_{\ell+1}]_{1,:}\|_2^2
    &=\mathbb E\|[X_\ell]_{1,:}\|_2^2
      +a_L^2\mathbb E\|[\mathcal A_\ell(X_\ell)]_{1,:}\|_2^2
      +b_L^2\mathbb E\|[\mathcal M_\ell(H_\ell)]_{1,:}\|_2^2
      \nonumber\\
    &\geq\mathbb E\|[X_\ell]_{1,:}\|_2^2.
\end{align}
Consequently,
\begin{align}
    \mathbb E\|[X_\ell]_{1,:}\|_2^2
    \geq\mathbb E\|[X_0]_{1,:}\|_2^2\geq nc_0.
    \label{eq:app-first-token-persistence}
\end{align}
Combining \eqref{eq:app-attention-exact-second-moment},
\eqref{eq:app-attention-first-token-lower}, and
\eqref{eq:app-first-token-persistence} proves the claim.
\end{proof}

\begin{lemma}[MLP lower bound]
\label{lem:app-MLP-nondegenerate}
Under the initialization setup in Section~\ref{app:init-setup} and
\eqref{eq:app-activation-nondegeneracy},
\begin{align}
    \frac1{nT}\mathbb E\|\mathcal M_\ell(H_\ell)\|_F^2
    \geq c_\phi\frac1{nT}\mathbb E\|H_\ell\|_F^2.
    \label{eq:app-MLP-lower-H}
\end{align}
If causal masking and
\eqref{eq:app-first-token-input-nondegenerate} also hold, then
\begin{align}
    \frac1{nT}\mathbb E\|\mathcal M_\ell(H_\ell)\|_F^2
    \geq\frac{c_\phi c_0}{T}(1+c_L^2).
    \label{eq:app-MLP-uniform-lower}
\end{align}
\end{lemma}

\begin{proof}
The MLP input $H_\ell$ is independent of $W_{1,\ell}$ and
$W_{2,\ell}$. Conditional on $H_\ell$, each preactivation entry has
law
\begin{align}
    [H_\ell W_{1,\ell}^{\top}]_{tj}
    \overset{d}{=}
    \sqrt{\frac{\|[H_\ell]_{t,:}\|_2^2}{n}}\,Z,
    \qquad Z\sim\mathcal N(0,1).
\end{align}
First integrating over $W_{2,\ell}$, then over $W_{1,\ell}$, gives
\begin{align}
    \frac1{nT}\mathbb E[
        \|\mathcal M_\ell(H_\ell)\|_F^2\mid H_\ell]
    &=\frac1T\sum_{t=1}^{T}
      \mathbb E_Z\!\left[
        \phi\!\left(
          \sqrt{\frac{\|[H_\ell]_{t,:}\|_2^2}{n}}\,Z
        \right)^2
      \right]
    \geq\frac{c_\phi}{nT}\|H_\ell\|_F^2.
\end{align}
Taking expectation proves \eqref{eq:app-MLP-lower-H}.
For the causal case, \eqref{eq:app-H-exact-energy} and
Lemma~\ref{lem:app-attention-nondegenerate-causal} imply
\begin{align}
    \frac1{nT}\mathbb E\|H_\ell\|_F^2
    &=\frac1{nT}\mathbb E\|X_\ell\|_F^2
      +\frac{c_L^2}{nT}
        \mathbb E\|\mathcal A_\ell(X_\ell)\|_F^2
    \geq\frac{c_0}{T}(1+c_L^2),
\end{align}
where the first term is bounded below using
\eqref{eq:app-first-token-persistence}. Substitution into
\eqref{eq:app-MLP-lower-H} gives
\eqref{eq:app-MLP-uniform-lower}.
\end{proof}

\begin{theorem}[Necessary condition for initialization stability]
\label{thm:app-necessary-residual-scaling}
Assume the initialization setup in Section~\ref{app:init-setup}, causal masking,
\eqref{eq:app-activation-nondegeneracy}, and
\eqref{eq:app-first-token-input-nondegenerate}. If
\begin{align}
    \sup_{L,n\geq1}\max_{0\leq\ell\leq L}
    \frac1{nT}\mathbb E\|X_\ell\|_F^2<\infty,
    \label{eq:app-uniform-stability-necessary}
\end{align}
then necessarily
\begin{align}
    L[a_L^2+b_L^2(1+c_L^2)]=O(1).
    \label{eq:app-necessary-depth-scaling}
\end{align}
\end{theorem}

\begin{proof}
Sum \eqref{eq:app-exact-forward-energy} over the blocks and apply
Lemmas~\ref{lem:app-attention-nondegenerate-causal} and
\ref{lem:app-MLP-nondegenerate}. This gives
\begin{align}
    \frac1{nT}\mathbb E\|X_L\|_F^2
    \geq\frac1{nT}\mathbb E\|X_0\|_F^2
       +\frac{c_0}{T}La_L^2
       +\frac{c_\phi c_0}{T}Lb_L^2(1+c_L^2).
    \label{eq:app-necessary-lower-bound}
\end{align}
The left-hand side is uniformly bounded, while $c_0,c_\phi>0$ and all
terms on the right are nonnegative. Thus both $La_L^2$ and
$Lb_L^2(1+c_L^2)$ are bounded, proving the result.
\end{proof}

\begin{corollary}[Necessary and sufficient initialization scaling]
\label{cor:app-necessary-sufficient-scaling}
Under the assumptions of
Theorem~\ref{thm:app-necessary-residual-scaling}, including the
bounded input moment and Lipschitz activation from
Section~\ref{app:init-setup}, \eqref{eq:app-necessary-depth-scaling} is necessary and sufficient for uniform residual-stream stability at
initialization. When $c_L=O(1)$, this condition is equivalent to
$L(a_L^2+b_L^2)=O(1)$ and also ensures the combined bound
\eqref{eq:app-XH-uniform-stability}.
In particular, for $a_L=L^{-\alpha}$ and $b_L=L^{-\beta}$ with
$c_L=O(1)$, initialization is stable if and only if
$\alpha,\beta\geq1/2$.
\end{corollary}

\begin{proof}
Combine Proposition~\ref{prop:app-forward-stability} with
Theorem~\ref{thm:app-necessary-residual-scaling}.
\end{proof}

\subsection{Verification for language-model inputs and activations}
\label{app:input-realization}

We now verify the input assumptions for token embeddings with absolute
sinusoidal positional encoding and the activation lower bound for ReLU,
SiLU, and GELU.

\paragraph{Token and positional embeddings.}
Write $X_0=SE+P$, where $S\in\{0,1\}^{T\times V}$ is a fixed
one-hot token matrix with one nonzero entry in each row,
$E\in\mathbb R^{V\times n}$ is the effective token embedding matrix,
and $P\in\mathbb R^{T\times n}$ is the positional encoding. The
entries of $E$ are independent, centered, and have variance
$\sigma_E^2=O(1)$; $E$ is independent of the hidden weights.
The effective embedding includes any input rescaling used by the
implementation.
For even $n$, the sinusoidal encoding is
\begin{align}
    P_{t,2j+1}&=\sin\!\left(t\,10000^{-2j/n}\right), &
    P_{t,2j+2}&=\cos\!\left(t\,10000^{-2j/n}\right),
    \qquad 0\leq j<n/2.
    \label{eq:app-sinusoidal-encoding}
\end{align}
The verification below is stated for even widths, using one-based
column indices.

\begin{lemma}[Input moment verification]
\label{lem:app-language-input-assumptions}
The preceding input construction satisfies
\begin{align}
    \frac1{nT}\mathbb E\|X_0\|_F^2
    =\frac1n\mathbb E\|[X_0]_{1,:}\|_2^2
    =\sigma_E^2+\frac12.
    \label{eq:app-language-input-energy}
\end{align}
Consequently, the bounded input moment and nonvanishing first-token
energy assumptions hold. One may take $c_0=1/2$ uniformly in width,
or $c_0=\sigma_E^2+1/2$ when $\sigma_E^2$ is width-independent.
\end{lemma}

\begin{proof}
For every token position $t$,
\begin{align}
    \|P_{t,:}\|_2^2
    =\sum_{j=0}^{n/2-1}
      \left[\sin^2\!\left(t\,10000^{-2j/n}\right)
            +\cos^2\!\left(t\,10000^{-2j/n}\right)\right]
    =\frac n2.
\end{align}
Thus $\|P\|_F^2=nT/2$. Each row of $S$ selects an embedding row,
so $\mathbb E\|SE\|_F^2=nT\sigma_E^2$.
Repeated tokens do not affect this calculation, which sums coordinate
squares. Since the embedding entries are centered and $S,P$ are fixed,
$\mathbb E\langle SE,P\rangle_F=0$. Therefore,
\begin{align}
    \frac1{nT}\mathbb E\|SE+P\|_F^2
    =\sigma_E^2+\frac12.
\end{align}
The same calculation for the first row gives the other equality in
\eqref{eq:app-language-input-energy}.
\end{proof}

\paragraph{Activation lower bounds.}
For ReLU and $Z\sim\mathcal N(0,1)$,
\begin{align}
    \mathbb E[\operatorname{ReLU}(\sqrt q Z)^2]=\frac q2.
\end{align}
For $\operatorname{SiLU}(x)=x\sigma(x)$, where $\sigma$ is the
logistic sigmoid, symmetry of $Z$ and $\sigma(-x)=1-\sigma(x)$ give
\begin{align}
    \mathbb E[\operatorname{SiLU}(\sqrt q Z)^2]
    =\frac q2\mathbb E\!\left[
        Z^2\bigl(\sigma(\sqrt q Z)^2+\sigma(-\sqrt q Z)^2\bigr)
      \right]
    \geq\frac q4,
\end{align}
because $s^2+(1-s)^2\geq1/2$.
The same argument applies to the exact GELU,
$\operatorname{GELU}(x)=x\Phi(x)$, where $\Phi$ is the standard
normal cumulative distribution function and
$\Phi(-x)=1-\Phi(x)$. Hence
\begin{align}
    \mathbb E[\operatorname{GELU}(\sqrt q Z)^2]\geq\frac q4.
\end{align}
Thus \eqref{eq:app-activation-nondegeneracy} holds with $c_\phi=1/2$
for ReLU and $c_\phi=1/4$ for SiLU and GELU.

\begin{theorem}[Initialization scaling for causal language Transformers]
\label{thm:app-causal-language-transformer}
Under the initialization of Section~\ref{app:init-setup}, consider causal masking and the token-plus-sinusoidal input construction above, with an activation satisfying \eqref{eq:app-activation-lipschitz} and \eqref{eq:app-activation-nondegeneracy}. Then \eqref{eq:app-necessary-depth-scaling} is necessary and sufficient for uniform residual-stream stability at initialization.
If $c_L=O(1)$, this reduces to $L(a_L^2+b_L^2)=O(1)$ and also
ensures uniform MLP-input moments. Under this stable scaling, the
standard $c_L=a_L$ satisfies
\begin{align}
    \left(\frac1{nT}\mathbb E\left\|
        b_L\sum_{\ell=0}^{L-1}\mathcal I_\ell(X_\ell)
    \right\|_F^2\right)^{1/2}
    =O(L^{-1/2}).
    \label{eq:app-language-standard-interaction-vanishing}
\end{align}
For $c_L=\Theta(1)$ and $b_L=\Theta(L^{-1/2})$, the corresponding
upper bound is $O(1)$.
\end{theorem}

\begin{proof}
Lemma~\ref{lem:app-language-input-assumptions} verifies the input
assumptions. Apply
Corollary~\ref{cor:app-necessary-sufficient-scaling} for stability
and Theorem~\ref{thm:app-interaction-scaling} for interaction.
In the tied case, $L(a_L^2+b_L^2)=O(1)$ implies
$\sqrt L\,|a_Lb_L|=O(L^{-1/2})$.
\end{proof}

\subsection{Full self-attention and Vision Transformer inputs}
\label{app:full-attention}

The sufficient stability condition and accumulated-interaction upper bound derived in Section~\ref{app:init-stability}-\ref{app:init-interaction} do not require causal masking: their attention estimates use only row stochasticity of $P_\ell(X)$ and independence of the initialized value weights. Hence, for full self-attention without normalization,
\begin{align}
    L\left[a_L^2+b_L^2(1+c_L^2)\right]=O(1),
    \qquad
    \frac1{nT}\mathbb E\left\|
        b_L\sum_{\ell=0}^{L-1}\mathcal I_\ell(X_\ell)
    \right\|_F^2
    =O(Lb_L^2c_L^2)
\end{align}
give the same sufficient stability condition and interaction bound.
Causal masking enters only the matching necessity argument through the
first-token attention lower bound. We next show how a nondegenerate
token-Gram matrix can provide an analogous lower bound for full
self-attention, and why this condition is natural for Vision Transformer
inputs.

\paragraph{A conditional lower bound.}
The exact identity \eqref{eq:app-attention-exact-second-moment} can
be written as
\begin{align}
    \frac1{nT}\mathbb E\!\left[
      \|\mathcal A_\ell(X)\|_F^2\mid X,W_{Q,\ell},W_{K,\ell}
    \right]
    =\frac1T\operatorname{tr}\!\left(
      P_\ell(X)\frac{XX^\top}{n}P_\ell(X)^\top
    \right).
    \label{eq:app-full-attention-second-moment}
\end{align}
If $XX^\top/n\succeq\lambda I_T$ for some $\lambda>0$, then
\begin{align}
    \frac1{nT}\mathbb E\!\left[
      \|\mathcal A_\ell(X)\|_F^2\mid X,W_{Q,\ell},W_{K,\ell}
    \right]
    \geq\frac\lambda T\|P_\ell(X)\|_F^2
    \geq\frac\lambda T.
    \label{eq:app-full-attention-nondegenerate}
\end{align}
The last inequality follows because each probability row has squared
Euclidean norm at least $1/T$, so $\|P_\ell(X)\|_F^2\geq1$.
Thus a uniform token-Gram lower bound would provide an alternative to
the causal first-token argument.

\paragraph{Positional embeddings at initialization.}
For Vision Transformer inputs, write $X_0=X_{\mathrm{patch}}+P$,
where $X_{\mathrm{patch}}$ contains the projected patches.
For illustration, suppose the positional entries are i.i.d., centered,
with finite variance $\sigma_P^2>0$, independently of the patch
projection. For fixed $T$, the law of large numbers gives
\begin{align}
    \frac1nPP^\top\xrightarrow[n\to\infty]{\mathbb P}
    \sigma_P^2 I_T.
\end{align}
If also
\begin{align}
    \frac1nX_{\mathrm{patch}}X_{\mathrm{patch}}^\top
    &\xrightarrow[n\to\infty]{\mathbb P}
    \Sigma_{\mathrm{patch}}\succeq0,
    &
    \frac1nX_{\mathrm{patch}}P^\top
    &\xrightarrow[n\to\infty]{\mathbb P}0,
    \label{eq:app-patch-position-assumptions}
\end{align}
then
\begin{align}
    \frac1nX_0X_0^\top
    \xrightarrow[n\to\infty]{\mathbb P}
    \Sigma_{\mathrm{patch}}+\sigma_P^2I_T
    \succeq\sigma_P^2I_T.
    \label{eq:app-vit-input-Gram}
\end{align}
More generally, the same conclusion follows from a deterministic or
random positional representation satisfying
$PP^\top/n\to K_P\succeq\lambda_PI_T$, provided the patch Gram
matrix converges and the patch--position cross terms vanish.
The essential condition in this argument is a nondegenerate limiting
positional Gram matrix, together with the stated cross-term control.

\paragraph{Persistence through depth.}
The token-Gram lower bound can plausibly persist through depth because the
new within-block contributions are centered or positive semidefinite. Indeed,
\begin{align}
    \frac1nH_\ell H_\ell^\top
    &=\frac1nX_\ell X_\ell^\top
      +\frac{c_L}{n}\left[
        X_\ell\mathcal A_\ell(X_\ell)^\top
        +\mathcal A_\ell(X_\ell)X_\ell^\top
      \right]
      +\frac{c_L^2}{n}
       \mathcal A_\ell(X_\ell)\mathcal A_\ell(X_\ell)^\top.
    \label{eq:app-vit-Gram-H}
\end{align}
Conditional centering of $W_{V,\ell}$ makes the attention cross term
zero in expectation. If, for fixed depth,
\begin{align}
    \frac1nX_\ell\mathcal A_\ell(X_\ell)^\top
    \xrightarrow[n\to\infty]{\mathbb P}0,
    \label{eq:app-vit-cross-condition}
\end{align}
then, since the final term in \eqref{eq:app-vit-Gram-H} is positive
semidefinite,
\begin{align}
    \lambda_{\min}\!\left(\frac1nH_\ell H_\ell^\top\right)
    \geq
    \lambda_{\min}\!\left(\frac1nX_\ell X_\ell^\top\right)
    -o_{\mathbb P}(1).
\end{align}
An analogous argument applies to $X_{\ell+1}X_{\ell+1}^\top/n$, with the MLP cross terms centered through $W_{2,\ell}$. This suggests that token-Gram nondegeneracy can propagate across fixed depth. 

These observations suggest that the token-Gram nondegeneracy needed for the full-attention lower bound can persist through depth, which would yield the same matching necessity condition as in the causal case. Establishing this uniformly when width and depth grow jointly requires additional concentration estimates and is left to future work.

\section{Training-Time Analysis}
\label{app:training-analysis}

This appendix develops the training-time analysis. We first present the exact finite-width forward, backward, and parameter-update identities. We then use the Tensor Programs framework and its Master Theorem \cite{yang2021feature} to derive the infinite-width representations of the learned linear fields as $n\to\infty$, with depth and the number of training steps fixed. Building on these representations, we analyze the initialized forward and backward passes and the forward pass after one parameter update to derive sufficient stability conditions. Under these conditions, we then quantify the accumulated attention-to-MLP interaction after one parameter update. 

\subsection{Model, initialization, and notation}
\label{app:train-setup}
Recall from Section~\ref{sec:preliminaries} that we consider a depth-\(L\), width-\(n\) Transformer with single-head attention and no normalization. The sequence length \(T\) is fixed throughout the analysis. Let $X_{\ell}\in\mathbb R^{T\times n}$ denote the residual-stream representation entering layer \(\ell\).

For a fixed input sequence, let $S\in\{0,1\}^{T\times V}$ be its
one-hot token matrix, with one unit in each row and vocabulary
size $V$ fixed independently of width. The input representation at
training step $k$ is
\begin{align}
    X_0^k=SE^k,
    \label{eq:app-train-input-embedding}
\end{align}
where $E^k\in\mathbb R^{V\times n}$ is the trainable token embedding
matrix. Initialize
\begin{align}
    (E^0)_{vj}
    \overset{\mathrm{iid}}{\sim}
    \mathcal N(0,\sigma_E^2),
    \label{eq:app-train-embedding-initialization}
\end{align}
where $\sigma_E^2>0$ is independent of width and depth.
The embedding initialization is independent of the hidden and readout initializations. We omit positional encoding in the training-time analysis. 

For each layer \(\ell\), define the query, key, and value matrices by
\begin{align}
Q_{\ell} &= X_{\ell}W_{Q,\ell}^{\top}, &
K_{\ell} &= X_{\ell}W_{K,\ell}^{\top}, &
V_{\ell} &= X_{\ell}W_{V,\ell}^{\top},
\label{eq:app-train-QKV-definition}
\end{align}
where \(Q_{\ell},K_{\ell},V_{\ell}\in\mathbb R^{T\times n}\). In particular, the value dimension equals the residual width \(n\), so the value mixture can be added directly to the residual stream. We define the attention logits, attention weights, and attention output by
\begin{align}
S_{\ell} &:= \frac{1}{n} Q_{\ell}K_{\ell}^{\top} \in\mathbb R^{T\times T}, &
P_{\ell} &:= \operatorname{softmax}(S_{\ell}) \in\mathbb R^{T\times T},
\label{eq:app-train-attention-score-definition} \\
A_{\ell} &:= P_{\ell}V_{\ell} \in\mathbb R^{T\times n}.
\label{eq:app-train-attention-output}
\end{align}
Thus, the single-head attention map is
\begin{align}
\mathcal A_{\ell}(X_{\ell}) = A_{\ell}
= \operatorname{softmax}\left(\frac{Q_{\ell}K_{\ell}^{\top}}{n}\right) V_{\ell}.
\label{eq:app-train-attention-definition}
\end{align}
The softmax is applied rowwise. A deterministic attention mask may be included inside the softmax and is omitted from the notation unless needed explicitly. We use the \(1/n\) attention-logit scaling from the \(\mu\)P parameterization. We omit a separate attention output projection as a modeling choice. The value matrix is initialized and trained directly; it is not identified with the product of independently initialized value and output matrices.

The input to the MLP is
\begin{align}
H_{\ell} = X_{\ell} + c_L A_{\ell}.
\label{eq:app-train-H-definition}
\end{align}
To streamline the mean-field notation, we relabel the MLP weights as
\begin{align}
    W_{U,\ell}:=W_{1,\ell},
    \qquad W_{M,\ell}:=W_{2,\ell}.
\end{align}
Thus, the MLP preactivation, postactivation, and output are given by
\begin{align}
U_{\ell} &:= H_{\ell}W_{U,\ell}^{\top}, &
\Phi_{\ell} &:= \phi(U_{\ell}), &
M_{\ell} &:= \Phi_{\ell}W_{M,\ell}^{\top},
\label{eq:app-train-MLP-intermediates}
\end{align}
where \(H_{\ell},U_{\ell},\Phi_{\ell},M_{\ell} \in\mathbb R^{T\times n}\). Hence,
\begin{align}
\mathcal M_{\ell}(H_{\ell}) = M_{\ell}.
\end{align}

The residual block considered in this paper is
\begin{align}
X_{\ell+1} = X_{\ell} + a_L A_{\ell} + b_L M_{\ell},
\label{eq:app-train-X-definition}
\end{align}
The standard sequential parameterization sets $c_L=a_L$. We instead treat the interaction coefficient $c_L$ separately from the outer residual multipliers $a_L,b_L$. In the analysis below, $c_L$ is a deterministic coefficient, fixed during the update and satisfying $c_L=O(1)$. This includes both the tied choice and an independent order-one coefficient. Input-dependent learned gates require additional derivative terms and are not covered by the scalar-coefficient calculation.

The entries of all weight matrices are initialized independently according to
\begin{align}
(W_{\theta,\ell}^{0})_{ij} \overset{\mathrm{iid}}{\sim} \mathcal N(0,n^{-1}), \qquad \theta\in\{Q,K,V,U,M\},
\label{eq:app-train-weight-initialization}
\end{align}
independently across matrices and layers. Biases are omitted. All hidden matrices have shape $n\times n$. The input is independent of the hidden initialization. We use the output-based MLP weight notation $W_{U,\ell}:=W_{1,\ell}$ and $W_{M,\ell}:=W_{2,\ell}$, matching the two MLP matrices in the main paper. Thus $\eta_U$ and $\eta_M$ are the learning rates of $W_{1,\ell}$ and $W_{2,\ell}$, respectively.

\subsection{Loss, scaled adjoints, and gradient-descent updates}
\label{app:train-gradients}

With the model and initialization fixed, we now specify the loss, scaled
adjoints, and gradient-descent dynamics used throughout the training-time
analysis.

Given the final residual-stream representation
$X_L\in\mathbb R^{T\times n}$, define the tokenwise network output by
\begin{align}
f
:=
X_LW_{\mathrm{out}}^\top
\in\mathbb R^{T\times C},
\label{eq:app-train-network-output}
\end{align}
where $C$ is fixed as $n\to\infty$. Following the $\mu\mathrm{P}$ readout
scaling, initialize
\begin{align}
(W_{\mathrm{out}}^0)_{ij}
\overset{\mathrm{iid}}{\sim}
\mathcal N(0,n^{-2}).
\label{eq:app-train-readout-initialization}
\end{align}
The sample loss is
\begin{align}
\mathcal L
:=
\ell_{\mathrm{loss}}(f,y),
\label{eq:app-train-sample-loss}
\end{align}
where $\ell_{\mathrm{loss}}$ may include any fixed task-dependent token
selection, masking, or aggregation applied to $f$. We assume that the output gradient is Lipschitz:
\begin{align}
\left\|
\nabla_1\ell_{\mathrm{loss}}(f,y)
-
\nabla_1\ell_{\mathrm{loss}}(f',y)
\right\|_F
\leq
C_{\mathrm{loss}}
\|f-f'\|_F.
\label{eq:app-train-loss-gradient-lipschitz}
\end{align}

\begin{remark}
For softmax cross-entropy,
$\operatorname{CE}(z,y)
=-\log(\operatorname{softmax}(z)^\top y)$,
the Hessian is
\begin{align}
\nabla_z^2\operatorname{CE}
=
\operatorname{diag}(p)-pp^\top,
\qquad
p=\operatorname{softmax}(z),
\end{align}
whose operator norm is at most $1/4$. Hence its gradient is globally
$1/4$-Lipschitz in the operator norm and $1/2$-Lipschitz in the Frobenius
norm. For squared loss,
\begin{align}
\ell_{\mathrm{loss}}(f,y)
=
\frac12\|f-y\|_F^2,
\end{align}
we have
$\nabla_f\ell_{\mathrm{loss}}=f-y$
and may take $C_{\mathrm{loss}}=1$.
\end{remark}

\paragraph{Scaled adjoints.}

Define the output adjoint by
\begin{align}
\delta f
:=
\nabla_1\ell_{\mathrm{loss}}(f,y)
\in\mathbb R^{T\times C}.
\label{eq:app-train-delta-f-definition}
\end{align}
For every residual-stream variable $X_\ell$, define
\begin{align}
\delta X_\ell
:=
n\nabla_{X_\ell}\mathcal L.
\label{eq:app-train-delta-X-definition}
\end{align}
Since $f=X_LW_{\mathrm{out}}^\top$, the terminal residual-stream adjoint is
\begin{align}
\delta X_L
=
n\,\delta f\,W_{\mathrm{out}}.
\label{eq:app-train-terminal-adjoint}
\end{align}
Under \eqref{eq:app-train-readout-initialization},
$nW_{\mathrm{out}}^0$ has order-one entries. The corresponding
initialization bound for $\delta X_L$ is established below, and we assume
the terminal adjoint remains uniformly bounded over the fixed training
horizons considered in the subsequent analysis.

Assume $a_L,b_L>0$. For the internal MLP variables, define the
coefficient-stripped adjoints by
\begin{align}
\delta Y
:=
b_L^{-1}n\nabla_Y\mathcal L,
\qquad
Y\in\{M_\ell,\Phi_\ell,U_\ell,H_\ell\}.
\label{eq:app-train-MLP-rescaled-adjoints}
\end{align}
For the internal attention variables, define
\begin{align}
\delta Y
:=
a_L^{-1}n\nabla_Y\mathcal L,
\qquad
Y\in\{A_\ell,Q_\ell,K_\ell,V_\ell\}.
\label{eq:app-train-attention-rescaled-adjoints}
\end{align}
For the fixed-dimensional attention matrices, define
\begin{align}
\delta P_\ell
&:=
a_L^{-1}\nabla_{P_\ell}\mathcal L,
&
\delta S_\ell
&:=
a_L^{-1}\nabla_{S_\ell}\mathcal L.
\label{eq:app-train-attention-score-adjoints}
\end{align}
The factor $n$ is omitted from $\delta P_\ell$ and $\delta S_\ell$ because
$P_\ell,S_\ell\in\mathbb R^{T\times T}$ and $T$ is fixed. These
normalizations keep the residual multipliers $a_L$ and $b_L$ explicit in
the backward equations. In particular, the attention-output adjoint below
contains the additional ratio $b_Lc_L/a_L$.

\paragraph{MLP backward pass.}

From \eqref{eq:app-train-X-definition}, we have
\begin{align}
\delta M_\ell
=
b_L^{-1}n\nabla_{M_\ell}\mathcal L
=
\delta X_{\ell+1}.
\label{eq:app-train-delta-M}
\end{align}
Backpropagating through the MLP gives
\begin{align}
\delta\Phi_\ell
&=
\delta M_\ell W_{M,\ell},
\label{eq:app-train-delta-Phi} \\
\delta U_\ell
&=
\delta\Phi_\ell\odot\phi'(U_\ell),
\label{eq:app-train-delta-U} \\
\delta H_\ell
&=
\delta U_\ell W_{U,\ell}.
\label{eq:app-train-delta-H}
\end{align}
Equivalently,
\begin{align}
\delta H_\ell
=
\left[
\left(
\delta X_{\ell+1}W_{M,\ell}
\right)
\odot
\phi'(U_\ell)
\right]
W_{U,\ell}.
\label{eq:app-train-delta-H-expanded}
\end{align}
Hence
\begin{align}
n\nabla_{H_\ell}\mathcal L
=
b_L\delta H_\ell.
\label{eq:app-train-actual-delta-H}
\end{align}

\paragraph{Adjoint of the attention output.}

The attention output $A_\ell$ reaches the loss through the residual update
and through the MLP input
$H_\ell=X_\ell+c_LA_\ell$. Therefore
\begin{align}
n\nabla_{A_\ell}\mathcal L
&=
a_L\delta X_{\ell+1}
+
c_L\,n\nabla_{H_\ell}\mathcal L
\nonumber\\
&=
a_L\delta X_{\ell+1}
+
b_Lc_L\delta H_\ell.
\label{eq:app-train-actual-delta-A}
\end{align}
Thus
\begin{align}
\delta A_\ell
=
\delta X_{\ell+1}
+
\frac{b_Lc_L}{a_L}\delta H_\ell,
\label{eq:app-train-delta-A}
\end{align}

\paragraph{Attention backward pass.}

Since $A_\ell=P_\ell V_\ell$, the value and attention-weight adjoints are
\begin{align}
\delta V_\ell
&=
P_\ell^\top\delta A_\ell,
\label{eq:app-train-delta-V} \\
\delta P_\ell
&=
\frac1n\delta A_\ell V_\ell^\top.
\label{eq:app-train-delta-P}
\end{align}
Because the softmax is applied rowwise,
\begin{align}
\delta S_\ell
=
P_\ell\odot
\left(
\delta P_\ell
-
\left[
(\delta P_\ell\odot P_\ell)\mathbf 1_T
\right]
\mathbf 1_T^\top
\right).
\label{eq:app-train-delta-S}
\end{align}
Equivalently, for $i,j\in[T]$,
\begin{align}
(\delta S_\ell)_{ij}
=
\frac{(P_\ell)_{ij}}{n}
\left\langle
(\delta A_\ell)_{i,:},
(V_\ell)_{j,:}-(A_\ell)_{i,:}
\right\rangle.
\label{eq:app-train-delta-S-token}
\end{align}
Using
$S_\ell=n^{-1}Q_\ell K_\ell^\top$ then gives
\begin{align}
\delta Q_\ell
=
\delta S_\ell K_\ell,
\qquad
\delta K_\ell
=
\delta S_\ell^\top Q_\ell.
\label{eq:app-train-delta-QK}
\end{align}

\paragraph{Residual-stream backward recursion.}

Define the coefficient-stripped backward fields induced by the query, key,
and value projections:
\begin{align}
\delta X_{Q,\ell}
&:=
\delta Q_\ell W_{Q,\ell},
&
\delta X_{K,\ell}
&:=
\delta K_\ell W_{K,\ell},
&
\delta X_{V,\ell}
&:=
\delta V_\ell W_{V,\ell}.
\label{eq:app-train-QKV-induced-backward-fields}
\end{align}
The residual-stream adjoint satisfies
\begin{align}
\delta X_\ell
=
\delta X_{\ell+1}
+
b_L\delta H_\ell
+
a_L
\left(
\delta X_{Q,\ell}
+
\delta X_{K,\ell}
+
\delta X_{V,\ell}
\right).
\label{eq:app-train-delta-X-recursion}
\end{align}

\paragraph{Parameter gradients.}

The parameter gradients are
\begin{align}
    \nabla_E\mathcal L
    &=
    \frac1n S^\top\delta X_0,
    \label{eq:app-train-grad-E}\\
    \nabla_{W_{M,\ell}}\mathcal L
    &=
    \frac{b_L}{n}\delta M_\ell^\top\Phi_\ell,
    \label{eq:app-train-grad-WM}\\
    \nabla_{W_{U,\ell}}\mathcal L
    &=
    \frac{b_L}{n}\delta U_\ell^\top H_\ell,
    \label{eq:app-train-grad-WU}\\
    \nabla_{W_{Q,\ell}}\mathcal L
    &=
    \frac{a_L}{n}\delta Q_\ell^\top X_\ell,
    \label{eq:app-train-grad-WQ}\\
    \nabla_{W_{K,\ell}}\mathcal L
    &=
    \frac{a_L}{n}\delta K_\ell^\top X_\ell,
    \label{eq:app-train-grad-WK}\\
    \nabla_{W_{V,\ell}}\mathcal L
    &=
    \frac{a_L}{n}\delta V_\ell^\top X_\ell,
    \label{eq:app-train-grad-WV}\\
    \nabla_{W_{\mathrm{out}}}\mathcal L
    &=
    (\delta f)^\top X_L.
    \label{eq:app-train-grad-Wout}
\end{align}
The embedding gradient sums the residual-input gradients over
occurrences of each token. The MLP and attention gradients carry
the outer residual multipliers $b_L$ and $a_L$, respectively.

\paragraph{Gradient-descent updates.}

Following the $\mu\mathrm P$ scaling, we use learning rates
$n\eta_E$ for the embedding, $\eta_\theta$ for the hidden weights
$\theta\in\{Q,K,V,U,M\}$, and $\eta_{\mathrm{out}}/n$ for the
readout. The coefficients
$\eta_E,\eta_\theta,\eta_{\mathrm{out}}\geq0$ are independent of
width and fixed throughout training. All parameters are updated
simultaneously. For $k\geq1$,
\begin{align}
    E^k
    &=
    E^{k-1}
    -\eta_E S^\top\delta X_0^{k-1},
    \label{eq:app-train-E-update}\\
    W_{M,\ell}^k
    &=
    W_{M,\ell}^{k-1}
    -\eta_M\frac{b_L}{n}
      (\delta M_\ell^{k-1})^\top\Phi_\ell^{k-1},
    \label{eq:app-train-WM-update}\\
    W_{U,\ell}^k
    &=
    W_{U,\ell}^{k-1}
    -\eta_U\frac{b_L}{n}
      (\delta U_\ell^{k-1})^\top H_\ell^{k-1},
    \label{eq:app-train-WU-update}\\
    W_{Q,\ell}^k
    &=
    W_{Q,\ell}^{k-1}
    -\eta_Q\frac{a_L}{n}
      (\delta Q_\ell^{k-1})^\top X_\ell^{k-1},
    \label{eq:app-train-WQ-update}\\
    W_{K,\ell}^k
    &=
    W_{K,\ell}^{k-1}
    -\eta_K\frac{a_L}{n}
      (\delta K_\ell^{k-1})^\top X_\ell^{k-1},
    \label{eq:app-train-WK-update}\\
    W_{V,\ell}^k
    &=
    W_{V,\ell}^{k-1}
    -\eta_V\frac{a_L}{n}
      (\delta V_\ell^{k-1})^\top X_\ell^{k-1},
    \label{eq:app-train-WV-update}\\
    W_{\mathrm{out}}^k
    &=
    W_{\mathrm{out}}^{k-1}
    -\frac{\eta_{\mathrm{out}}}{n}
      (\delta f^{k-1})^\top X_L^{k-1}.
    \label{eq:app-train-Wout-update}
\end{align}
Unrolling from initialization gives
\begin{align}
    E^k
    &=
    E^0-\eta_E\sum_{s=0}^{k-1}S^\top\delta X_0^s,
    \label{eq:app-train-cumulative-E}\\
    W_{M,\ell}^k
    &=
    W_{M,\ell}^0
    -\frac{\eta_Mb_L}{n}
      \sum_{s=0}^{k-1}(\delta M_\ell^s)^\top\Phi_\ell^s,
    \label{eq:app-train-cumulative-WM}\\
    W_{U,\ell}^k
    &=
    W_{U,\ell}^0
    -\frac{\eta_Ub_L}{n}
      \sum_{s=0}^{k-1}(\delta U_\ell^s)^\top H_\ell^s,
    \label{eq:app-train-cumulative-WU}\\
    W_{Q,\ell}^k
    &=
    W_{Q,\ell}^0
    -\frac{\eta_Qa_L}{n}
      \sum_{s=0}^{k-1}(\delta Q_\ell^s)^\top X_\ell^s,
    \label{eq:app-train-cumulative-WQ}\\
    W_{K,\ell}^k
    &=
    W_{K,\ell}^0
    -\frac{\eta_Ka_L}{n}
      \sum_{s=0}^{k-1}(\delta K_\ell^s)^\top X_\ell^s,
    \label{eq:app-train-cumulative-WK}\\
    W_{V,\ell}^k
    &=
    W_{V,\ell}^0
    -\frac{\eta_Va_L}{n}
      \sum_{s=0}^{k-1}(\delta V_\ell^s)^\top X_\ell^s,
    \label{eq:app-train-cumulative-WV}\\
    W_{\mathrm{out}}^k
    &=
    W_{\mathrm{out}}^0
    -\frac{\eta_{\mathrm{out}}}{n}
      \sum_{s=0}^{k-1}(\delta f^s)^\top X_L^s.
    \label{eq:app-train-cumulative-Wout}
\end{align}

\subsection{Tensor-program limit and mean-field feature dynamics}
\label{app:train-mean-field}

For fixed depth $L$ and training horizon $K$, substituting the cumulative parameter updates into the forward and backward equations expresses the training dynamics as a Tensor Program (TP). Its Master Theorem then identifies the infinite-width empirical limits with expectations over the corresponding mean-field variables. We then apply its limiting rules to the learned linear fields to obtain their mean-field dynamics, and combine these with the embedding, attention, residual, and readout relations to close the full Transformer training dynamics.

\subsubsection{Tensor-program representation and empirical convergence}
\label{app:train-tp-convergence}
Fix the depth $L$, sequence length $T$, vocabulary size $V$, output dimension $C$, and training horizon $K$, and let $n\to\infty$. We work under the model, initialization, and batch-size-one gradient-descent setup of Sections~\ref{app:train-setup} and~\ref{app:train-gradients}, including the trainable embedding and readout and the stated width scalings of all learning rates. All coefficients other than the width $n$ are held fixed.

A map $\psi$ is pseudo-Lipschitz if there exist $p\geq0$ and $C_\psi<\infty$ such that
\begin{align}
|\psi(u)-\psi(v)|
\leq C_\psi
\bigl(1+|u|^p+|v|^p\bigr)|u-v|.
\label{eq:app-train-pseudo-Lipschitz}
\end{align}
We additionally assume $\phi\in C^2(\mathbb R)$ with bounded first and second derivatives and retain the loss-gradient regularity condition
\eqref{eq:app-train-loss-gradient-lipschitz}. That is, $\phi$, $\phi'$, and $\nabla_1 \ell(f,y)$ are Lipschitz continuous.

After substituting the cumulative parameter updates, the resulting computation uses only initialized Gaussian matrix multiplications and their transposes, coordinatewise operations, and empirical averages over width, and hence falls within the TP framework of \cite[Definition~G.1]{yang2021feature}.

\begin{proposition}[Tensor-program representation and empirical convergence]
\label{prop:app-train-tp-convergence}
Fix the depth $L$ and training horizon $K$, and let $n\to\infty$.
Assume that $\phi$, $\phi'$, and the loss gradient are Lipschitz.
Then the Transformer training computation under the $\mu$P
initialization and updates in
Sections~\ref{app:train-setup}--\ref{app:train-gradients}, through step $K$, admits a finite Tensor-Program representation. Let
$z_n^1,\ldots,z_n^r\in\mathbb R^n$ be any fixed collection of vectors
in this program, and let $\bar z^1,\ldots,\bar z^r$ be their joint
Tensor-Program representatives
\cite[Definition~G.3]{yang2021feature}. For every pseudo-Lipschitz
$\psi:\mathbb R^r\to\mathbb R$,
\begin{align}
\frac1n\sum_{j=1}^n
\psi\bigl((z_n^1)_j,\ldots,(z_n^r)_j\bigr)
\xrightarrow[n\to\infty]{\mathrm{a.s.}}
\mathbb E\left[
\psi(\bar z^1,\ldots,\bar z^r)
\right].
\label{eq:app-train-tp-empirical-convergence}
\end{align}
Every scalar variable in the program converges a.s. to its deterministic Tensor-Program limit.
\end{proposition}

\begin{proof}
The rows of $E^0$ and $nW_{\mathrm{out}}^0$ form the initial Gaussian
vectors, independently of the hidden Gaussian matrices. The cumulative
embedding update \eqref{eq:app-train-cumulative-E} gives
\begin{align}
    E^k=E^0-\eta_E\sum_{s<k}S^\top\delta X_0^s,
    \qquad
    X_0^k=SE^0-\eta_E\sum_{s<k}SS^\top\delta X_0^s.
    \label{eq:app-train-tp-input-history}
\end{align}
Since $S$ has fixed dimensions, these are finite linear combinations of
initial embedding vectors and previously computed adjoints.

For a hidden map $Y^k=Z^kW^{k\top}$ and its induced backward field
$\delta Z^k=\delta Y^kW^k$, let $\rho\in\{a_L,b_L\}$ be its residual
multiplier and $\eta$ its learning-rate coefficient. Substitution of the weight update yields
\begin{align}
    Y^k
    &=Z^kW^{0\top}
      -\eta\rho\sum_{s<k}
       \left(\frac1nZ^kZ^{s\top}\right)\delta Y^s,
    \label{eq:app-train-tp-linear-forward-compilation}\\
    \delta Z^k
    &=\delta Y^kW^0
      -\eta\rho\sum_{s<k}
       \left(\frac1n\delta Y^k\delta Y^{s\top}\right)Z^s.
    \label{eq:app-train-tp-linear-backward-compilation}
\end{align}
The first terms are initialized-matrix multiplications. Each entry of a
kernel is a coordinate average, and multiplication by that kernel is a
finite linear combination of token rows with scalar coefficients.

Attention uses the same operations. In particular,
\begin{align}
    (S_\ell^k)_{tu}
    &=\frac1n\sum_{j=1}^n(Q_\ell^k)_{tj}(K_\ell^k)_{uj},
    &
    (\delta P_\ell^k)_{tu}
    &=\frac1n\sum_{j=1}^n(\delta A_\ell^k)_{tj}(V_\ell^k)_{uj}.
\end{align}
Softmax is a continuous function of finitely many score scalars.
Attention mixing, activation, residual addition, and their backward
operations are coordinatewise functions of vectors and previously
computed scalars.

For the readout, \eqref{eq:app-train-cumulative-Wout} gives
\begin{align}
    f^k
    &=\frac1nX_L^k(nW_{\mathrm{out}}^0)^\top
      -\eta_{\mathrm{out}}\sum_{s<k}
       \left(\frac1nX_L^kX_L^{s\top}\right)\delta f^s,
    \label{eq:app-train-tp-readout-forward}\\
    \delta X_L^k
    &=\delta f^k(nW_{\mathrm{out}}^0)
      -\eta_{\mathrm{out}}\sum_{s<k}
       \delta f^k(\delta f^s)^\top X_L^s.
    \label{eq:app-train-tp-readout-backward}
\end{align}
Thus the output entries are coordinate averages, the output gradient is
a continuous function of these scalars, and the terminal adjoint is a
finite linear combination of program vectors. The cumulative update also
expresses each row of $nW_{\mathrm{out}}^k$ as such a linear combination.

For fixed $L,T,V,C,K$, the construction has finitely many instructions.
Functions involving vector coordinates are pseudo-Lipschitz jointly in
those coordinates and their scalar arguments; scalar-only functions are
continuous. These properties verify Setup~G.2 and Assumption~L.4 of
\cite{yang2021feature}. Theorem~G.4 of that reference therefore gives
\eqref{eq:app-train-tp-empirical-convergence} and scalar convergence.
\end{proof}

Throughout this section, bars denote the joint Tensor-Program representatives from Proposition~\ref{prop:app-train-tp-convergence}. For $Y^k\in\mathbb R^{T\times n}$, let $\bar y^k\in\mathbb R^T$ collect the representative coordinates of its rows. Applying Proposition~\ref{prop:app-train-tp-convergence} to coordinate products gives
\begin{align}
\frac1nY^kZ^{s\top}
\xrightarrow[n\to\infty]{\mathrm{a.s.}}
\mathbb E[\bar y^k\bar z^{s\top}].
\label{eq:app-train-tp-cross-kernel-limit}
\end{align}
For same-field moments, we write
\begin{align}
\bar C_{y,\ell}^{k,s}
:=\mathbb E[\bar y_\ell^k\bar y_\ell^{s\top}],
\label{eq:app-train-moment-kernel-convention}
\end{align}
which denotes an uncentered second-moment kernel. Bars on fixed-dimensional scalar arrays denote their deterministic limits, and sums over $s<k$ mean $s=0,\ldots,k-1$.

\subsubsection{Query dynamics as a representative example}
\label{app:train-query-representative-example}

We use the query field as a representative example of the Tensor-Program
limiting rules. Substituting the cumulative query-weight update separates
each forward and backward field into an initialized-weight term and an
explicit learning drift. The former is determined by the
\textnormal{ZHat}/\textnormal{ZDot} rules, while the latter follows from
empirical-kernel convergence.

\paragraph{Finite-width identities.}
Fix a layer $\ell$ and define
\begin{align}
Q_\ell^{k\mid0}
&:=X_\ell^kW_{Q,\ell}^{0\top},
\label{eq:app-train-initial-query-field}\\
\delta X_{Q,\ell}^{k\mid0}
&:=\delta Q_\ell^kW_{Q,\ell}^0,
\label{eq:app-train-initial-query-backward-field}\\
C_{X,\ell}^{k,s}
&:=\frac1nX_\ell^kX_\ell^{s\top},
\label{eq:app-train-C-X-definition}\\
C_{\delta Q,\ell}^{k,s}
&:=\frac1n\delta Q_\ell^k\delta Q_\ell^{s\top}.
\label{eq:app-train-C-deltaQ-definition}
\end{align}
The superscript $k\mid0$ indicates that the step-$k$ input or adjoint is
evaluated using the initialized query matrix. Substituting
\eqref{eq:app-train-cumulative-WQ} gives the exact identities
\begin{align}
Q_\ell^k
&=Q_\ell^{k\mid0}
-\eta_Qa_L\sum_{s<k}
C_{X,\ell}^{k,s}\delta Q_\ell^s,
\label{eq:app-train-query-finite-matrix-dynamics}\\
\delta X_{Q,\ell}^k
&=\delta X_{Q,\ell}^{k\mid0}
-\eta_Qa_L\sum_{s<k}
C_{\delta Q,\ell}^{k,s}X_\ell^s.
\label{eq:app-train-query-backward-finite-dynamics}
\end{align}

\begin{lemma}[Query mean-field dynamics]
\label{lem:app-train-query-joint-representation}
Under Proposition~\ref{prop:app-train-tp-convergence}, the initialized-weight
fields $Q_\ell^{k\mid0}$ and $\delta X_{Q,\ell}^{k\mid0}$ admit the
mean-field representations
\begin{align}
\bar q_\ell^{k\mid0}
&=
\xi_{Q,\ell}^k
+\sum_{s<k}
R_{x,\zeta_Q,\ell}^{k,s}\delta\bar q_\ell^s,
\label{eq:app-train-query-forward-initial-decomposition}\\
\delta\bar x_{Q,\ell}^{k\mid0}
&=
\zeta_{Q,\ell}^k
+\sum_{s\leq k}
R_{\delta q,\xi_Q,\ell}^{k,s}\bar x_\ell^s.
\label{eq:app-train-query-backward-initial-decomposition}
\end{align}
Here $\xi_{Q,\ell}^k,\zeta_{Q,\ell}^k\in\mathbb R^T$ are the centered
Gaussian components associated with the forward and backward uses of
$W_{Q,\ell}^0$, with covariances
\begin{equation}
\mathbb E\left[\xi_{Q,\ell}^k\xi_{Q,\ell}^{s\top}\right]
=\bar C_{x,\ell}^{k,s},
\qquad
\mathbb E\left[\zeta_{Q,\ell}^k\zeta_{Q,\ell}^{s\top}\right]
=\bar C_{\delta q,\ell}^{k,s}.
\label{eq:app-train-query-Gaussian-covariances}
\end{equation}
The response matrices are
\begin{equation}
R_{x,\zeta_Q,\ell}^{k,s}
:=
\mathbb E\left[D_{\zeta_{Q,\ell}^s}\bar x_\ell^k\right],
\quad s<k;
\qquad
R_{\delta q,\xi_Q,\ell}^{k,s}
:=
\mathbb E\left[D_{\xi_{Q,\ell}^s}\delta\bar q_\ell^k\right],
\quad s\leq k,
\label{eq:app-train-query-response-matrices}
\end{equation}
and are zero outside the indicated ranges. Consequently, the learned
query fields satisfy
\begin{align}
\bar q_\ell^k
&=
\xi_{Q,\ell}^k
+\sum_{s<k}
\left[
R_{x,\zeta_Q,\ell}^{k,s}
-\eta_Qa_L\bar C_{x,\ell}^{k,s}
\right]
\delta\bar q_\ell^s,
\label{eq:app-train-query-mf-matrix}\\
\delta\bar x_{Q,\ell}^k
&=
\zeta_{Q,\ell}^k
+\sum_{s\leq k}
R_{\delta q,\xi_Q,\ell}^{k,s}\bar x_\ell^s
-\eta_Qa_L\sum_{s<k}
\bar C_{\delta q,\ell}^{k,s}\bar x_\ell^s.
\label{eq:app-train-query-backward-mf-matrix}
\end{align}
The forward and backward Gaussian families are independent of one
another and of the Gaussian families associated with distinct initialized
matrices.
\end{lemma}

\begin{proof}
We apply the Tensor-Program rules
\cite[Definition~G.3]{yang2021feature} directly to the initialized-weight
terms in
\eqref{eq:app-train-query-finite-matrix-dynamics} and
\eqref{eq:app-train-query-backward-finite-dynamics}.

For the forward field
\begin{equation*}
Q_\ell^{k\mid0}
=X_\ell^kW_{Q,\ell}^{0\top},
\end{equation*}
the earlier uses of the same initialized matrix in the opposite
orientation are
\begin{equation*}
\delta X_{Q,\ell}^{s\mid0}
=\delta Q_\ell^sW_{Q,\ell}^0,
\qquad s<k.
\end{equation*}
Their input representatives are $\delta\bar q_\ell^s$, and their
Gaussian components are $\zeta_{Q,\ell}^s$. The
\textnormal{ZHat} rule contributes the centered Gaussian field
$\xi_{Q,\ell}^k$, while the \textnormal{ZDot} rule contributes, for
token $t$,
\begin{equation}
\sum_{s<k}\sum_{u=1}^T
\mathbb E\left[
\frac{\partial(\bar x_\ell^k)_t}
{\partial(\zeta_{Q,\ell}^s)_u}
\right]
(\delta\bar q_\ell^s)_u.
\label{eq:app-train-query-forward-token-TP-rule}
\end{equation}
Here the derivative is taken with respect to the corresponding Gaussian
argument in the recursively constructed Tensor-Program representation,
with the remaining Gaussian arguments and deterministic limiting scalars
held fixed \cite[Remark~L.1]{yang2021feature}. Collecting the token
coordinates gives
\eqref{eq:app-train-query-forward-initial-decomposition}, with the
response defined in \eqref{eq:app-train-query-response-matrices}.

For the backward field
\begin{equation*}
\delta X_{Q,\ell}^{k\mid0}
=\delta Q_\ell^kW_{Q,\ell}^0,
\end{equation*}
the opposite-orientation uses are now
\begin{equation*}
Q_\ell^{s\mid0}
=X_\ell^sW_{Q,\ell}^{0\top},
\qquad s\leq k,
\end{equation*}
because the step-$k$ forward pass precedes its backward pass. Their input
representatives are $\bar x_\ell^s$, and their Gaussian components are
$\xi_{Q,\ell}^s$. Thus \textnormal{ZDot} contributes
\begin{equation}
\sum_{s\leq k}\sum_{u=1}^T
\mathbb E\left[
\frac{\partial(\delta\bar q_\ell^k)_t}
{\partial(\xi_{Q,\ell}^s)_u}
\right]
(\bar x_\ell^s)_u,
\label{eq:app-train-query-backward-token-TP-rule}
\end{equation}
which gives
\eqref{eq:app-train-query-backward-initial-decomposition}, with the
response again defined in
\eqref{eq:app-train-query-response-matrices}. The inclusion of $s=k$
reflects the within-step ordering of the forward and backward
computations.

The \textnormal{ZHat} rule gives the Gaussian covariances in
\eqref{eq:app-train-query-Gaussian-covariances} and the stated
independence structure.

It remains to account for the explicit learning drifts. By
\eqref{eq:app-train-tp-cross-kernel-limit},
\begin{equation}
C_{X,\ell}^{k,s}
\xrightarrow{\mathrm{a.s.}}
\bar C_{x,\ell}^{k,s},
\qquad
C_{\delta Q,\ell}^{k,s}
\xrightarrow{\mathrm{a.s.}}
\bar C_{\delta q,\ell}^{k,s}.
\end{equation}
Substituting these limits together with
\eqref{eq:app-train-query-forward-initial-decomposition} and
\eqref{eq:app-train-query-backward-initial-decomposition} into
\eqref{eq:app-train-query-finite-matrix-dynamics} and
\eqref{eq:app-train-query-backward-finite-dynamics} gives
\eqref{eq:app-train-query-mf-matrix} and
\eqref{eq:app-train-query-backward-mf-matrix}.
\end{proof}

The query calculation separates the two effects of training:
opposite-orientation reuse of the initialized matrix generates the
response terms through \textnormal{ZDot}, while the parameter updates
generate the explicit learning drifts through the limiting empirical
kernels. The same two mechanisms apply to every learned linear field.

\subsubsection{Extension to all learned linear fields}
\label{app:train-generic-linear-field-dynamics}

The query calculation depends only on the structure of a learned linear
map, its transposed use in backpropagation, and its cumulative parameter
update. The same Tensor-Program rules therefore apply to every learned
linear field in the Transformer.

For each $\theta\in \{Q,K,V,U,M\}$, write
\begin{equation}
Y_{\theta,\ell}^k
=Z_{\theta,\ell}^kW_{\theta,\ell}^{k\top},
\qquad
\delta Z_{\theta,\ell}^k
=\delta Y_{\theta,\ell}^kW_{\theta,\ell}^k,
\label{eq:app-train-generic-linear-forward-backward}
\end{equation}
with
\begin{equation}
\begin{array}{c|c|c|c|c|c}
\theta & Z_{\theta,\ell} & Y_{\theta,\ell}
& \delta Y_{\theta,\ell} & \delta Z_{\theta,\ell}
& \rho_{\theta,L} \\ \hline
Q & X_\ell & Q_\ell & \delta Q_\ell & \delta X_{Q,\ell} & a_L \\
K & X_\ell & K_\ell & \delta K_\ell & \delta X_{K,\ell} & a_L \\
V & X_\ell & V_\ell & \delta V_\ell & \delta X_{V,\ell} & a_L \\
U & H_\ell & U_\ell & \delta U_\ell & \delta H_\ell & b_L \\
M & \Phi_\ell & M_\ell & \delta M_\ell & \delta\Phi_\ell & b_L
\end{array}
\label{eq:app-train-linear-field-correspondence}
\end{equation}
The cumulative update has the common form
\begin{equation}
W_{\theta,\ell}^k
=
W_{\theta,\ell}^0
-\frac{\eta_\theta\rho_{\theta,L}}{n}
\sum_{s<k}
(\delta Y_{\theta,\ell}^s)^\top Z_{\theta,\ell}^s.
\label{eq:app-train-generic-weight-dynamics}
\end{equation}
Define the initialized-weight fields
\begin{equation}
Y_{\theta,\ell}^{k\mid0}
:=
Z_{\theta,\ell}^kW_{\theta,\ell}^{0\top},
\qquad
\delta Z_{\theta,\ell}^{k\mid0}
:=
\delta Y_{\theta,\ell}^kW_{\theta,\ell}^0.
\label{eq:app-train-generic-initial-weight-fields}
\end{equation}
Then
\begin{align}
Y_{\theta,\ell}^k
&=
Y_{\theta,\ell}^{k\mid0}
-\eta_\theta\rho_{\theta,L}
\sum_{s<k}
C_{Z_\theta,\ell}^{k,s}\delta Y_{\theta,\ell}^s,
\label{eq:app-train-generic-finite-forward}\\
\delta Z_{\theta,\ell}^k
&=
\delta Z_{\theta,\ell}^{k\mid0}
-\eta_\theta\rho_{\theta,L}
\sum_{s<k}
C_{\delta Y_\theta,\ell}^{k,s}Z_{\theta,\ell}^s,
\label{eq:app-train-generic-finite-backward}
\end{align}
where
\begin{equation}
C_{Z_\theta,\ell}^{k,s}
:=
\frac1nZ_{\theta,\ell}^kZ_{\theta,\ell}^{s\top},
\qquad
C_{\delta Y_\theta,\ell}^{k,s}
:=
\frac1n\delta Y_{\theta,\ell}^k
\delta Y_{\theta,\ell}^{s\top}.
\label{eq:app-train-generic-C-definitions}
\end{equation}

\begin{lemma}[Mean-field dynamics of the learned linear fields]
\label{lem:app-train-generic-linear-mf}
Under Proposition~\ref{prop:app-train-tp-convergence}, for every
$\theta\in\{Q,K,V,U,M\}$, the initialized-weight fields admit the
representations
\begin{align}
\bar y_{\theta,\ell}^{k\mid0}
&=
\xi_{\theta,\ell}^k
+\sum_{s<k}
R_{z_\theta,\zeta_\theta,\ell}^{k,s}
\delta\bar y_{\theta,\ell}^s,
\label{eq:app-train-generic-forward-initial-decomposition}\\
\delta\bar z_{\theta,\ell}^{k\mid0}
&=
\zeta_{\theta,\ell}^k
+\sum_{s\leq k}
R_{\delta y_\theta,\xi_\theta,\ell}^{k,s}
\bar z_{\theta,\ell}^s.
\label{eq:app-train-generic-backward-initial-decomposition}
\end{align}
Here $\xi_{\theta,\ell}^k$ and $\zeta_{\theta,\ell}^k$ are centered
Gaussian components satisfying
\begin{equation}
\mathbb E\left[
\xi_{\theta,\ell}^k\xi_{\theta,\ell}^{s\top}
\right]
=
\bar C_{z_\theta,\ell}^{k,s},
\qquad
\mathbb E\left[
\zeta_{\theta,\ell}^k\zeta_{\theta,\ell}^{s\top}
\right]
=
\bar C_{\delta y_\theta,\ell}^{k,s},
\label{eq:app-train-generic-xi-zeta-covariance}
\end{equation}
where
\begin{equation}
\bar C_{z_\theta,\ell}^{k,s}
:=
\mathbb E\left[
\bar z_{\theta,\ell}^k
\bar z_{\theta,\ell}^{s\top}
\right],
\qquad
\bar C_{\delta y_\theta,\ell}^{k,s}
:=
\mathbb E\left[
\delta\bar y_{\theta,\ell}^k
\delta\bar y_{\theta,\ell}^{s\top}
\right].
\label{eq:app-train-generic-mf-kernels}
\end{equation}
The corresponding response matrices are
\begin{equation}
R_{z_\theta,\zeta_\theta,\ell}^{k,s}
:=
\mathbb E\left[
D_{\zeta_{\theta,\ell}^s}\bar z_{\theta,\ell}^k
\right],
\quad s<k;
\qquad
R_{\delta y_\theta,\xi_\theta,\ell}^{k,s}
:=
\mathbb E\left[
D_{\xi_{\theta,\ell}^s}\delta\bar y_{\theta,\ell}^k
\right],
\quad s\leq k,
\label{eq:app-train-generic-response-matrices}
\end{equation}
and are zero outside the indicated ranges.

Consequently, the learned fields satisfy
\begin{align}
\bar y_{\theta,\ell}^k
&=
\xi_{\theta,\ell}^k
+\sum_{s<k}
\left[
R_{z_\theta,\zeta_\theta,\ell}^{k,s}
-\eta_\theta\rho_{\theta,L}
\bar C_{z_\theta,\ell}^{k,s}
\right]
\delta\bar y_{\theta,\ell}^s,
\label{eq:app-train-generic-mf-forward}\\
\delta\bar z_{\theta,\ell}^k
&=
\zeta_{\theta,\ell}^k
+\sum_{s\leq k}
R_{\delta y_\theta,\xi_\theta,\ell}^{k,s}
\bar z_{\theta,\ell}^s
-\eta_\theta\rho_{\theta,L}
\sum_{s<k}
\bar C_{\delta y_\theta,\ell}^{k,s}
\bar z_{\theta,\ell}^s.
\label{eq:app-train-generic-mf-backward}
\end{align}
The Gaussian families associated with distinct initialized matrices and
opposite multiplication orientations are independent.
\end{lemma}

\begin{proof}
For each $\theta\in\{Q,K,V,U,M\}$, the initialized-weight products
\begin{equation*}
Z_{\theta,\ell}^kW_{\theta,\ell}^{0\top},
\qquad
\delta Y_{\theta,\ell}^kW_{\theta,\ell}^0
\end{equation*}
have exactly the same Tensor-Program structure as the query products in
Lemma~\ref{lem:app-train-query-joint-representation}.

For the forward product
$Z_{\theta,\ell}^kW_{\theta,\ell}^{0\top}$, the previous
opposite-orientation uses are
$\delta Y_{\theta,\ell}^sW_{\theta,\ell}^0$, $s<k$.
Thus the \textnormal{ZHat}/\textnormal{ZDot} rules give
\eqref{eq:app-train-generic-forward-initial-decomposition}, with response
$R_{z_\theta,\zeta_\theta,\ell}^{k,s}$.

For the backward product
$\delta Y_{\theta,\ell}^kW_{\theta,\ell}^0$, the previous
opposite-orientation uses are
$Z_{\theta,\ell}^sW_{\theta,\ell}^{0\top}$, $s\leq k$.
The same rules give
\eqref{eq:app-train-generic-backward-initial-decomposition}, with response
$R_{\delta y_\theta,\xi_\theta,\ell}^{k,s}$, together with the Gaussian
covariances in
\eqref{eq:app-train-generic-xi-zeta-covariance}.

Finally, Proposition~\ref{prop:app-train-tp-convergence} applied to the
coordinate products in \eqref{eq:app-train-generic-C-definitions} gives
\begin{equation}
C_{Z_\theta,\ell}^{k,s}
\xrightarrow{\mathrm{a.s.}}
\bar C_{z_\theta,\ell}^{k,s},
\qquad
C_{\delta Y_\theta,\ell}^{k,s}
\xrightarrow{\mathrm{a.s.}}
\bar C_{\delta y_\theta,\ell}^{k,s}.
\end{equation}
Substituting these limits and
\eqref{eq:app-train-generic-forward-initial-decomposition}--
\eqref{eq:app-train-generic-backward-initial-decomposition} into
\eqref{eq:app-train-generic-finite-forward}--
\eqref{eq:app-train-generic-finite-backward} yields
\eqref{eq:app-train-generic-mf-forward}--
\eqref{eq:app-train-generic-mf-backward}.
\end{proof}

Thus, the query, key, value, and two MLP linear maps share the same
mean-field structure: opposite-orientation reuse of the initialized
matrix generates the response term, while parameter learning generates
the explicit kernel drift. The remaining Transformer variables follow
by composing these learned linear fields through the attention,
activation, residual, embedding, and readout relations.

\subsubsection{Closure of the full Transformer dynamics}
\label{app:train-full-transformer-dynamics-closure}

The learned linear fields in
Lemma~\ref{lem:app-train-generic-linear-mf} are coupled through the
embedding, attention, activation, residual, and readout operations. We
now collect these remaining relations in computational order.

\paragraph{Embedding and input.}
Let $\bar e^0\in\mathbb R^V$ and
$\xi_{\mathrm{out}}\in\mathbb R^C$ denote the representatives of a
column of $E^0$ and $nW_{\mathrm{out}}^0$, respectively, with
\begin{equation}
\bar e^0\sim\mathcal N(0,\sigma_E^2I_V),
\qquad
\xi_{\mathrm{out}}\sim\mathcal N(0,I_C),
\label{eq:app-train-initial-embedding-readout-fields}
\end{equation}
independently. The embedding dynamics are
\begin{align}
\bar e^k
&=\bar e^0-\eta_E\sum_{s<k}S^\top\delta\bar x_0^s,
\label{eq:app-train-mf-embedding-history}\\
\bar x_0^k
&=S\bar e^k
=S\bar e^0-\eta_E\sum_{s<k}SS^\top\delta\bar x_0^s.
\label{eq:app-train-mf-input-history}
\end{align}

\paragraph{Forward recursion.}
Starting from $\bar x_0^k$, specialize
\eqref{eq:app-train-generic-mf-forward} to
$\theta\in \{Q,K,V\}$ and set
\begin{align}
\bar S_\ell^k
&:=\mathbb E[\bar q_\ell^k\bar k_\ell^{k\top}],
&
\bar P_\ell^k
&:=\operatorname{softmax}(\bar S_\ell^k),
\label{eq:app-train-mf-attention-logits}\\
\bar a_\ell^k
&:=\bar P_\ell^k\bar v_\ell^k,
&
\bar h_\ell^k
&:=\bar x_\ell^k+c_L\bar a_\ell^k.
\label{eq:app-train-mf-attention-output}
\end{align}
Next obtain $\bar u_\ell^k$ from
\eqref{eq:app-train-generic-mf-forward} with $\theta=U$, set
\begin{equation}
\bar\phi_\ell^k:=\phi(\bar u_\ell^k),
\label{eq:app-train-mf-Phi}
\end{equation}
and obtain $\bar m_\ell^k$ from the same equation with $\theta=M$.
The residual stream evolves as
\begin{equation}
\bar x_{\ell+1}^k
=
\bar x_\ell^k+a_L\bar a_\ell^k+b_L\bar m_\ell^k.
\label{eq:app-train-mf-X-recursion}
\end{equation}

\paragraph{Readout.}
The cumulative readout update gives
\begin{align}
\bar f^k
&=
\mathbb E[\bar x_L^k\xi_{\mathrm{out}}^\top]
-\eta_{\mathrm{out}}\sum_{s<k}
\bar C_{x,L}^{k,s}\delta\bar f^s,
\label{eq:app-train-mf-network-output}\\
\delta\bar f^k
&:=
\nabla_1\ell_{\mathrm{loss}}(\bar f^k,y),
\label{eq:app-train-mf-output-adjoint}\\
\delta\bar x_L^k
&=
\delta\bar f^k\xi_{\mathrm{out}}
-\eta_{\mathrm{out}}\sum_{s<k}
\delta\bar f^k(\delta\bar f^s)^\top\bar x_L^s.
\label{eq:app-train-mf-terminal-adjoint}
\end{align}
At initialization, $\bar x_L^0$ is independent of
$\xi_{\mathrm{out}}$, so
\begin{equation}
\bar f^0=0,
\qquad
\delta\bar x_L^0
=\nabla_1\ell_{\mathrm{loss}}(0,y)\xi_{\mathrm{out}}.
\label{eq:app-train-mf-initial-terminal-adjoint}
\end{equation}

\paragraph{Backward recursion.}
Starting from $\delta\bar x_L^k$, process the layers in reverse order.
For the MLP,
\begin{align}
\delta\bar m_\ell^k
&:=\delta\bar x_{\ell+1}^k,
&
\delta\bar u_\ell^k
&:=
\delta\bar\phi_\ell^k\odot\phi'(\bar u_\ell^k),
\label{eq:app-train-mf-MLP-backward}
\end{align}
where $\delta\bar\phi_\ell^k$ and $\delta\bar h_\ell^k$ are obtained
from \eqref{eq:app-train-generic-mf-backward} with
$\theta=M$ and $\theta=U$, respectively.

For attention,
\begin{align}
\delta\bar a_\ell^k
&:=
\delta\bar x_{\ell+1}^k
+\frac{b_Lc_L}{a_L}\delta\bar h_\ell^k,
&
\delta\bar v_\ell^k
&:=
\bar P_\ell^{k\top}\delta\bar a_\ell^k,
\label{eq:app-train-mf-attention-backward-1}\\
\delta\bar P_\ell^k
&:=
\mathbb E[\delta\bar a_\ell^k\bar v_\ell^{k\top}],
&
\delta\bar S_\ell^k
&:=
\bar P_\ell^k\odot
\left(
\delta\bar P_\ell^k
-
[(\delta\bar P_\ell^k\odot\bar P_\ell^k)\mathbf1_T]
\mathbf1_T^\top
\right),
\label{eq:app-train-mf-attention-backward-2}\\
\delta\bar q_\ell^k
&:=
\delta\bar S_\ell^k\bar k_\ell^k,
&
\delta\bar k_\ell^k
&:=
\delta\bar S_\ell^{k\top}\bar q_\ell^k.
\label{eq:app-train-mf-delta-QK}
\end{align}
Specializing \eqref{eq:app-train-generic-mf-backward} to
$\theta\in \{Q,K,V\}$ gives
$\delta\bar x_{Q,\ell}^k$,
$\delta\bar x_{K,\ell}^k$, and
$\delta\bar x_{V,\ell}^k$. Hence
\begin{equation}
\delta\bar x_\ell^k
=
\delta\bar x_{\ell+1}^k
+b_L\delta\bar h_\ell^k
+a_L\left(
\delta\bar x_{Q,\ell}^k
+\delta\bar x_{K,\ell}^k
+\delta\bar x_{V,\ell}^k
\right).
\label{eq:app-train-mf-delta-X-recursion}
\end{equation}
The resulting $\delta\bar x_0^k$ completes training step $k$ and enters
the embedding and parameter updates at the next step.

\begin{proposition}[Joint Transformer mean-field dynamics]
\label{prop:app-train-joint-transformer-limit}
Under Proposition~\ref{prop:app-train-tp-convergence}, the joint
mean-field training dynamics through step $K$ are recursively determined
by Lemma~\ref{lem:app-train-generic-linear-mf} together with
\eqref{eq:app-train-mf-embedding-history}--
\eqref{eq:app-train-mf-delta-X-recursion}, evaluated in computational
order.
\end{proposition}

\begin{proof}
Lemma~\ref{lem:app-train-generic-linear-mf} gives all learned
linear-field representatives. The remaining relations follow directly
from the Tensor-Program empirical-average and coordinatewise rules:
empirical averages give
$\bar S_\ell^k$, $\delta\bar P_\ell^k$, and the readout kernels, while
softmax, activation, attention mixing, residual addition, and their
adjoints are fixed-dimensional or coordinatewise operations.
The embedding and readout equations follow from their cumulative
updates. Hence these relations identify every representative in the
Tensor Program of Proposition~\ref{prop:app-train-tp-convergence} and
close the joint dynamics.
\end{proof}

The following subsections use this fixed-depth mean-field system to study
its behavior as $L$ varies, retaining the dependence on
$a_L,b_L,c_L$ and the learning rates.

\subsection{Initialized forward and backward fields}
\label{app:train-initialized-fields}

In this subsection, we specialize the mean-field dynamics of
Proposition~\ref{prop:app-train-joint-transformer-limit} to initialization,
$k=0$, and derive a sufficient condition for stability as $L\to\infty$.
The resulting depth scaling agrees with the finite-width forward-stability
condition in Section~\ref{app:initialization}. The initialized dynamics
and uniform moment bounds provide baseline estimates for the subsequent
one-step training analysis.

We first take $n\to\infty$ at each fixed $L$ and then study the resulting
mean-field process as $L\to\infty$. Throughout, attention is unmasked,
and the sample $(S,y)$, dimensions $T,V,C$, embedding variance
$\sigma_E^2>0$, activation, and loss are fixed. We use the assumptions of
Proposition~\ref{prop:app-train-tp-convergence} and set
\begin{equation}
    \gamma_L:=a_L^2+b_L^2,
    \qquad
    \sup_{L\geq1}|c_L|<\infty,
    \qquad
    C_\phi:=\|\phi'\|_\infty<\infty.
    \label{eq:app-train-baseline-residual-scale}
\end{equation}
For nonnegative quantities, $A\lesssim B$ means $A\leq CB$ with $C$
independent of $L$ and $\ell$; $C$ may depend on the fixed problem data
and the uniform bound on $|c_L|$, and may change from line to line.
The notation $\lesssim_p$ additionally allows dependence on the fixed
moment order $p$.

\subsubsection{Initialized forward pass}
\label{app:train-first-forward-pass}

At $k=0$, the forward response and learning sums in
\eqref{eq:app-train-generic-mf-forward} are empty. Thus
\begin{equation}
    \bar y_{\theta,\ell}^0=\xi_{\theta,\ell}^0,
    \qquad \theta\in\{Q,K,V,U,M\}.
    \label{eq:app-train-first-forward-linear-fields}
\end{equation}
In particular, $\bar q_\ell^0,\bar k_\ell^0,\bar v_\ell^0$ are
independent centered Gaussian vectors with covariance
$\bar C_{x,\ell}^{0,0}$. Consequently,
\begin{equation}
    \bar S_\ell^0=\mathbb E[\bar q_\ell^0\bar k_\ell^{0\top}]=0,
    \qquad
    \bar P_\ell^0=\frac1T\mathbf1_T\mathbf1_T^\top,
    \qquad \|\bar P_\ell^0\|_{\mathrm{op}}=1.
    \label{eq:app-train-first-forward-uniform-attention}
\end{equation}
The remaining forward relations are
\begin{align}
    \bar a_\ell^0&=\bar P_\ell^0\xi_{V,\ell}^0,
    &\bar h_\ell^0&=\bar x_\ell^0+c_L\bar a_\ell^0,
    \label{eq:app-train-first-forward-attention-fields}\\
    \bar u_\ell^0&=\xi_{U,\ell}^0,
    &\bar\phi_\ell^0&=\phi(\bar u_\ell^0),
    \qquad \bar m_\ell^0=\xi_{M,\ell}^0,
    \label{eq:app-train-first-forward-MLP-fields}\\
    \bar x_{\ell+1}^0
    &=\bar x_\ell^0+a_L\bar a_\ell^0+b_L\bar m_\ell^0.
    \label{eq:app-train-first-forward-residual-recursion}
\end{align}
The Gaussian components associated with distinct initialized matrices are independent by Lemma~\ref{lem:app-train-generic-linear-mf}. In particular, $\bar a_\ell^0$ and $\bar m_\ell^0$ are independent of $\bar x_\ell^0$ and of one another. Their covariances depend on previous fields through deterministic moment kernels:
\begin{align}
    \bar C_{a,\ell}^{0,0}
    &=\bar P_\ell^0\bar C_{x,\ell}^{0,0}\bar P_\ell^{0\top},
    \label{eq:app-train-first-forward-attention-output}\\
    \bar C_{h,\ell}^{0,0}
    &=\bar C_{x,\ell}^{0,0}+c_L^2\bar C_{a,\ell}^{0,0},
    \label{eq:app-train-first-forward-H-covariance}\\
    \bar C_{u,\ell}^{0,0}&=\bar C_{h,\ell}^{0,0},
    \qquad\bar C_{m,\ell}^{0,0}=\bar C_{\phi,\ell}^{0,0}.
    \label{eq:app-train-first-forward-MLP-covariances}
\end{align}
The embedding initialization gives
\begin{equation}
    \bar x_0^0=S\bar e^0,
    \qquad
    \bar C_{x,0}^{0,0}
    =\mathbb E[\bar x_0^0\bar x_0^{0\top}]
    =\sigma_E^2SS^\top,
    \qquad
    \mathbb E\|\bar x_0^0\|_2^2
    =T\sigma_E^2.
    \label{eq:app-train-initial-input-moments}
\end{equation}

Centering and independence in
\eqref{eq:app-train-first-forward-residual-recursion} give the exact
covariance recursion
\begin{equation}
    \bar C_{x,\ell+1}^{0,0}
    =\bar C_{x,\ell}^{0,0}
     +a_L^2\bar C_{a,\ell}^{0,0}
     +b_L^2\bar C_{\phi,\ell}^{0,0}.
    \label{eq:app-train-first-forward-covariance-recursion}
\end{equation}

\begin{proposition}[Initialized forward stability]
\label{prop:app-train-first-forward-pass-stability}
Under the assumptions of
Proposition~\ref{prop:app-train-tp-convergence} and the unmasked,
bounded-$c_L$ setting above, there is a constant $C>0$, independent of
$L$ and $\ell$, such that
\begin{equation}
    T+\mathbb E\|\bar x_\ell^0\|_2^2
    \leq e^{C\ell\gamma_L}
         \left(T+\mathbb E\|\bar x_0^0\|_2^2\right),
    \qquad 0\leq\ell\leq L.
    \label{eq:app-train-first-forward-depth-bound}
\end{equation}
In particular, if
\begin{equation}
    \sup_{L\geq1}L\gamma_L
    =\sup_{L\geq1}L(a_L^2+b_L^2)<\infty,
    \label{eq:app-train-baseline-depth-stability}
\end{equation}
then
\begin{equation}
    \sup_{L\geq1}\max_{0\leq\ell\leq L}
    \mathbb E\|\bar x_\ell^0\|_2^2<\infty.
    \label{eq:app-train-uniform-X-second-moment}
\end{equation}
\end{proposition}

\begin{proof}
Taking traces in
\eqref{eq:app-train-first-forward-covariance-recursion} gives
\begin{equation}
    \mathbb E\|\bar x_{\ell+1}^0\|_2^2
    =\mathbb E\|\bar x_\ell^0\|_2^2
     +a_L^2\operatorname{tr}\bar C_{a,\ell}^{0,0}
     +b_L^2\operatorname{tr}\bar C_{\phi,\ell}^{0,0}.
    \label{eq:app-train-first-forward-exact-second-moment-recursion}
\end{equation}
By \eqref{eq:app-train-first-forward-attention-output} and
$\|\bar P_\ell^0\|_{\mathrm{op}}=1$,
\begin{equation}
    \operatorname{tr}\bar C_{a,\ell}^{0,0}
    \leq\operatorname{tr}\bar C_{x,\ell}^{0,0}.
    \label{eq:app-train-first-forward-attention-trace-bound}
\end{equation}
Using \eqref{eq:app-train-first-forward-H-covariance}--
\eqref{eq:app-train-first-forward-MLP-covariances},
$|c_L|\lesssim1$, and
$|\phi(u)|\leq|\phi(0)|+C_\phi|u|$, we obtain
\begin{align}
    \operatorname{tr}\bar C_{\phi,\ell}^{0,0}
    &\leq 2C_\phi^2\operatorname{tr}\bar C_{h,\ell}^{0,0}
           +2T|\phi(0)|^2
    \nonumber\\
    &\lesssim\operatorname{tr}\bar C_{x,\ell}^{0,0}+T.
    \label{eq:app-train-first-forward-Phi-trace-bound}
\end{align}
Substitution into
\eqref{eq:app-train-first-forward-exact-second-moment-recursion} yields
\begin{equation}
    \mathbb E\|\bar x_{\ell+1}^0\|_2^2
    \leq (1+C\gamma_L)\mathbb E\|\bar x_\ell^0\|_2^2
          +CTb_L^2.
    \label{eq:app-train-first-forward-closed-recursion}
\end{equation}
Since $b_L^2\leq\gamma_L$, the quantity
$V_\ell:=T+\mathbb E\|\bar x_\ell^0\|_2^2$ satisfies
$V_{\ell+1}\leq(1+C\gamma_L)V_\ell$. Thus
\begin{equation}
    V_\ell\leq(1+C\gamma_L)^\ell V_0
             \leq e^{C\ell\gamma_L}V_0.
\end{equation}
This proves \eqref{eq:app-train-first-forward-depth-bound}. The uniform
bound follows from \eqref{eq:app-train-baseline-depth-stability} and
\eqref{eq:app-train-initial-input-moments}.
\end{proof}

\begin{corollary}[Uniform initialized forward moments]
\label{cor:app-train-first-forward-second-moments}
\label{cor:app-train-first-forward-Lq-moments}
Under Proposition~\ref{prop:app-train-first-forward-pass-stability}
and \eqref{eq:app-train-baseline-depth-stability}, for every
$1\leq p<\infty$, the residual fields $\bar x_\ell^0$ and the
sublayer fields
$\bar q_\ell^0,\bar k_\ell^0,\bar v_\ell^0,\bar a_\ell^0,
 \bar h_\ell^0,\bar u_\ell^0,\bar\phi_\ell^0,\bar m_\ell^0$
have uniformly bounded $L^p$ norms over $L$ and their valid layer
indices.
\end{corollary}

\begin{proof}
The covariance identities above bound the second moments of all these
fields. The residual stream is a sum of the initial Gaussian embedding
and independent Gaussian increments. Hence every listed field except
$\bar\phi_\ell^0$ is centered Gaussian. For
$G\sim\mathcal N(0,\Sigma)$ in $\mathbb R^T$, writing
$G\overset d=\Sigma^{1/2}g$, $g\sim\mathcal N(0,I_T)$, gives
\begin{equation}
    \|G\|_{L^p}
    \leq (\operatorname{tr}\Sigma)^{1/2}\|g\|_{L^p}.
    \label{eq:app-train-Gaussian-moment-bound}
\end{equation}
Since $T$ is fixed, the uniform second-moment bounds give the Gaussian $L^p$ bounds. Finally, using $|\phi(u)|\leq |\phi(0)|+C_\phi|u|$ gives
$\|\bar\phi_\ell^0\|_{L^p}
 \leq C_\phi\|\bar u_\ell^0\|_{L^p}
      +\sqrt T|\phi(0)|$, which completes the proof.
\end{proof}

\subsubsection{Initialized backward pass}
\label{app:train-first-backward-pass}

\paragraph{Terminal adjoint.}
Specializing \eqref{eq:app-train-mf-terminal-adjoint} to $k=0$ gives
\begin{equation}
\bar f^0=0,
\qquad
\delta\bar f^0=\nabla_1\ell_{\mathrm{loss}}(0,y),
\qquad
\delta\bar x_L^0=\delta\bar f^0\xi_{\mathrm{out}}.
\label{eq:app-train-first-pass-terminal-adjoint}
\end{equation}
Hence $\delta\bar x_L^0$ is centered Gaussian, independent of the
initialized hidden forward fields, with
\begin{equation}
\bar C_{\delta x,L}^{0,0}
=\delta\bar f^0\delta\bar f^{0\top},
\qquad
\mathbb E\|\delta\bar x_L^0\|_2^2
=\|\delta\bar f^0\|_F^2.
\label{eq:app-train-terminal-backward-second-moment}
\end{equation}

The terminal second moment is finite and independent of $L$ because
the sample and loss are fixed.

\paragraph{Vanishing responses at initialization.}
At $k=0$, the generic backward dynamics
\eqref{eq:app-train-generic-mf-backward} reduce to a backward Gaussian component plus the current-step response. These response terms vanish
because the terminal adjoint $\delta\bar x_L^0$ is centered and independent
of the initialized forward Gaussian fields, and this conditional centering
is preserved through the backward recursion.

\begin{lemma}[Vanishing initialized backward responses]
\label{lem:app-train-first-pass-vanishing-responses}
Under the assumptions of Proposition~\ref{prop:app-train-tp-convergence}, for every $\theta\in\{Q,K,V,U,M\}$ and $0\leq\ell<L$,
\begin{equation}
R_{\delta y_\theta,\xi_\theta,\ell}^{0,0}=0.
\label{eq:app-train-first-pass-zero-response}
\end{equation}
The MLP and attention adjoints satisfy
\begin{align}
    \delta\bar m_\ell^0&=\delta\bar x_{\ell+1}^0,
    &\delta\bar\phi_\ell^0&=\zeta_{M,\ell}^0,
    \label{eq:app-train-first-pass-MLP-output-adjoints}\\
    \delta\bar u_\ell^0
    &=\zeta_{M,\ell}^0\odot\phi'(\bar u_\ell^0),
    &\delta\bar h_\ell^0&=\zeta_{U,\ell}^0,
    \label{eq:app-train-first-pass-delta-u}\\
    \delta\bar a_\ell^0
    &=\delta\bar x_{\ell+1}^0
      +\frac{b_Lc_L}{a_L}\zeta_{U,\ell}^0,
    &\delta\bar v_\ell^0&=\bar P_\ell^{0\top}\delta\bar a_\ell^0,
    \label{eq:app-train-first-pass-delta-a}\\
    \delta\bar P_\ell^0&=\delta\bar S_\ell^0=0,
    &\delta\bar q_\ell^0&=\delta\bar k_\ell^0=0.
    \label{eq:app-train-first-pass-zero-QK-adjoints}
\end{align}
Consequently,
\begin{equation}
    \delta\bar x_{Q,\ell}^0=\delta\bar x_{K,\ell}^0=0,
    \qquad \delta\bar x_{V,\ell}^0=\zeta_{V,\ell}^0,
    \label{eq:app-train-first-pass-QKV-backward-fields}
\end{equation}
and the residual adjoint obeys
\begin{equation}
    \delta\bar x_\ell^0
    =\delta\bar x_{\ell+1}^0+b_L\zeta_{U,\ell}^0
      +a_L\zeta_{V,\ell}^0.
    \label{eq:app-train-first-pass-residual-adjoint}
\end{equation}
The residual adjoints are jointly centered Gaussian and independent of
all initialized forward fields.
\end{lemma}

\begin{proof}
Let $\mathcal F_{\mathrm{fwd}}^0$ be generated by the initial embedding
and all forward Gaussian components. The \textnormal{ZHat} rule
\cite[Definition~G.3]{yang2021feature} and the independent readout
initialization make the backward Gaussian components and
$\xi_{\mathrm{out}}$ independent of $\mathcal F_{\mathrm{fwd}}^0$.
We proceed in reverse layer order, assuming that
$\delta\bar x_{\ell+1}^0$ is a deterministic linear combination of
$\xi_{\mathrm{out}}$ and backward Gaussian components from layers
$r>\ell$. This holds at $\ell=L-1$ by
\eqref{eq:app-train-first-pass-terminal-adjoint}.

For the MLP output map,
$\delta\bar m_\ell^0=\delta\bar x_{\ell+1}^0$ has no
$\xi_{M,\ell}^0$ argument in its TP expression. Thus
$R_{\delta m,\xi_M,\ell}^{0,0}=0$, and
\eqref{eq:app-train-generic-mf-backward} gives
$\delta\bar\phi_\ell^0=\zeta_{M,\ell}^0$. Hence
$\delta\bar u_\ell^0
 =\zeta_{M,\ell}^0\odot\phi'(\xi_{U,\ell}^0)$, and its response is
\begin{equation}
    R_{\delta u,\xi_U,\ell}^{0,0}
    =\mathbb E\!\left[
       \operatorname{diag}\!\left(
          \zeta_{M,\ell}^0\odot\phi''(\xi_{U,\ell}^0)
       \right)\right]=0.
    \label{eq:app-train-first-pass-U-response-cancellation}
\end{equation}
The equality follows from centering and independence of
$\zeta_{M,\ell}^0$. The derivative holds the other Gaussian arguments
and deterministic kernels fixed, as in
\cite[Remark~L.1]{yang2021feature}. Here $\phi''$ is the bounded
almost-everywhere derivative of the Lipschitz function $\phi'$.
Equations \eqref{eq:app-train-initial-input-moments},
\eqref{eq:app-train-first-forward-H-covariance}--
\eqref{eq:app-train-first-forward-MLP-covariances}, and
\eqref{eq:app-train-first-forward-covariance-recursion} imply
$(\bar C_{u,\ell}^{0,0})_{tt}\geq\sigma_E^2>0$ for each token $t$.
Thus each component of $\xi_{U,\ell}^0$ has a density, and the displayed
derivative is defined almost surely. The generic backward equation
therefore gives $\delta\bar h_\ell^0=\zeta_{U,\ell}^0$.

It follows from the attention-output adjoint equation that
\begin{equation}
    \delta\bar a_\ell^0
    =\delta\bar x_{\ell+1}^0
      +\frac{b_Lc_L}{a_L}\zeta_{U,\ell}^0.
\end{equation}
This is a centered Gaussian vector independent of
$\mathcal F_{\mathrm{fwd}}^0$. Consequently,
\begin{equation}
    \delta\bar P_\ell^0
    =\mathbb E[\delta\bar a_\ell^0\bar v_\ell^{0\top}]=0.
\end{equation}
The softmax adjoint then gives $\delta\bar S_\ell^0=0$, followed by
$\delta\bar q_\ell^0=\delta\bar k_\ell^0=0$. Their responses and
backward Gaussian covariances vanish. Also,
$\delta\bar v_\ell^0=\bar P_\ell^{0\top}\delta\bar a_\ell^0$
has no forward Gaussian argument because $\bar P_\ell^0$ is deterministic.
Hence $R_{\delta v,\xi_V,\ell}^{0,0}=0$ and
$\delta\bar x_{V,\ell}^0=\zeta_{V,\ell}^0$.

Substituting into \eqref{eq:app-train-mf-delta-X-recursion} yields
\eqref{eq:app-train-first-pass-residual-adjoint}. This extends the
induction hypothesis to $\delta\bar x_\ell^0$ and proves its joint
Gaussianity and independence from the initialized forward fields.
\end{proof}

Although the averaged responses vanish, internal adjoints need not be
independent of the forward fields; for example,
$\delta\bar u_\ell^0
=\zeta_{M,\ell}^0\odot\phi'(\bar u_\ell^0)$ retains the forward activation factor.

\paragraph{Backward moment recursion.}

Define
\begin{equation}
\bar C_{\phi',\ell}^{0,0}
:=
\mathbb E\left[
\phi'(\bar u_\ell^0)
\phi'(\bar u_\ell^0)^\top
\right].
\label{eq:app-train-first-pass-activation-derivative-kernel}
\end{equation}
By the Gaussian covariance rule \eqref{eq:app-train-generic-xi-zeta-covariance} and the independence of the corresponding forward and backward Gaussian components,
\begin{align}
\bar C_{\delta m,\ell}^{0,0}
&=
\bar C_{\delta x,\ell+1}^{0,0},
&
\bar C_{\delta u,\ell}^{0,0}
&=
\bar C_{\delta x,\ell+1}^{0,0}
\odot
\bar C_{\phi',\ell}^{0,0},
\label{eq:app-train-first-pass-MLP-adjoint-kernels}\\
\bar C_{\delta a,\ell}^{0,0}
&=
\bar C_{\delta x,\ell+1}^{0,0}
+
\left(\frac{b_Lc_L}{a_L}\right)^2
\bar C_{\delta u,\ell}^{0,0},
&
\bar C_{\delta v,\ell}^{0,0}
&=
\bar P_\ell^{0\top}
\bar C_{\delta a,\ell}^{0,0}
\bar P_\ell^0.
\label{eq:app-train-first-pass-attention-adjoint-kernels}
\end{align}
By Lemma~\ref{lem:app-train-first-pass-vanishing-responses},
$\delta\bar x_{\ell+1}^0$ uses only the initial readout and deeper-layer
backward Gaussian components. It is therefore independent of
$\zeta_{U,\ell}^0$ and $\zeta_{V,\ell}^0$, which are also independent
of one another. Taking the covariance of
\eqref{eq:app-train-first-pass-residual-adjoint} gives
\begin{align}
\bar C_{\delta x,\ell}^{0,0}
&=
\bar C_{\delta x,\ell+1}^{0,0}
+b_L^2\bar C_{\delta u,\ell}^{0,0}
+a_L^2\bar C_{\delta v,\ell}^{0,0}
\nonumber\\
&=
\bar C_{\delta x,\ell+1}^{0,0}
+b_L^2\bar C_{\delta u,\ell}^{0,0}
+
\bar P_\ell^{0\top}
\left[
a_L^2\bar C_{\delta x,\ell+1}^{0,0}
+b_L^2c_L^2\bar C_{\delta u,\ell}^{0,0}
\right]
\bar P_\ell^0.
\label{eq:app-train-first-pass-backward-covariance-recursion}
\end{align}

\begin{proposition}[Initialized backward stability]
\label{prop:app-train-first-backward-pass-stability}
Under the assumptions of
Proposition~\ref{prop:app-train-tp-convergence} and the unmasked,
bounded-$c_L$ setting above, there exists a constant $C>0$, independent
of $L$ and $\ell$, such that
for $0\leq\ell\leq L$,
\begin{equation}
\mathbb E\|\delta\bar x_\ell^0\|_2^2
\leq
e^{C(L-\ell)\gamma_L}
\|\delta\bar f^0\|_F^2.
\label{eq:app-train-first-pass-backward-depth-bound}
\end{equation}
Hence, under the baseline depth condition
\eqref{eq:app-train-baseline-depth-stability},
\begin{equation}
\sup_{L\geq1}\max_{0\leq\ell\leq L}
\mathbb E\|\delta\bar x_\ell^0\|_2^2
<\infty.
\label{eq:app-train-uniform-backward-residual-second-moment}
\end{equation}
\end{proposition}

\begin{proof}
Since $\|\phi'\|_\infty=C_\phi$,
\eqref{eq:app-train-first-pass-MLP-adjoint-kernels} gives
\begin{equation}
\operatorname{tr}\bar C_{\delta u,\ell}^{0,0}
\leq
C_\phi^2
\operatorname{tr}\bar C_{\delta x,\ell+1}^{0,0}.
\label{eq:app-train-first-pass-zeta-U-bound}
\end{equation}
Taking traces in
\eqref{eq:app-train-first-pass-backward-covariance-recursion} and using
$\|\bar P_\ell^0\|_{\mathrm{op}}=1$ therefore yields
\begin{align}
\mathbb E\|\delta\bar x_\ell^0\|_2^2
&\leq
\left[
1+a_L^2
+C_\phi^2b_L^2(1+c_L^2)
\right]
\mathbb E\|\delta\bar x_{\ell+1}^0\|_2^2
\nonumber\\
&\leq
(1+C\gamma_L)
\mathbb E\|\delta\bar x_{\ell+1}^0\|_2^2,
\label{eq:app-train-first-pass-backward-recursion}
\end{align}
where we used $|c_L|\lesssim1$ and
$\gamma_L=a_L^2+b_L^2$.

Iterating from layer $L$ and using
\eqref{eq:app-train-terminal-backward-second-moment},
\begin{align}
\mathbb E\|\delta\bar x_\ell^0\|_2^2
&\leq
(1+C\gamma_L)^{L-\ell}
\|\delta\bar f^0\|_F^2
\leq
e^{C(L-\ell)\gamma_L}
\|\delta\bar f^0\|_F^2.
\end{align}
Thus \eqref{eq:app-train-first-pass-backward-depth-bound} holds, and the uniform bound follows from $L\gamma_L=O(1)$.
\end{proof}

\begin{corollary}[Uniform initialized backward moments]
\label{cor:app-train-first-backward-second-moments}
Under Proposition~\ref{prop:app-train-first-backward-pass-stability}
and \eqref{eq:app-train-baseline-depth-stability}, for every
$1\leq p<\infty$, the residual and MLP adjoints, and weighted attention adjoints
\begin{equation}
a_L\delta\bar a_\ell^0,
\qquad
a_L\delta\bar v_\ell^0,
\qquad
a_L\delta\bar x_{V,\ell}^0
\end{equation}
have uniformly bounded $L^p$ norms over $L$ and their valid layer indices, while
$\delta\bar P_\ell^0,\delta\bar S_\ell^0,
\delta\bar q_\ell^0,\delta\bar k_\ell^0,
\delta\bar x_{Q,\ell}^0,\delta\bar x_{K,\ell}^0$
vanish identically. If additionally
\begin{equation}
\sup_{L\geq1}
\left|\frac{b_Lc_L}{a_L}\right|
<\infty,
\label{eq:app-train-balanced-attention-MLP-backward-scaling}
\end{equation}
then $\delta\bar a_\ell^0$, $\delta\bar v_\ell^0$, and
$\delta\bar x_{V,\ell}^0$ are uniformly bounded in $L^p$ as well.
\end{corollary}

\begin{proof}
The residual adjoints are Gaussian by
Lemma~\ref{lem:app-train-first-pass-vanishing-responses}. Thus
Proposition~\ref{prop:app-train-first-backward-pass-stability} and
\eqref{eq:app-train-Gaussian-moment-bound} give their uniform $L^p$
bounds. For the internal MLP fields, the covariance rule,
\eqref{eq:app-train-first-pass-zeta-U-bound}, and the same Gaussian
moment bound yield
\begin{equation}
    \|\delta\bar\phi_\ell^0\|_{L^p}
    +\|\delta\bar h_\ell^0\|_{L^p}
    \lesssim_p\|\delta\bar x_{\ell+1}^0\|_{L^2}.
\end{equation}
Together with
$\delta\bar m_\ell^0=\delta\bar x_{\ell+1}^0$ and
\begin{equation}
    \|\delta\bar u_\ell^0\|_{L^p}
    \leq C_\phi\|\zeta_{M,\ell}^0\|_{L^p},
\end{equation}
this bounds all MLP adjoints.

For attention, \eqref{eq:app-train-first-pass-delta-a} gives
\begin{equation}
    \|a_L\delta\bar a_\ell^0\|_{L^p}
    \leq a_L\|\delta\bar x_{\ell+1}^0\|_{L^p}
         +|b_Lc_L|\,\|\zeta_{U,\ell}^0\|_{L^p}.
\end{equation}
The right-hand side is uniformly bounded because
\eqref{eq:app-train-baseline-depth-stability} bounds $a_L$ and $b_L$,
and $\sup_L|c_L|<\infty$. Since
$\|\bar P_\ell^0\|_{\mathrm{op}}=1$, the same bound holds for
$a_L\delta\bar v_\ell^0$. Moreover, $\delta\bar v_\ell^0$ and
$\zeta_{V,\ell}^0$ are centered Gaussian with the same covariance, so
\begin{equation}
    \|a_L\delta\bar x_{V,\ell}^0\|_{L^p}
    =\|a_L\zeta_{V,\ell}^0\|_{L^p}
    =\|a_L\delta\bar v_\ell^0\|_{L^p}.
\end{equation}
The vanishing fields are identified in
\eqref{eq:app-train-first-pass-zero-QK-adjoints}--
\eqref{eq:app-train-first-pass-QKV-backward-fields}.
Under \eqref{eq:app-train-balanced-attention-MLP-backward-scaling},
\eqref{eq:app-train-first-pass-delta-a} also bounds
$\delta\bar a_\ell^0$ without the factor $a_L$, and the same reasoning
gives the remaining unweighted bounds.
\end{proof}
Thus the same condition $L\gamma_L=L(a_L^2+b_L^2)=O(1)$
suffices for both initialized passes when $c_L=O(1)$. The subsequent one-step analysis therefore treats this architectural condition as given and studies the additional response and learning terms introduced after the first parameter update.

\subsection{One-update forward dynamics and joint stability}
\label{app:train-one-update}

We study the forward pass after the first simultaneous parameter update,
using the joint mean-field dynamics of
Proposition~\ref{prop:app-train-joint-transformer-limit}. We retain the
unmasked setting and fixed data of
Section~\ref{app:train-initialized-fields}, and assume
\begin{equation}
    \sup_{L\geq1}|c_L|<\infty,
    \qquad
    \sup_{L\geq1}L\gamma_L<\infty,
    \qquad \gamma_L=a_L^2+b_L^2.
    \label{eq:app-train-second-forward-inherited-depth-condition}
\end{equation}
The initialized moment bounds are therefore available. Learning-rate
coefficients may depend on $L$ but remain independent of width. All depth
estimates concern the mean-field process obtained by first taking
$n\to\infty$ at fixed $L$.

\paragraph{Updated input and forward fields.}
The embedding update gives
\begin{equation}
    \bar x_0^1
    =\bar x_0^0-\eta_E SS^\top\delta\bar x_0^0.
    \label{eq:app-train-second-forward-input-update}
\end{equation}
The remaining fields follow by specializing
Lemma~\ref{lem:app-train-generic-linear-mf} to $k=1$. The query and
key equations simplify because their initialized adjoints vanish.

\begin{lemma}[One-update forward representations]
\label{lem:app-train-second-forward-representations}
Under Proposition~\ref{prop:app-train-tp-convergence} and the
initialization setting above, for $0\leq\ell<L$,
\begin{equation}
    \bar q_\ell^1=\xi_{Q,\ell}^1,
    \qquad
    \bar k_\ell^1=\xi_{K,\ell}^1,
    \qquad
    \bar S_\ell^1=0,
    \qquad
    \bar P_\ell^1=\bar P_\ell^0
       =\frac1T\mathbf1_T\mathbf1_T^\top.
    \label{eq:app-train-second-forward-uniform-attention}
\end{equation}
The value and MLP fields satisfy
\begin{align}
    \bar v_\ell^1
    &=\xi_{V,\ell}^1+
      \left[R_{x,\zeta_V,\ell}^{1,0}
            -\eta_Va_L\bar C_{x,\ell}^{1,0}\right]
       \delta\bar v_\ell^0,
    \label{eq:app-train-second-forward-value-separated}\\
    \bar a_\ell^1&=\bar P_\ell^0\bar v_\ell^1,
    &\bar h_\ell^1&=\bar x_\ell^1+c_L\bar a_\ell^1,
    \label{eq:app-train-second-forward-attention-fields}\\
    \bar u_\ell^1
    &=\xi_{U,\ell}^1+
      \left[R_{h,\zeta_U,\ell}^{1,0}
            -\eta_Ub_L\bar C_{h,\ell}^{1,0}\right]
       \delta\bar u_\ell^0,
    \label{eq:app-train-second-forward-U}\\
    \bar\phi_\ell^1&=\phi(\bar u_\ell^1),
    \label{eq:app-train-second-forward-Phi}\\
    \bar m_\ell^1
    &=\xi_{M,\ell}^1+
      \left[R_{\phi,\zeta_M,\ell}^{1,0}
            -\eta_Mb_L\bar C_{\phi,\ell}^{1,0}\right]
       \delta\bar m_\ell^0.
    \label{eq:app-train-second-forward-M}
\end{align}
The kernels are the joint moments
$\bar C_{z,\ell}^{1,0}
 =\mathbb E[\bar z_\ell^1\bar z_\ell^{0\top}]$,
$z\in\{x,h,\phi\}$. The Gaussian components retain the joint law of
Lemma~\ref{lem:app-train-generic-linear-mf}; in particular,
\begin{equation}
    \mathbb E[\xi_{\theta,\ell}^1\xi_{\theta,\ell}^{s\top}]
    =\bar C_{z_\theta,\ell}^{1,s},
    \qquad s\in\{0,1\},
    \label{eq:app-train-second-forward-Gaussian-covariances}
\end{equation}
where $z_Q=z_K=z_V=x$, $z_U=h$, and $z_M=\phi$.
\end{lemma}

\begin{proof}
Apply \eqref{eq:app-train-generic-mf-forward} at $k=1$.
Equation~\eqref{eq:app-train-first-pass-zero-QK-adjoints} gives
$\delta\bar q_\ell^0=\delta\bar k_\ell^0=0$, eliminating the
query and key corrections. Their remaining Gaussian components are
independent and centered, so
$\bar S_\ell^1=\mathbb E[\xi_{Q,\ell}^1\xi_{K,\ell}^{1\top}]=0$.
Unmasked softmax gives
\eqref{eq:app-train-second-forward-uniform-attention}. The other
identities are the specializations $\theta=V,U,M$ and the deterministic
attention and activation relations. The Gaussian covariance identity
is \eqref{eq:app-train-generic-xi-zeta-covariance} at these training
steps.
\end{proof}

Thus the first updated attention weights remain uniform, although the
query and key representations can change through their updated inputs.
Their learning-rate coefficients do not enter this forward pass.
Substitution into the residual update gives
\begin{align}
    \bar x_{\ell+1}^1
    &=\bar x_\ell^1+a_L\bar P_\ell^0\xi_{V,\ell}^1
       +b_L\xi_{M,\ell}^1
       \nonumber\\
    &\quad+a_L\bar P_\ell^0
       \left[R_{x,\zeta_V,\ell}^{1,0}
             -\eta_Va_L\bar C_{x,\ell}^{1,0}\right]
       \delta\bar v_\ell^0
       \nonumber\\
    &\quad+b_L
       \left[R_{\phi,\zeta_M,\ell}^{1,0}
             -\eta_Mb_L\bar C_{\phi,\ell}^{1,0}\right]
       \delta\bar m_\ell^0.
    \label{eq:app-train-second-forward-residual-recursion}
\end{align}
We next identify the responses in this recursion from the symbolic
Tensor-Program expressions.

\paragraph{Response identities and recursion.}
\label{app:train-effective-response-closure}
We close the responses in
\eqref{eq:app-train-second-forward-residual-recursion} through the
primary residual-stream response
\begin{equation}
    R_\ell^1
    :=\mathbb E\!\left[
        D_{\delta\bar x_\ell^0}\bar x_\ell^1
      \right],
    \qquad 0\leq\ell\leq L.
    \label{eq:app-train-second-forward-primary-response-def}
\end{equation}
To define this derivative, express the earlier initialized residual
adjoints through $\delta\bar x_\ell^0$ using
\begin{equation}
    \delta\bar x_j^0
    =\delta\bar x_\ell^0
      +\sum_{r=j}^{\ell-1}
       \left(b_L\zeta_{U,r}^0+a_L\zeta_{V,r}^0\right),
    \qquad 0\leq j\leq\ell,
    \label{eq:app-train-second-forward-backward-history-expansion}
\end{equation}
which follows from
\eqref{eq:app-train-first-pass-residual-adjoint}. Substitute this identity
into the earlier adjoints appearing in the updated residual computation,
and differentiate with respect to the remaining argument
$\delta\bar x_\ell^0$. All other Gaussian arguments, moment kernels,
attention matrices, and response coefficients are held fixed.
Thus $R_\ell^1$ measures how the updated residual responds to the
initialized adjoint at the same layer. The derivatives with respect
to Gaussian components retain the Tensor-Program convention
\cite[Remark~L.1]{yang2021feature}.

\begin{lemma}[One-update response identities]
\label{lem:app-train-second-forward-response-closure}
Under Lemma~\ref{lem:app-train-second-forward-representations} and
the initialized backward identities, the primary response starts from
\begin{equation}
    R_0^1=-\eta_E SS^\top.
    \label{eq:app-train-second-forward-primary-response-initial}
\end{equation}
For $0\leq\ell<L$, the active responses satisfy
\begin{align}
    R_{x,\zeta_V,\ell}^{1,0}
    &=a_LR_\ell^1,
    \label{eq:app-train-second-forward-V-response-identity}\\
    R_{h,\zeta_U,\ell}^{1,0}
    &=b_LR_\ell^1
      +b_Lc_L^2\bar P_\ell^0
       \left(R_\ell^1-\eta_V\bar C_{x,\ell}^{1,0}\right)
       \bar P_\ell^{0\top},
    \label{eq:app-train-second-forward-U-response-identity}\\
    R_{\phi,\zeta_M,\ell}^{1,0}
    &=\mathbb E\!\left[
       \operatorname{diag}\!\left(\phi'(\bar u_\ell^1)\right)
       \left(R_{h,\zeta_U,\ell}^{1,0}
             -\eta_Ub_L\bar C_{h,\ell}^{1,0}\right)
       \operatorname{diag}\!\left(\phi'(\bar u_\ell^0)\right)
       \right].
    \label{eq:app-train-second-forward-M-response-identity}
\end{align}
The primary response obeys
\begin{align}
    R_{\ell+1}^1
    &=R_\ell^1
      +a_L^2\bar P_\ell^0
       \left(R_\ell^1-\eta_V\bar C_{x,\ell}^{1,0}\right)
       \bar P_\ell^{0\top}
       +b_LR_{\phi,\zeta_M,\ell}^{1,0}
       -\eta_Mb_L^2\bar C_{\phi,\ell}^{1,0}.
    \label{eq:app-train-second-forward-primary-response-recursion}
\end{align}
\end{lemma}

\begin{proof}
All derivatives are taken in the representative expressions at the fixed
joint Tensor-Program law. Moment kernels, attention matrices, and response coefficients are therefore held fixed, together with the other Gaussian
arguments \cite[Definition~G.3 and Remark~L.1]{yang2021feature}.
For differentiation with respect to $\delta\bar x_\ell^0$, we use the expansion \eqref{eq:app-train-second-forward-backward-history-expansion}.
We apply the chain rule to these expressions and then take expectations,
as in \eqref{eq:app-train-second-forward-primary-response-def}.
The embedding update
\eqref{eq:app-train-second-forward-input-update} gives
\begin{equation}
    R_0^1
    =\mathbb E\!\left[D_{\delta\bar x_0^0}\bar x_0^1\right]
    =-\eta_E SS^\top,
\end{equation}
which proves
\eqref{eq:app-train-second-forward-primary-response-initial}.

\emph{Residual-input responses.}
In the residual computation through layer $\ell-1$, the initialized
backward fields enter through the embedding update and the adjoints
$\delta\bar v_j^0,\delta\bar m_j^0$, $j<\ell$.
By \eqref{eq:app-train-first-pass-MLP-output-adjoints} and
\eqref{eq:app-train-first-pass-delta-a}, these adjoints are linear in
the initialized residual adjoints and $\zeta_{U,j}^0$.
After applying
\eqref{eq:app-train-second-forward-backward-history-expansion},
the current-layer Gaussian arguments $\zeta_{U,\ell}^0$ and
$\zeta_{V,\ell}^0$ enter $\bar x_\ell^1$ only through
$\delta\bar x_\ell^0$. The initialized backward recursion
\begin{equation}
    \delta\bar x_\ell^0
    =\delta\bar x_{\ell+1}^0
      +b_L\zeta_{U,\ell}^0+a_L\zeta_{V,\ell}^0
    \label{eq:app-train-second-forward-initial-backward-recursion}
\end{equation}
therefore gives the realization-wise chain-rule identities
\begin{align}
    D_{\zeta_{V,\ell}^0}\bar x_\ell^1
    &=a_LD_{\delta\bar x_\ell^0}\bar x_\ell^1,
    \nonumber\\
    D_{\zeta_{U,\ell}^0}\bar x_\ell^1
    &=b_LD_{\delta\bar x_\ell^0}\bar x_\ell^1,
    \nonumber\\
    D_{\delta\bar x_{\ell+1}^0}\bar x_\ell^1
    &=D_{\delta\bar x_\ell^0}\bar x_\ell^1.
    \label{eq:app-train-second-forward-residual-Gaussian-derivatives}
\end{align}
Taking expectations and using
\eqref{eq:app-train-second-forward-primary-response-def} proves
\eqref{eq:app-train-second-forward-V-response-identity} and yields
\begin{equation}
    \mathbb E\!\left[D_{\zeta_{U,\ell}^0}\bar x_\ell^1\right]
    =b_LR_\ell^1,
    \qquad
    \mathbb E\!\left[D_{\delta\bar x_{\ell+1}^0}\bar x_\ell^1\right]
    =R_\ell^1.
    \label{eq:app-train-second-forward-averaged-residual-derivatives}
\end{equation}

\emph{MLP-input response.}
Substituting \eqref{eq:app-train-second-forward-V-response-identity}
into \eqref{eq:app-train-second-forward-value-separated} gives
\begin{equation}
    \bar v_\ell^1
    =\xi_{V,\ell}^1
      +a_L\left(R_\ell^1-\eta_V\bar C_{x,\ell}^{1,0}\right)
       \delta\bar v_\ell^0.
    \label{eq:app-train-second-forward-value-closed}
\end{equation}
The initialized value adjoint is
\begin{equation}
    \delta\bar v_\ell^0
    =\bar P_\ell^{0\top}
      \left(\delta\bar x_{\ell+1}^0
            +\frac{b_Lc_L}{a_L}\zeta_{U,\ell}^0\right),
    \label{eq:app-train-second-forward-initial-value-adjoint}
\end{equation}
so
$D_{\zeta_{U,\ell}^0}\delta\bar v_\ell^0
 =(b_Lc_L/a_L)\bar P_\ell^{0\top}$.
Differentiating
$\bar h_\ell^1=\bar x_\ell^1+c_L\bar P_\ell^0\bar v_\ell^1$
and taking expectation gives
\begin{align}
    R_{h,\zeta_U,\ell}^{1,0}
    &=\mathbb E\!\left[D_{\zeta_{U,\ell}^0}\bar x_\ell^1\right]
      +c_L\bar P_\ell^0a_L
       \left(R_\ell^1-\eta_V\bar C_{x,\ell}^{1,0}\right)
       \frac{b_Lc_L}{a_L}\bar P_\ell^{0\top}
       \nonumber\\
    &=b_LR_\ell^1
      +b_Lc_L^2\bar P_\ell^0
       \left(R_\ell^1-\eta_V\bar C_{x,\ell}^{1,0}\right)
       \bar P_\ell^{0\top},
\end{align}
where the last equality uses
\eqref{eq:app-train-second-forward-averaged-residual-derivatives}.
This proves \eqref{eq:app-train-second-forward-U-response-identity}.

\emph{Activation response.}
In \eqref{eq:app-train-second-forward-U}, the Gaussian argument $\zeta_{M,\ell}^0$ enters through
$\delta\bar u_\ell^0
 =\zeta_{M,\ell}^0\odot\phi'(\bar u_\ell^0)$.
Holding the other Gaussian arguments and the law-dependent coefficients
fixed, the chain rule gives
\begin{equation}
    D_{\zeta_{M,\ell}^0}\bar\phi_\ell^1
    =\operatorname{diag}\!\left(\phi'(\bar u_\ell^1)\right)
       \left(R_{h,\zeta_U,\ell}^{1,0}
             -\eta_Ub_L\bar C_{h,\ell}^{1,0}\right)
       \operatorname{diag}\!\left(\phi'(\bar u_\ell^0)\right).
\end{equation}
Taking expectation gives
\eqref{eq:app-train-second-forward-M-response-identity}.
Boundedness of $\phi'$ ensures integrability; both activation-derivative
factors remain inside the joint expectation.

\emph{Primary response recursion.}
Equations \eqref{eq:app-train-second-forward-initial-value-adjoint}
and \eqref{eq:app-train-first-pass-MLP-output-adjoints} give
\begin{equation}
    D_{\delta\bar x_{\ell+1}^0}\delta\bar v_\ell^0
    =\bar P_\ell^{0\top},
    \qquad
    D_{\delta\bar x_{\ell+1}^0}\delta\bar m_\ell^0=I_T.
    \label{eq:app-train-second-forward-adjoint-Jacobians}
\end{equation}
Differentiate
\eqref{eq:app-train-second-forward-residual-recursion} with its
forward Gaussian arguments and deterministic coefficients held fixed,
and take expectation. By
\eqref{eq:app-train-second-forward-primary-response-def},
\begin{align}
    R_{\ell+1}^1
    &=\mathbb E\!\left[
        D_{\delta\bar x_{\ell+1}^0}\bar x_\ell^1
      \right]
      +a_L\bar P_\ell^0
       \left(R_{x,\zeta_V,\ell}^{1,0}
             -\eta_Va_L\bar C_{x,\ell}^{1,0}\right)
       \bar P_\ell^{0\top}
       \nonumber\\
    &\quad+b_L\left(R_{\phi,\zeta_M,\ell}^{1,0}
                   -\eta_Mb_L\bar C_{\phi,\ell}^{1,0}\right).
\end{align}
Substituting
\eqref{eq:app-train-second-forward-averaged-residual-derivatives}
and \eqref{eq:app-train-second-forward-V-response-identity} proves
\eqref{eq:app-train-second-forward-primary-response-recursion}.
\end{proof}

The residual recursion
\eqref{eq:app-train-second-forward-residual-recursion} and the response
recursion \eqref{eq:app-train-second-forward-primary-response-recursion}
now evolve the updated residual and its primary response together. The
remaining responses are given by
\eqref{eq:app-train-second-forward-V-response-identity}--
\eqref{eq:app-train-second-forward-M-response-identity}.

\paragraph{Local field and response bounds.}
To retain the dependence on the attention-to-MLP coefficient, define
\begin{equation}
    \nu_L:=(a_L^2+b_L^2c_L^2)^{1/2},
    \qquad
    \lambda_L:=\eta_V\nu_L+b_L(\eta_U+\eta_M).
    \label{eq:app-train-second-forward-combined-local-condition}
\end{equation}
We use the initialized attention bounds with their residual factor
$a_L$ retained. Define the joint energy
\begin{equation}
    \mathcal E_\ell
    :=1+\|\bar x_\ell^1\|_{L^2}^2
        +\|R_\ell^1\|_{\mathrm{op}}^2.
    \label{eq:app-train-second-forward-joint-energy}
\end{equation}
The additive constant accommodates $\phi(0)\neq0$.

\begin{lemma}[Local one-update estimates]
\label{lem:app-train-second-forward-local-bounds}
Under \eqref{eq:app-train-second-forward-inherited-depth-condition},
assume $\sup_L\lambda_L<\infty$. Then, uniformly for $0\leq\ell<L$,
\begin{align}
    \|\bar q_\ell^1\|_{L^2}+\|\bar k_\ell^1\|_{L^2}
     +\|\bar v_\ell^1\|_{L^2}+\|\bar a_\ell^1\|_{L^2}
     +\|\bar h_\ell^1\|_{L^2}
       +\|\bar u_\ell^1\|_{L^2}
     +\|\bar\phi_\ell^1\|_{L^2}+\|\bar m_\ell^1\|_{L^2}
     &\lesssim\mathcal E_\ell^{1/2},
    \label{eq:app-train-second-forward-internal-joint-bound}\\
    \|\bar C_{x,\ell}^{1,0}\|_{\mathrm{op}}
      +\|\bar C_{h,\ell}^{1,0}\|_{\mathrm{op}}
      +\|\bar C_{\phi,\ell}^{1,0}\|_{\mathrm{op}}
     &\lesssim\mathcal E_\ell^{1/2}.
    \label{eq:app-train-second-forward-covariance-joint-bound}
\end{align}
The active responses satisfy
\begin{align}
    \|R_{x,\zeta_V,\ell}^{1,0}\|_{\mathrm{op}}
    &\leq a_L\mathcal E_\ell^{1/2},
       \nonumber\\
    \|R_{h,\zeta_U,\ell}^{1,0}\|_{\mathrm{op}}
    &\lesssim b_L(1+c_L^2\eta_V)\mathcal E_\ell^{1/2},
       \nonumber\\
    \|R_{\phi,\zeta_M,\ell}^{1,0}\|_{\mathrm{op}}
    &\lesssim b_L(1+c_L^2\eta_V+\eta_U)\mathcal E_\ell^{1/2}.
    \label{eq:app-train-second-forward-response-joint-bounds}
\end{align}
The constants are independent of learning rates or depth.
\end{lemma}

\begin{proof}
By the initialized backward moment bounds and
\eqref{eq:app-train-first-pass-attention-adjoint-kernels},
\begin{equation}
    \|a_L\delta\bar v_\ell^0\|_{L^2}\lesssim\nu_L,
    \qquad
    \|\delta\bar u_\ell^0\|_{L^2}
       +\|\delta\bar m_\ell^0\|_{L^2}\lesssim1.
    \label{eq:app-train-second-forward-initial-adjoint-bounds}
\end{equation}
Cauchy--Schwarz and the initialized forward moment bounds give
\begin{equation}
    \|\bar C_{z,\ell}^{1,0}\|_{\mathrm{op}}
    \leq\|\bar z_\ell^1\|_{L^2}\|\bar z_\ell^0\|_{L^2}
    \lesssim\|\bar z_\ell^1\|_{L^2},
    \qquad z\in\{x,h,\phi\}.
    \label{eq:app-train-second-forward-cross-kernel-bound}
\end{equation}
For brevity write $F_\ell=\mathcal E_\ell^{1/2}$ in this proof.
Equation~\eqref{eq:app-train-second-forward-uniform-attention} and
the Gaussian covariance rule imply
$\|\bar q_\ell^1\|_{L^2}=\|\bar k_\ell^1\|_{L^2}
 =\|\bar x_\ell^1\|_{L^2}$.
Using \eqref{eq:app-train-second-forward-value-closed} and
\eqref{eq:app-train-second-forward-initial-adjoint-bounds},
\begin{align}
    \|\bar v_\ell^1\|_{L^2}
    &\leq\|\bar x_\ell^1\|_{L^2}
      +\|R_\ell^1-\eta_V\bar C_{x,\ell}^{1,0}\|_{\mathrm{op}}
       \|a_L\delta\bar v_\ell^0\|_{L^2}
       \nonumber\\
    &\lesssim(1+\eta_V\nu_L)\|\bar x_\ell^1\|_{L^2}
       +\nu_L\|R_\ell^1\|_{\mathrm{op}}
     \lesssim F_\ell.
    \label{eq:app-train-second-forward-value-local-bound}
\end{align}
Here $\nu_L^2\lesssim\gamma_L$, so $\nu_L$ is uniformly bounded.
Since $\|\bar P_\ell^0\|_{\mathrm{op}}=1$ and $c_L$ is bounded,
$\|\bar a_\ell^1\|_{L^2}+\|\bar h_\ell^1\|_{L^2}\lesssim F_\ell$.
Equation~\eqref{eq:app-train-second-forward-U-response-identity}
then gives the stated bound on $R_{h,\zeta_U,\ell}^{1,0}$ and
\begin{equation}
    \|\bar u_\ell^1\|_{L^2}
    \lesssim\left[1+b_L(1+c_L^2\eta_V+\eta_U)\right]F_\ell
    \lesssim F_\ell.
    \label{eq:app-train-second-forward-u-local-bound}
\end{equation}
The last inequality uses
$b_Lc_L^2\leq |c_L|\nu_L$ and the bound on $\lambda_L$.
Lipschitzness of $\phi$ gives
\begin{equation}
    \|\bar\phi_\ell^1\|_{L^2}
    \leq C_\phi\|\bar u_\ell^1\|_{L^2}
         +\sqrt T|\phi(0)|\lesssim F_\ell.
    \label{eq:app-train-second-forward-phi-local-bound}
\end{equation}
In \eqref{eq:app-train-second-forward-M-response-identity}, both
diagonal matrices have operator norm at most $C_\phi$. Therefore
\begin{align}
    \|R_{\phi,\zeta_M,\ell}^{1,0}\|_{\mathrm{op}}
    &\leq C_\phi^2
      \left\|R_{h,\zeta_U,\ell}^{1,0}
                -\eta_Ub_L\bar C_{h,\ell}^{1,0}\right\|_{\mathrm{op}}
       \nonumber\\
    &\lesssim b_L(1+c_L^2\eta_V+\eta_U)F_\ell.
\end{align}
Finally, the Gaussian covariance rule and
\eqref{eq:app-train-second-forward-M} imply
\begin{equation}
    \|\bar m_\ell^1\|_{L^2}
    \lesssim\left[1+b_L(1+c_L^2\eta_V+\eta_U+\eta_M)\right]
       F_\ell\lesssim F_\ell.
\end{equation}
These estimates and
\eqref{eq:app-train-second-forward-cross-kernel-bound} prove the field
and kernel bounds. The value response follows directly from
\eqref{eq:app-train-second-forward-V-response-identity}.
\end{proof}

\paragraph{Residual increments and Gaussian cross terms.}
Separate the residual increment as
\begin{equation}
    \bar x_{\ell+1}^1=\bar x_\ell^1+G_\ell^1+D_\ell^1,
    \label{eq:app-train-second-forward-residual-decomposition}
\end{equation}
where
\begin{align}
    G_\ell^1&:=a_L\bar P_\ell^0\xi_{V,\ell}^1+b_L\xi_{M,\ell}^1,
    \label{eq:app-train-second-forward-G-definition}\\
    D_\ell^1
    &:=a_L^2\bar P_\ell^0
       \left(R_\ell^1-\eta_V\bar C_{x,\ell}^{1,0}\right)
       \delta\bar v_\ell^0
       +b_L
       \left(R_{\phi,\zeta_M,\ell}^{1,0}
             -\eta_Mb_L\bar C_{\phi,\ell}^{1,0}\right)
       \delta\bar x_{\ell+1}^0.
    \label{eq:app-train-second-forward-D-definition}
\end{align}

\begin{lemma}[Gaussian cross-term cancellation]
\label{lem:app-train-second-forward-Gaussian-cross-terms}
Under the preceding assumptions, $G_\ell^1$ is a centered Gaussian and
independent of the pair $(\bar x_\ell^1,D_\ell^1)$. Consequently,
\begin{equation}
    \mathbb E\langle\bar x_\ell^1,G_\ell^1\rangle
    =\mathbb E\langle D_\ell^1,G_\ell^1\rangle=0,
    \label{eq:app-train-second-forward-Gaussian-cross-zero}
\end{equation}
and
\begin{align}
    \|\bar x_{\ell+1}^1\|_{L^2}^2
    &=\|\bar x_\ell^1\|_{L^2}^2+\|G_\ell^1\|_{L^2}^2
       +2\mathbb E\langle\bar x_\ell^1,D_\ell^1\rangle
       +\|D_\ell^1\|_{L^2}^2.
    \label{eq:app-train-second-forward-exact-energy-recursion}
\end{align}
\end{lemma}


\begin{proof}
We first make the random factors in $D_\ell^1$ explicit. Substituting \eqref{eq:app-train-second-forward-initial-value-adjoint} and
\eqref{eq:app-train-first-pass-MLP-output-adjoints} into \eqref{eq:app-train-second-forward-D-definition} and using
\eqref{eq:app-train-second-forward-primary-response-recursion} gives
\begin{align}
    D_\ell^1
    &=
    (R_{\ell+1}^1-R_\ell^1)\delta\bar x_{\ell+1}^0
    +
    a_Lb_Lc_L\bar P_\ell^0
    \left(R_\ell^1-\eta_V\bar C_{x,\ell}^{1,0}\right)
    \bar P_\ell^{0\top}\zeta_{U,\ell}^0.
    \label{eq:app-train-second-forward-D-backward-representation}
\end{align}
All matrix coefficients in this expression are deterministic: the
moment kernels and response matrices are expectations under the fixed
joint mean-field law.

Moreover, by \eqref{eq:app-train-first-pass-terminal-adjoint} and
\eqref{eq:app-train-first-pass-residual-adjoint}, the initialized terminal adjoint and backward recursion give
\begin{equation}
    \delta\bar x_{\ell+1}^0
    =
    \delta\bar f^0\xi_{\mathrm{out}}
    +\sum_{r=\ell+1}^{L-1}
      \left(b_L\zeta_{U,r}^0+a_L\zeta_{V,r}^0\right).
\end{equation}
Thus $D_\ell^1$ depends only on the readout and initialized backward Gaussian components. In contrast,
\begin{equation}
    G_\ell^1
    =a_L\bar P_\ell^0\xi_{V,\ell}^1+b_L\xi_{M,\ell}^1
\end{equation}
uses only the current-layer forward Gaussian components.
The \textnormal{ZHat} independence rule
\cite[Definition~G.3]{yang2021feature} therefore gives independence
of $G_\ell^1$ and $D_\ell^1$.

To obtain independence from the pair
$(\bar x_\ell^1,D_\ell^1)$, unroll the residual recursion:
\begin{equation}
    \bar x_\ell^1
    =
    \bar x_0^0-\eta_E SS^\top\delta\bar x_0^0
    +\sum_{j<\ell}(G_j^1+D_j^1).
\end{equation}
The initial input uses the embedding Gaussian, each $G_j^1$ uses
forward Gaussian components from layer $j<\ell$, and each $D_j^1$
uses only the readout and initialized backward Gaussian components,
as shown above. The current-layer forward pair
$(\xi_{V,\ell}^1,\xi_{M,\ell}^1)$ is jointly independent of this
entire collection. Hence $G_\ell^1$ is independent of
$(\bar x_\ell^1,D_\ell^1)$.

Since $\mathbb E[G_\ell^1]=0$, both cross moments in
\eqref{eq:app-train-second-forward-Gaussian-cross-zero} vanish.
Expanding
$\|\bar x_\ell^1+G_\ell^1+D_\ell^1\|_{L^2}^2$
then gives
\eqref{eq:app-train-second-forward-exact-energy-recursion}.
\end{proof}

The temporal correlations in
\eqref{eq:app-train-second-forward-Gaussian-covariances} are retained.
The cancellation above uses the particular variables entering the
updated residual, rather than independence from the entire initialized
forward history.

\paragraph{Joint stability through depth.}
Define the accumulated-learning and total recursion scales
\begin{equation}
    \rho_L:=\eta_V\nu_L^2+b_L^2(\eta_U+\eta_M)
      =\eta_V(a_L^2+b_L^2c_L^2)+b_L^2(\eta_U+\eta_M),
    \qquad
    \kappa_L:=\gamma_L+\rho_L.
    \label{eq:app-train-second-forward-total-recursion-scale}
\end{equation}
The term $\eta_Va_L^2$ comes from the value correction in the residual
stream. The term $\eta_Vb_L^2c_L^2$ comes from the same update entering
the MLP response through
\eqref{eq:app-train-second-forward-U-response-identity}.

\begin{proposition}[Joint second-forward and response stability]
\label{prop:app-train-second-forward-pass-stability}
Under Proposition~\ref{prop:app-train-tp-convergence} and
\eqref{eq:app-train-second-forward-inherited-depth-condition}, assume
$\sup_L\lambda_L<\infty$. There is a constant $C>0$, independent of
$L$ and $\ell$, such that
\begin{equation}
    \mathcal E_\ell
    \leq\exp\!\left\{C\ell(\kappa_L+\kappa_L^2)\right\}
         \mathcal E_0,
    \qquad 0\leq\ell\leq L,
    \label{eq:app-train-second-forward-joint-depth-bound}
\end{equation}
with $\mathcal E_0\lesssim1+\eta_E^2$. In particular, if
\begin{equation}
    \sup_L\eta_E<\infty,
    \qquad
    \sup_LL\rho_L<\infty,
    \label{eq:app-train-second-forward-global-learning-condition}
\end{equation}
then
\begin{equation}
    \sup_{L\geq1}\max_{0\leq\ell\leq L}
       \left(\|\bar x_\ell^1\|_{L^2}^2
              +\|R_\ell^1\|_{\mathrm{op}}^2\right)<\infty.
    \label{eq:app-train-second-forward-uniform-joint-bound}
\end{equation}
All internal second-forward fields have uniformly bounded second moments,
and the active responses satisfy
\eqref{eq:app-train-second-forward-response-joint-bounds} uniformly
through depth.
\end{proposition}

\begin{proof}
We bound the two components of $\mathcal E_\ell$ using
Lemma~\ref{lem:app-train-second-forward-local-bounds}.
First, \eqref{eq:app-train-second-forward-primary-response-recursion}
gives
\begin{align}
    \|R_{\ell+1}^1-R_\ell^1\|_{\mathrm{op}}
    &\lesssim a_L^2\|R_\ell^1\|_{\mathrm{op}}
      +\left[\eta_Va_L^2
         +b_L^2(1+c_L^2\eta_V+\eta_U+\eta_M)\right]
         \mathcal E_\ell^{1/2}
       \nonumber\\
    &\lesssim\kappa_L\mathcal E_\ell^{1/2}.
    \label{eq:app-train-second-forward-response-increment-bound}
\end{align}
The operator-norm triangle inequality therefore yields
\begin{equation}
    \|R_{\ell+1}^1\|_{\mathrm{op}}^2
    \leq\|R_\ell^1\|_{\mathrm{op}}^2
        +C(\kappa_L+\kappa_L^2)\mathcal E_\ell.
    \label{eq:app-train-second-forward-response-square-recursion}
\end{equation}
For the Gaussian increment, covariance and independence give
\begin{align}
    \|G_\ell^1\|_{L^2}^2
    &=a_L^2\operatorname{tr}\!\left(
          \bar P_\ell^0\bar C_{x,\ell}^{1,1}\bar P_\ell^{0\top}
       \right)+b_L^2\operatorname{tr}\bar C_{\phi,\ell}^{1,1}
       \nonumber\\
    &\lesssim\gamma_L\mathcal E_\ell.
    \label{eq:app-train-second-forward-G-second-moment}
\end{align}
For the response and learning increment,
\eqref{eq:app-train-second-forward-initial-adjoint-bounds} gives
\begin{align}
    \|D_\ell^1\|_{L^2}
    &\lesssim a_L\nu_L
       \left(\|R_\ell^1\|_{\mathrm{op}}
              +\eta_V\|\bar C_{x,\ell}^{1,0}\|_{\mathrm{op}}\right)
       \nonumber\\
    &\quad+b_L\|R_{\phi,\zeta_M,\ell}^{1,0}\|_{\mathrm{op}}
       +\eta_Mb_L^2\|\bar C_{\phi,\ell}^{1,0}\|_{\mathrm{op}}
       \nonumber\\
    &\lesssim\kappa_L\mathcal E_\ell^{1/2},
    \label{eq:app-train-second-forward-D-bound}
\end{align}
where $a_L\nu_L\leq\nu_L^2\lesssim\gamma_L$.
By Cauchy--Schwarz in
\eqref{eq:app-train-second-forward-exact-energy-recursion},
\begin{equation}
    \|\bar x_{\ell+1}^1\|_{L^2}^2
    \leq\|\bar x_\ell^1\|_{L^2}^2
       +C(\kappa_L+\kappa_L^2)\mathcal E_\ell,
    \label{eq:app-train-second-forward-X-square-recursion}
\end{equation}
since $\gamma_L\leq\kappa_L$. Combining this with
\eqref{eq:app-train-second-forward-response-square-recursion} gives
\begin{equation}
    \mathcal E_{\ell+1}
    \leq\left[1+C(\kappa_L+\kappa_L^2)\right]\mathcal E_\ell.
    \label{eq:app-train-second-forward-joint-recursion}
\end{equation}
Iteration proves
\eqref{eq:app-train-second-forward-joint-depth-bound}.

For the boundary, $\bar x_0^0$ and $\delta\bar x_0^0$ are independent
and centered by the initialization analysis. Hence
\begin{align}
    \mathcal E_0
    &=1+T\sigma_E^2
       +\eta_E^2\mathbb E\|SS^\top\delta\bar x_0^0\|_2^2
       +\eta_E^2\|SS^\top\|_{\mathrm{op}}^2
       \nonumber\\
    &\lesssim1+\eta_E^2.
    \label{eq:app-train-second-forward-boundary-energy}
\end{align}
Under \eqref{eq:app-train-second-forward-global-learning-condition},
$L\kappa_L=L\gamma_L+L\rho_L$ is uniformly bounded, as is
$L\kappa_L^2=(L\kappa_L)^2/L$. The depth bound and boundary estimate
therefore give \eqref{eq:app-train-second-forward-uniform-joint-bound}.
The remaining conclusions follow from
Lemma~\ref{lem:app-train-second-forward-local-bounds}.
\end{proof}

\paragraph{Higher moments and the updated readout.}
The residual recursion also gives higher-moment bounds, while its
primary response identifies the dependence on the initialized readout.

\begin{corollary}[Forward moments and readout after one update]
\label{cor:app-train-second-forward-moments-readout}
Under the uniform-stability conditions of
Proposition~\ref{prop:app-train-second-forward-pass-stability}, every
hidden forward field and the updated embedding have uniformly bounded
$L^p$ norms for each fixed
$1\leq p<\infty$. The output is
\begin{equation}
    \bar f^1
    =\left(R_L^1-\eta_{\mathrm{out}}\bar C_{x,L}^{1,0}\right)
       \delta\bar f^0.
    \label{eq:app-train-second-forward-readout}
\end{equation}
If $\sup_L\eta_{\mathrm{out}}<\infty$, then $\bar f^1$ and
$\delta\bar f^1=\nabla_1\ell_{\mathrm{loss}}(\bar f^1,y)$ are
uniformly bounded as well, and the representatives of the columns of
$nW_{\mathrm{out}}^1$ have uniformly bounded $L^p$ norms.
\end{corollary}

\begin{proof}
The residual recursion expresses $\bar x_\ell^1$ as a deterministic
linear combination of jointly Gaussian fields, as established in the
proof of Lemma~\ref{lem:app-train-second-forward-Gaussian-cross-terms}.
The query,
key, value, attention-output, MLP-input, and MLP-output fields are also
deterministic linear combinations of jointly Gaussian variables, by
\eqref{eq:app-train-second-forward-uniform-attention}--
\eqref{eq:app-train-second-forward-M} and the initialized adjoint
representations. Their second-moment bounds therefore imply uniform
$L^p$ bounds by \eqref{eq:app-train-Gaussian-moment-bound}.
For the MLP preactivation,
\begin{align}
    \|\bar u_\ell^1\|_{L^p}
    &\leq\|\xi_{U,\ell}^1\|_{L^p}
       +\left\|R_{h,\zeta_U,\ell}^{1,0}
                  -\eta_Ub_L\bar C_{h,\ell}^{1,0}\right\|_{\mathrm{op}}
        \|\delta\bar u_\ell^0\|_{L^p}
       \nonumber\\
    &\lesssim_p1.
\end{align}
This uses the initialized $L^p$ bounds, the local-response estimates,
and $b_Lc_L^2\eta_V+b_L\eta_U\lesssim\lambda_L$.
Lipschitzness of $\phi$ then bounds $\bar\phi_\ell^1$.

At $\ell=L$, the response identity and
$\delta\bar x_L^0=\delta\bar f^0\xi_{\mathrm{out}}$ give
\begin{equation}
    D_{\xi_{\mathrm{out}}}\bar x_L^1=R_L^1\delta\bar f^0.
\end{equation}
The readout enters the updated residual only through the initialized
adjoints, while the other Gaussian arguments are independent of it.
Thus, using Gaussian integration by parts on $\xi_{\mathrm{out}}$, yields
\begin{equation}
    \mathbb E[\bar x_L^1\xi_{\mathrm{out}}^\top]
    =\mathbb E[D_{\xi_{\mathrm{out}}}\bar x_L^1]
    =R_L^1\delta\bar f^0.
\end{equation}
Substitution into \eqref{eq:app-train-mf-network-output} at $k=1$
proves \eqref{eq:app-train-second-forward-readout}.
Its boundedness follows from the bounds on $R_L^1$ and
$\bar C_{x,L}^{1,0}$. The Lipschitz loss-gradient assumption then gives
\begin{equation}
    \|\delta\bar f^1\|_F
    \leq\|\delta\bar f^0\|_F+C_{\mathrm{loss}}\|\bar f^1\|_F.
\end{equation}
Finally, the updated boundary representatives are
\begin{equation}
    \bar e^1=\bar e^0-\eta_E S^\top\delta\bar x_0^0,
    \qquad
    \xi_{\mathrm{out}}
       -\eta_{\mathrm{out}}(\delta\bar f^0)^\top\bar x_L^0.
\end{equation}
Their $L^p$ bounds follow from the initialized moment bounds and the
bounded boundary learning-rate coefficients.
\end{proof}

\paragraph{Sufficient depth scalings.}
The conditions obtained above are
\begin{align}
    &L(a_L^2+b_L^2)=O(1),\qquad c_L=O(1),
       \nonumber\\
    &\eta_V\sqrt{a_L^2+b_L^2c_L^2}
       +b_L(\eta_U+\eta_M)=O(1),
       \nonumber\\
    &L\left[\eta_V(a_L^2+b_L^2c_L^2)
                +b_L^2(\eta_U+\eta_M)\right]=O(1),
       \nonumber\\
    &\eta_E=O(1),\qquad \eta_{\mathrm{out}}=O(1).
    \label{eq:app-train-second-forward-stability-summary}
\end{align}
The first line is inherited from initialization; the second controls
local field corrections; the third controls their accumulation through
depth. The final line controls the embedding and readout boundaries.
The readout coefficient is needed for the updated output bound, rather
than the hidden forward recursion, because the parameter updates are
simultaneous.

These estimates use the initialized attention adjoints multiplied by
$a_L$, so they apply without an additional bound on $b_Lc_L/a_L$.
Under the balanced-ratio condition
\eqref{eq:app-train-balanced-attention-MLP-backward-scaling},
$\nu_L\asymp a_L$, simplifying the local condition to
$\eta_Va_L+b_L(\eta_U+\eta_M)=O(1)$.
All conditions are sufficient for the first updated forward pass;
subsequent training steps require the corresponding later-time responses.

\begin{corollary}[Common power-law scaling]
\label{cor:app-train-second-forward-common-scaling}
Suppose $a_L=b_L=L^{-\alpha}$, $c_L=O(1)$, and
$\eta_V=\eta_U=\eta_M=\eta_L\geq0$, with bounded embedding and
readout learning-rate coefficients. A sufficient condition for the
uniform bounds above is
\begin{equation}
    \alpha\geq\frac12,
    \qquad
    \eta_L\lesssim\min\{L^\alpha,L^{2\alpha-1}\}.
    \label{eq:app-train-second-forward-common-learning-bound}
\end{equation}
For $\alpha\in[1/2,1]$, this reduces to
$\eta_L\lesssim L^{2\alpha-1}$. 
\end{corollary}

\begin{proof}
Here $\gamma_L=2L^{-2\alpha}$, $\nu_L\asymp L^{-\alpha}$,
$\lambda_L\asymp\eta_LL^{-\alpha}$, and
$\rho_L\asymp\eta_LL^{-2\alpha}$.
The claims follow by substituting these expressions into
\eqref{eq:app-train-second-forward-stability-summary}, together with
\eqref{eq:app-train-second-forward-uniform-attention}.
\end{proof}

\subsection{Accumulated interaction after one update}
\label{app:train-interaction}

We now bound the accumulated attention-to-MLP interaction using the
one-update field and response estimates. We retain the unmasked setting
and the uniform-stability assumptions of
Proposition~\ref{prop:app-train-second-forward-pass-stability}.
For the updated network, define
\begin{equation}
    \mathcal I_\ell^1(X)
    :=\mathcal M_\ell^1\bigl(X+c_L\mathcal A_\ell^1(X)\bigr)
      -\mathcal M_\ell^1(X).
    \label{eq:app-train-second-forward-interaction-definition}
\end{equation}
Both evaluations use the same updated MLP parameters. Only the attention
contribution to the MLP input is removed, and both terms are evaluated
at the residual input of the full updated network. The residual recursion
therefore gives the exact decomposition
\begin{align}
    X_L^1
    &=X_0^1+a_L\sum_{\ell=0}^{L-1}\mathcal A_\ell^1(X_\ell^1)
      +b_L\sum_{\ell=0}^{L-1}\mathcal M_\ell^1(X_\ell^1)
      +b_L\sum_{\ell=0}^{L-1}\mathcal I_\ell^1(X_\ell^1).
    \label{eq:app-train-second-forward-interaction-decomposition}
\end{align}
The last sum is the accumulated explicit within-block interaction.

\paragraph{Joint full and attention-ablated evaluations.}
At each layer, write
\begin{equation}
    U_{\ell,x}^1:=X_\ell^1W_{U,\ell}^{1\top},
    \qquad
    \Phi_{\ell,x}^1:=\phi(U_{\ell,x}^1),
    \qquad
    M_{\ell,x}^1:=\Phi_{\ell,x}^1W_{M,\ell}^{1\top}.
    \label{eq:app-train-interaction-ablated-fields}
\end{equation}
Their differences from the full evaluations satisfy
\begin{align}
    \Delta U_\ell^1
    &:=U_\ell^1-U_{\ell,x}^1
      =c_LA_\ell^1W_{U,\ell}^{1\top},
    \label{eq:app-train-interaction-finite-delta-u}\\
    \Delta\Phi_\ell^1
    &:=\Phi_\ell^1-\Phi_{\ell,x}^1,
    &\Delta M_\ell^1
    &:=M_\ell^1-M_{\ell,x}^1
      =\Delta\Phi_\ell^1W_{M,\ell}^{1\top}.
    \label{eq:app-train-interaction-finite-delta-m}
\end{align}
These additional forward evaluations use the trained matrices without
altering the training updates. In particular, their cumulative-update
terms retain the original training inputs $H_\ell^0$ and $\Phi_\ell^0$:
\begin{align}
    \Delta U_\ell^1
    &=c_LA_\ell^1W_{U,\ell}^{0\top}
      -\eta_Ub_Lc_L
       \left(\frac1nA_\ell^1H_\ell^{0\top}\right)\delta U_\ell^0,
    \label{eq:app-train-interaction-delta-u-compilation}\\
    \Delta M_\ell^1
    &=\Delta\Phi_\ell^1W_{M,\ell}^{0\top}
      -\eta_Mb_L
       \left(\frac1n\Delta\Phi_\ell^1\Phi_\ell^{0\top}\right)
       \delta M_\ell^0.
    \label{eq:app-train-interaction-delta-m-compilation}
\end{align}
For their joint representatives, set
\begin{equation}
    \Delta\bar u_\ell^1:=\bar u_\ell^1-\bar u_{x,\ell}^1,
    \quad
    \Delta\bar\phi_\ell^1
      :=\phi(\bar u_\ell^1)-\phi(\bar u_{x,\ell}^1),
    \quad
    \bar{\mathcal I}_\ell^1:=\bar m_\ell^1-\bar m_{x,\ell}^1.
    \label{eq:app-train-interaction-representative-differences}
\end{equation}

\begin{lemma}[Joint interaction representation]
\label{lem:app-train-one-update-interaction-representation}
Under Proposition~\ref{prop:app-train-tp-convergence}, the additional
full and attention-ablated evaluations have joint representatives
satisfying
\begin{align}
    \Delta\bar u_\ell^1
    &=c_L\xi_{U,a,\ell}^1
      +c_L\left(R_{a,\zeta_U,\ell}^{1,0}
                -\eta_Ub_L\bar C_{a,h,\ell}^{1,0}\right)
       \delta\bar u_\ell^0,
    \label{eq:app-train-second-forward-interaction-delta-u}\\
    \bar{\mathcal I}_\ell^1
    &=\xi_{M,\Delta\phi,\ell}^1
      +\left(R_{\Delta\phi,\zeta_M,\ell}^{1,0}
             -\eta_Mb_L\bar C_{\Delta\phi,\phi,\ell}^{1,0}\right)
       \delta\bar m_\ell^0.
    \label{eq:app-train-second-forward-interaction-mf-representation}
\end{align}
Here
\begin{align}
    \bar C_{a,h,\ell}^{1,0}
    &:=\mathbb E[\bar a_\ell^1\bar h_\ell^{0\top}],
    &\bar C_{\Delta\phi,\phi,\ell}^{1,0}
    &:=\mathbb E[\Delta\bar\phi_\ell^1\bar\phi_\ell^{0\top}],
    \label{eq:app-train-interaction-cross-kernels}\\
    R_{a,\zeta_U,\ell}^{1,0}
    &:=\mathbb E[D_{\zeta_{U,\ell}^0}\bar a_\ell^1],
    &R_{\Delta\phi,\zeta_M,\ell}^{1,0}
    &:=\mathbb E[D_{\zeta_{M,\ell}^0}\Delta\bar\phi_\ell^1].
    \label{eq:app-train-interaction-responses}
\end{align}
The centered Gaussian components have covariances
\begin{equation}
    \mathbb E[\xi_{U,a,\ell}^1\xi_{U,a,\ell}^{1\top}]
    =\mathbb E[\bar a_\ell^1\bar a_\ell^{1\top}],
    \qquad
    \mathbb E[\xi_{M,\Delta\phi,\ell}^1
              \xi_{M,\Delta\phi,\ell}^{1\top}]
    =\mathbb E[\Delta\bar\phi_\ell^1\Delta\bar\phi_\ell^{1\top}].
    \label{eq:app-train-interaction-Gaussian-covariances}
\end{equation}
They belong to the same joint Gaussian families as the corresponding
full evaluations. The components $\xi_{M,\Delta\phi,\ell}^1$ are
independent across layers and jointly independent of the initial readout
and initialized backward Gaussian components.
\end{lemma}

\begin{proof}
Insert the additional evaluations into the step-$1$ forward pass,
without changing any training field or update. After the expansions
\eqref{eq:app-train-interaction-delta-u-compilation}--
\eqref{eq:app-train-interaction-delta-m-compilation}, they use the same
Gaussian matrices, coordinatewise operations, and empirical averages
as in Proposition~\ref{prop:app-train-tp-convergence}. The augmented
computation therefore satisfies the same Tensor-Program hypotheses.

The preceding opposite-orientation evaluation of $W_{U,\ell}^0$ has
input $\delta U_\ell^0$ and Gaussian component $\zeta_{U,\ell}^0$.
Applying \textnormal{ZHat}/\textnormal{ZDot} to
$A_\ell^1W_{U,\ell}^{0\top}$ gives its Gaussian component and the
response $R_{a,\zeta_U,\ell}^{1,0}\delta\bar u_\ell^0$.
The empirical average in
\eqref{eq:app-train-interaction-delta-u-compilation} converges to
$\bar C_{a,h,\ell}^{1,0}$, proving
\eqref{eq:app-train-second-forward-interaction-delta-u}.
The same argument for $W_{M,\ell}^0$, with input
$\Delta\Phi_\ell^1$ and preceding backward input $\delta M_\ell^0$,
gives \eqref{eq:app-train-second-forward-interaction-mf-representation}.
These are the rules of \cite[Definition~G.3]{yang2021feature}, with
joint convergence supplied by its Theorem~G.4.

The Gaussian covariance rule couples evaluations using the same matrix
through their input cross moments. If $\xi_{U,x,\ell}^1$ and
$\xi_{M,x,\ell}^1$ denote the ablated Gaussian components, linearity
of the inputs gives
\begin{equation}
    \xi_{U,\ell}^1-\xi_{U,x,\ell}^1=c_L\xi_{U,a,\ell}^1,
    \qquad
    \xi_{M,\ell}^1-\xi_{M,x,\ell}^1=\xi_{M,\Delta\phi,\ell}^1
\end{equation}
almost surely in the joint construction. The covariance rule gives
\eqref{eq:app-train-interaction-Gaussian-covariances}.
Independence across distinct output matrices $W_{M,\ell}^0$ and from
backward Gaussian families and initial vectors follows from
\textnormal{ZHat}.
\end{proof}

The added evaluations also give, at each fixed depth,
\begin{equation}
    \frac1{nT}\left\|b_L\sum_{\ell=0}^{L-1}
           \mathcal I_\ell^1(X_\ell^1)\right\|_F^2
    \xrightarrow[n\to\infty]{\mathrm{a.s.}}
    \frac1T\mathbb E\left\|b_L\sum_{\ell=0}^{L-1}
           \bar{\mathcal I}_\ell^1\right\|_2^2.
    \label{eq:app-train-interaction-empirical-limit}
\end{equation}
This is the empirical-convergence result applied to the squared norm
of the finite sum of interaction fields.

\paragraph{Accumulation through depth.}
We next bound the Gaussian component and response correction in
\eqref{eq:app-train-second-forward-interaction-mf-representation}.
The response difference is obtained by differentiating the full and
ablated preactivations at the same fixed joint law.

\begin{proposition}[Accumulated interaction after one update]
\label{prop:app-train-second-forward-interaction}
Assume the uniform-stability hypotheses of
Proposition~\ref{prop:app-train-second-forward-pass-stability}, with
$\phi'$ Lipschitz. Then
\begin{equation}
    \frac1{\sqrt T}\left\|
       b_L\sum_{\ell=0}^{L-1}\bar{\mathcal I}_\ell^1
    \right\|_{L^2}
    \lesssim |c_L|\left[
       \sqrt L\,b_L+Lb_L^2
       \bigl(1+|c_L|\eta_V+\eta_U+\eta_M\bigr)
    \right].
    \label{eq:app-train-second-forward-accumulated-interaction-bound}
\end{equation}
The constant is independent of $L$ and the individual learning rates;
it may depend on the fixed problem data and the uniform-stability
bounds. Since $|c_L|\lesssim1$, the same estimate holds with
$|c_L|\eta_V$ replaced by $\eta_V$.
\end{proposition}

\begin{proof}
The preceding stability results give uniform $L^2$ bounds for the
initialized and updated forward fields, the initialized MLP adjoints,
and $R_\ell^1$. We use the local learning-rate condition
\begin{equation}
    \eta_V\nu_L+b_L(\eta_U+\eta_M)\lesssim1,
    \qquad \nu_L:=\sqrt{a_L^2+b_L^2c_L^2},
    \label{eq:app-train-interaction-local-condition}
\end{equation}
from \eqref{eq:app-train-second-forward-combined-local-condition}.
All moment kernels and response coefficients below are deterministic,
and derivatives hold them and the other Gaussian arguments fixed.

\emph{Preactivation and activation differences.}
Differentiating
$\bar a_\ell^1=\bar P_\ell^0\bar v_\ell^1$ using
\eqref{eq:app-train-second-forward-value-closed} and
\eqref{eq:app-train-second-forward-initial-value-adjoint}, then taking
expectation, gives
\begin{equation}
    R_{a,\zeta_U,\ell}^{1,0}
    =b_Lc_L\bar P_\ell^0
      \left(R_\ell^1-\eta_V\bar C_{x,\ell}^{1,0}\right)
      \bar P_\ell^{0\top}.
    \label{eq:app-train-interaction-attention-response}
\end{equation}
By Cauchy--Schwarz,
$\|\bar C_{a,h,\ell}^{1,0}\|_{\mathrm{op}}
 \leq\|\bar a_\ell^1\|_{L^2}\|\bar h_\ell^0\|_{L^2}\lesssim1$.
The Gaussian covariance in
\eqref{eq:app-train-interaction-Gaussian-covariances} likewise gives
$\|\xi_{U,a,\ell}^1\|_{L^2}=\|\bar a_\ell^1\|_{L^2}\lesssim1$.
Consequently, \eqref{eq:app-train-second-forward-interaction-delta-u}
yields
\begin{align}
    \|\Delta\bar u_\ell^1\|_{L^2}
    &\lesssim |c_L|\left[
       1+b_L|c_L|(1+\eta_V)+b_L\eta_U
      \right]
      \lesssim |c_L|.
    \label{eq:app-train-interaction-delta-u-bound}
\end{align}
The last step uses $b_L|c_L|\leq\nu_L$, the boundedness of
$b_L,c_L$, and \eqref{eq:app-train-interaction-local-condition}.
Lipschitzness of $\phi$ and Cauchy--Schwarz then give
\begin{align}
    \|\Delta\bar\phi_\ell^1\|_{L^2}
    &\leq C_\phi\|\Delta\bar u_\ell^1\|_{L^2}
      \lesssim |c_L|,
    \label{eq:app-train-interaction-delta-phi-bound}\\
    \|\xi_{M,\Delta\phi,\ell}^1\|_{L^2}
    &=\|\Delta\bar\phi_\ell^1\|_{L^2}\lesssim|c_L|,
    &\|\bar C_{\Delta\phi,\phi,\ell}^{1,0}\|_{\mathrm{op}}
    &\lesssim|c_L|.
    \label{eq:app-train-interaction-Gaussian-kernel-bounds}
\end{align}

\emph{Response difference.}
We denote the coefficients of $\delta\bar u_\ell^0$
in the full and ablated preactivations by
\begin{align}
    B_\ell
    &:=R_{h,\zeta_U,\ell}^{1,0}
       -\eta_Ub_L\bar C_{h,\ell}^{1,0},
    \nonumber\\
    B_{x,\ell}
    &:=b_LR_\ell^1
       -\eta_Ub_L\mathbb E[\bar x_\ell^1\bar h_\ell^{0\top}].
    \label{eq:app-train-interaction-preactivation-coefficients}
\end{align}
Indeed, the ablated initialized-matrix evaluation has response
$R_{x,\zeta_U,\ell}^{1,0}=b_LR_\ell^1$ by
\eqref{eq:app-train-second-forward-averaged-residual-derivatives},
while its weight update still uses $H_\ell^0$. Thus
\begin{equation}
    \bar u_\ell^1=\xi_{U,\ell}^1+B_\ell\delta\bar u_\ell^0,
    \qquad
    \bar u_{x,\ell}^1=\xi_{U,x,\ell}^1+B_{x,\ell}\delta\bar u_\ell^0,
\end{equation}
where $\xi_{U,x,\ell}^1$ is the Gaussian component for
$X_\ell^1W_{U,\ell}^{0\top}$ in the same joint construction.
By linearity of the responses and kernels,
\begin{equation}
    B_\ell-B_{x,\ell}
    =c_LR_{a,\zeta_U,\ell}^{1,0}
      -\eta_Ub_Lc_L\bar C_{a,h,\ell}^{1,0}.
    \label{eq:app-train-interaction-coefficient-difference}
\end{equation}
It follows that
\begin{equation}
    \|B_{x,\ell}\|_{\mathrm{op}}\lesssim b_L(1+\eta_U),
    \qquad
    \|B_\ell-B_{x,\ell}\|_{\mathrm{op}}
      \lesssim |c_L|b_L\bigl[|c_L|(1+\eta_V)+\eta_U\bigr].
    \label{eq:app-train-interaction-coefficient-bounds}
\end{equation}

For either preactivation, the explicit dependence on
$\zeta_{M,\ell}^0$ is through
$\delta\bar u_\ell^0
 =\zeta_{M,\ell}^0\odot\phi'(\bar u_\ell^0)$.
Applying the chain rule and taking expectation therefore gives
\begin{align}
    R_{\Delta\phi,\zeta_M,\ell}^{1,0}
    &=\mathbb E\!\left[
       \operatorname{diag}\!\left(
           \phi'(\bar u_\ell^1)-\phi'(\bar u_{x,\ell}^1)
       \right)B_{x,\ell}
       \operatorname{diag}(\phi'(\bar u_\ell^0))
      \right]
      \nonumber\\
    &\quad+\mathbb E\!\left[
       \operatorname{diag}(\phi'(\bar u_\ell^1))
       (B_\ell-B_{x,\ell})
       \operatorname{diag}(\phi'(\bar u_\ell^0))
      \right].
    \label{eq:app-train-interaction-response-difference-identity}
\end{align}
The first term records the change in the activation derivative; the
second records the change in its preactivation coefficient. Boundedness
and Lipschitzness of $\phi'$ give
\begin{align}
    \|R_{\Delta\phi,\zeta_M,\ell}^{1,0}\|_{\mathrm{op}}
    &\lesssim
       \|B_{x,\ell}\|_{\mathrm{op}}\|\Delta\bar u_\ell^1\|_{L^2}
       +\|B_\ell-B_{x,\ell}\|_{\mathrm{op}}
       \nonumber\\
    &\lesssim |c_L|b_L(1+|c_L|\eta_V+\eta_U).
    \label{eq:app-train-interaction-response-difference-bound}
\end{align}
Using \eqref{eq:app-train-interaction-Gaussian-kernel-bounds} and the
initialized bound on $\delta\bar m_\ell^0$ in
\eqref{eq:app-train-second-forward-interaction-mf-representation}
then yields
\begin{equation}
    \left\|\bar{\mathcal I}_\ell^1
             -\xi_{M,\Delta\phi,\ell}^1\right\|_{L^2}
    \lesssim |c_L|b_L(1+|c_L|\eta_V+\eta_U+\eta_M).
    \label{eq:app-train-interaction-local-remainder-bound}
\end{equation}

\emph{Accumulated interaction.}
By Lemma~\ref{lem:app-train-one-update-interaction-representation},
the components $\xi_{M,\Delta\phi,\ell}^1$ are independent and
centered across layers. Thus
\begin{equation}
    \left\|b_L\sum_{\ell=0}^{L-1}
         \xi_{M,\Delta\phi,\ell}^1\right\|_{L^2}^2
    =b_L^2\sum_{\ell=0}^{L-1}
       \|\xi_{M,\Delta\phi,\ell}^1\|_{L^2}^2
    \lesssim c_L^2Lb_L^2.
    \label{eq:app-train-interaction-Gaussian-sum-bound}
\end{equation}
The remainder in each layer is a deterministic matrix times
$\delta\bar m_\ell^0=\delta\bar x_{\ell+1}^0$, whose randomness is
explicitly
\begin{equation}
    \delta\bar m_\ell^0
    =\delta\bar f^0\xi_{\mathrm{out}}
      +\sum_{r=\ell+1}^{L-1}
        (b_L\zeta_{U,r}^0+a_L\zeta_{V,r}^0).
\end{equation}
Hence the entire Gaussian sum is independent of the entire remainder
sum. The remainders may be correlated across layers through this shared
backward history. Minkowski's inequality and
\eqref{eq:app-train-interaction-local-remainder-bound} give
\begin{equation}
    \left\|b_L\sum_{\ell=0}^{L-1}
       \left(\bar{\mathcal I}_\ell^1
                    -\xi_{M,\Delta\phi,\ell}^1\right)
    \right\|_{L^2}
    \lesssim |c_L|Lb_L^2(1+|c_L|\eta_V+\eta_U+\eta_M).
    \label{eq:app-train-interaction-remainder-sum-bound}
\end{equation}
Taking square roots in
\eqref{eq:app-train-interaction-Gaussian-sum-bound} and combining with
\eqref{eq:app-train-interaction-remainder-sum-bound} by the triangle
inequality proves
\eqref{eq:app-train-second-forward-accumulated-interaction-bound},
with the fixed normalization $T^{-1/2}$ absorbed into the constant.
\end{proof}

\begin{corollary}[Interaction under common power-law scaling]
\label{cor:app-train-second-forward-interaction-power-law}
Under Proposition~\ref{prop:app-train-second-forward-interaction},
suppose $a_L=b_L=L^{-\alpha}$ and
$\eta_V=\eta_U=\eta_M=\eta_L$, with $\alpha\geq1/2$. Then
\begin{equation}
    \frac1{\sqrt T}\left\|
       b_L\sum_{\ell=0}^{L-1}\bar{\mathcal I}_\ell^1
    \right\|_{L^2}
    \lesssim |c_L|\left[
       L^{1/2-\alpha}+\eta_LL^{1-2\alpha}
    \right].
    \label{eq:app-train-second-forward-interaction-power-law}
\end{equation}
For $c_L=a_L=L^{-\alpha}$, this becomes
\begin{equation}
    \frac1{\sqrt T}\left\|
       b_L\sum_{\ell=0}^{L-1}\bar{\mathcal I}_\ell^1
    \right\|_{L^2}
    \lesssim L^{1/2-2\alpha}+\eta_LL^{1-3\alpha}.
    \label{eq:app-train-second-forward-interaction-tied-squared}
\end{equation}
\end{corollary}

\begin{proof}
Substitute the common scaling into
\eqref{eq:app-train-second-forward-accumulated-interaction-bound}.
Since $|c_L|\lesssim1$ and
$L^{1-2\alpha}\leq L^{1/2-\alpha}$ for $\alpha\geq1/2$,
the learning-rate-independent remainder is absorbed by the Gaussian
term. The tied case follows by setting $|c_L|=L^{-\alpha}$.
\end{proof}

\begin{remark}[Endpoint interaction bounds]
\label{rem:app-train-interaction-endpoint-scaling}
The sufficient learning-rate conditions permit $\eta_L=\eta_c$ at
$\alpha=1/2$ and $\eta_L=\eta_cL$ at $\alpha=1$, with fixed
$\eta_c\geq0$ and bounded embedding and readout coefficients.
Table~\ref{tab:app-train-one-update-interaction-bounds} records the
resulting normalized $L^2$ bounds. With $c_L=a_L$, the accumulated
interaction vanishes at both endpoints. For order-one $c_L$, these
estimates give an $O(1)$ upper bound when $\eta_c>0$, but do not
establish a nonvanishing interaction. At $\alpha=1$, the two terms
have orders $L^{-1/2}$ and $\eta_c$, respectively.
\end{remark}

\begin{table}[tb]
\centering
\caption{Normalized $L^2$ accumulated-interaction upper bounds after
one update, in the sequential width-then-depth regime.
The learning-rate coefficient $\eta_c$ is fixed independently of depth.}
\label{tab:app-train-one-update-interaction-bounds}
\begin{tabular}{@{}llll@{}}
\hline
$a_L=b_L$ & $\eta_L$ & $c_L=a_L$ & $|c_L|=\Theta(1)$\\
\hline
$L^{-1/2}$ & $\eta_c$ & $O((1+\eta_c)L^{-1/2})$
                             & $O(1+\eta_c)$\\
$L^{-1}$ & $\eta_cL$ & $O(L^{-3/2}+\eta_cL^{-1})$
                             & $O(L^{-1/2}+\eta_c)$\\
\hline
\end{tabular}
\end{table}

\section{Extension to Adam through signSGD}
\label{app:train-adam-signsgd}

We extend the preceding depth-scaling analysis using signSGD as a scale-invariant surrogate for Adam. We retain the model, initialization, and simultaneous parameter updates of Sections~\ref{app:train-setup}--\ref{app:train-gradients}. The optimizer identities below are exact; the subsequent depth and interaction estimates are scaling predictions based on the SGD analysis, rather than additional convergence theorems.

\paragraph{Adam's first update.}
Let $g^0$ denote a parameter gradient at initialization. With zero moments and bias-corrected estimates, Adam has $\widehat m_1=g^0$ and $\widehat v_1=(g^0)^2$, as its first update is
\begin{equation}
\Delta w
=-\eta\frac{g^0}{|g^0|+\varepsilon}.
\label{eq:app-sign-adam-first-update}
\end{equation}
For $\varepsilon=0$, this reduces exactly to $-\eta\operatorname{sign}(g^0)$ for nonzero gradient entries, with $\operatorname{sign}(0)=0$ \citep{kingma2015adam}. Thus, at the first update,
Adam removes the gradient magnitude and retains primarily its sign, motivating
signSGD as a convenient model for analyzing the corresponding depth and width
scaling. This equivalence is specific to the first step: at later steps, Adam
also incorporates gradient history through its moment estimates
\citep{bernstein2018signsgd,balles2018dissecting}.

\paragraph{Width and depth factors in the update.}
For a hidden linear map
$Y_{\theta,\ell}=Z_{\theta,\ell}W_{\theta,\ell}^\top$, the initialization gradient has the form
\begin{equation}
\nabla_{W_{\theta,\ell}}\mathcal L^0
=\frac{\rho_{\theta,L}}{n}\mathsf G_{\theta,\ell}^0,
\qquad
\mathsf G_{\theta,\ell}^0
:=(\delta Y_{\theta,\ell}^0)^\top Z_{\theta,\ell}^0,
\label{eq:app-sign-hidden-gradient}
\end{equation}
where $\rho_{\theta,L}=a_L$ for $\theta\in\{Q,K,V\}$ and
$\rho_{\theta,L}=b_L$ for $\theta\in\{U,M\}$. Since
$\rho_{\theta,L}>0$, sign normalization removes both $\rho_{\theta,L}$
and $1/n$ from the gradient magnitude. The required $\mu$P width scaling
is therefore supplied by the learning rate:
\begin{equation}
W_{\theta,\ell}^1
=W_{\theta,\ell}^0
-\frac{\eta_{\theta,L}}{n}
\operatorname{sign}(\mathsf G_{\theta,\ell}^0),
\label{eq:app-sign-hidden-update}
\end{equation}
where $\eta_{\theta,L}\geq0$ is independent of width but may depend on
depth. Thus the actual hidden-weight learning rate is
$\eta_{\theta,L}/n$, consistent with the Adam width scaling of
\citet[Table~3]{yang2021tuning}.

Substituting \eqref{eq:app-sign-hidden-update} into the next forward pass gives
\begin{equation}
Y_{\theta,\ell}^1
=Z_{\theta,\ell}^1W_{\theta,\ell}^{0\top}
-\frac{\eta_{\theta,L}}{n}
Z_{\theta,\ell}^1
\operatorname{sign}(\mathsf G_{\theta,\ell}^0)^\top.
\label{eq:app-sign-forward-compilation}
\end{equation}
Since an $n\times n$ sign matrix has operator norm at most $n$,
\begin{equation}
\|\Delta W_{\theta,\ell}\|_{\mathrm{op}}
\leq\eta_{\theta,L},
\qquad
\frac{\|Z_{\theta,\ell}^1\Delta W_{\theta,\ell}^\top\|_F}{\sqrt n}
\leq
\eta_{\theta,L}
\frac{\|Z_{\theta,\ell}^1\|_F}{\sqrt n}.
\label{eq:app-sign-direct-field-bound}
\end{equation}
Hence the direct local feature correction is controlled at scale
$\eta_{\theta,L}$, rather than $\eta_\theta\rho_{\theta,L}$ as under SGD.
The factor $1/n$ therefore remains necessary in the learning rate even though sign normalization removes it from the gradient.

For the boundary layers, the corresponding updates are
\begin{align}
E^1
&=E^0-\eta_{E,L}
\operatorname{sign}(S^\top\delta X_0^0),
\label{eq:app-sign-embedding-update}\\
W_{\mathrm{out}}^1
&=W_{\mathrm{out}}^0
-\frac{\eta_{\mathrm{out},L}}{n}
\operatorname{sign}\!\bigl((\delta f^0)^\top X_L^0\bigr).
\label{eq:app-sign-readout-update}
\end{align}
Thus, bounded $\eta_{E,L}$ and $\eta_{\mathrm{out},L}$ yield controlled boundary-layer increments, whereas the $n\eta_E$ SGD embedding rate causes width divergence under signSGD.

\paragraph{Initialization and one-update depth scaling.}
The optimizer does not affect the initialized forward or backward pass, so the sufficient stability condition from Section~\ref{app:train-initialized-fields} remains
\begin{equation}
L(a_L^2+b_L^2)=O(1),
\qquad c_L=O(1).
\label{eq:app-sign-initialization-stability}
\end{equation}
After one sign-normalized update, the gradient factor $\rho_L$ is removed, while the outer residual multiplier remains. Hence a branch with residual multiplier $\rho_L$ has local feature-update scale $\eta_{\theta,L}$ and residual-update scale $\rho_L\eta_{\theta,L}$; under SGD the corresponding scales are $\rho_L\eta_\theta$ and $\rho_L^2\eta_\theta$. Since updates across layers may share backward information, we conservatively allow their learning contributions to accumulate at order $L$ rather than $\sqrt L$.

We assume that, after extracting these explicit scales, the normalized-gradient contractions and their averaged sensitivities introduce no additional powers of depth. This is an assumption on the normalized gradient law rather than a consequence of $\mu$P alone. It can be formulated using a smooth sign surrogate at fixed normalized-gradient scale; the ideal sign limit additionally requires control near zero. The nonlinear-outer-product framework of \citet{littwin2023adaptive} provides a suitable setting for such adaptive updates, so the SGD Tensor-Program kernels cannot simply be reused unchanged.

For separate hidden learning-rate coefficients, define
\begin{equation}
\eta_{\mathrm{att},L}
:=\eta_{Q,L}+\eta_{K,L}+\eta_{V,L},
\qquad
\eta_{\mathrm{mlp},L}
:=\eta_{U,L}+\eta_{M,L}.
\end{equation}
A conservative sufficient criterion is
\begin{align}
&\eta_{\mathrm{att},L}
+\eta_{\mathrm{mlp},L}=O(1),
\nonumber\\
&L\left[
(a_L+b_L|c_L|)\eta_{\mathrm{att},L}
+b_L\eta_{\mathrm{mlp},L}
\right]=O(1),
\qquad
\eta_{E,L},\eta_{\mathrm{out},L}=O(1).
\label{eq:app-sign-general-depth-criterion}
\end{align}
The first line controls local field changes. In the second, attention updates enter the residual directly through $a_L$ and indirectly through the MLP input via $b_Lc_L$, while MLP updates enter through $b_L$.

For $a_L=b_L=L^{-\alpha}$ and a common hidden coefficient
$\eta_{\theta,L}=\eta_L$, the conditions reduce to
\begin{equation}
\eta_L=O(1),
\qquad
L^{1-\alpha}\eta_L=O(1),
\qquad
\eta_L\lesssim\min\{1,L^{\alpha-1}\},
\quad \alpha\geq\tfrac12.
\label{eq:app-sign-common-depth-scaling}
\end{equation}
By comparison, SGD requires $\eta_L^{\mathrm{SGD}}\lesssim\min\{L^\alpha,L^{2\alpha-1}\}$.
For $\alpha\in[1/2,1]$, comparable depth scales are obtained with
\begin{equation}
\eta_L=\eta_cL^{\alpha-1},
\qquad
\eta_L^{\mathrm{SGD}}=\eta_cL^{2\alpha-1}
\quad
\implies
\quad
\eta_L=L^{-\alpha}\eta_L^{\mathrm{SGD}}.
\label{eq:app-sign-SGD-rate-correspondence}
\end{equation}
Thus, the effective sign-normalized coefficient is
$\eta_c/\sqrt L$ for $\alpha=1/2$ and $\eta_c$ for $\alpha=1$, while the actual hidden parameter learning rates include an additional factor $1/n$. These agree with the hidden-weight Adam scalings of Depth-$\mu$P and CompleteP, respectively.

\paragraph{Accumulated attention-to-MLP interaction.}
We retain the interaction definition
\eqref{eq:app-train-second-forward-interaction-definition}, evaluating
both terms with the same sign-updated weights. Their MLP preactivation
difference is
\begin{equation}
    \Delta U_\ell^1
    =c_LA_\ell^1W_{U,\ell}^{1\top},
    \qquad
    \mathcal I_\ell^1(X_\ell^1)
    =[\phi(U_\ell^1)-\phi(U_{\ell,x}^1)]
      W_{M,\ell}^{1\top}.
    \label{eq:app-sign-interaction-differences}
\end{equation}
Sign normalization acts on the training gradient and therefore does not
remove $c_L$ from this evaluation difference. At finite width,
\begin{equation}
    \|\mathcal I_\ell^1(X_\ell^1)\|_F
    \leq |c_L|\kappa_\phi
       \|W_{U,\ell}^1\|_{\mathrm{op}}
       \|W_{M,\ell}^1\|_{\mathrm{op}}
       \|A_\ell^1\|_F.
    \label{eq:app-sign-interaction-Lipschitz-bound}
\end{equation}
Moreover, the direct contribution from the MLP output-weight update satisfies
\begin{equation}
    \frac{\|\Delta\Phi_\ell^1\Delta W_{M,\ell}^\top\|_F}{\sqrt{nT}}
    \leq
    \eta_{M,L}
    \frac{\|\Delta\Phi_\ell^1\|_F}{\sqrt{nT}},
    \label{eq:app-sign-direct-interaction-update}
\end{equation}
and hence has scale $|c_L|\eta_{M,L}$ when the local interaction
difference has scale $|c_L|$.

To estimate accumulation across depth, we use the same centered-versus-response
decomposition as in Section~\ref{app:train-interaction}. We assume that the
centered component retains its cross-layer cancellation and that, after
extracting the explicit scales, normalized-update contractions introduce no
additional powers of depth. For $a_L=b_L=L^{-\alpha}$ and a common hidden
coefficient $\eta_{\theta,L}=\eta_L$, this gives
\begin{align}
    \frac1{\sqrt T}
    \left\|b_L\sum_{\ell=0}^{L-1}
    \bar{\mathcal I}_\ell^1\right\|_{L^2}
    &\lesssim
    |c_L|\left[
       L^{1/2-\alpha}
       +L^{1-2\alpha}
       +\eta_LL^{1-\alpha}
    \right]
    \nonumber\\
    &\lesssim
    |c_L|\left[
       L^{1/2-\alpha}
       +\eta_LL^{1-\alpha}
    \right],
    \qquad \alpha\geq\tfrac12.
    \label{eq:app-sign-interaction-scaling}
\end{align}
The second line uses initialization stability to absorb
$L^{1-2\alpha}$ into $L^{1/2-\alpha}$. Relative to SGD, sign normalization changes the
learning-induced scale from
$\eta_L^{\mathrm{SGD}}L^{1-2\alpha}$ to
$\eta_LL^{1-\alpha}$.

Using the depth-stable choice
$\eta_L=\eta_cL^{\alpha-1}$ for
$\alpha\in[1/2,1]$ gives
\begin{equation}
    \frac1{\sqrt T}
    \left\|b_L\sum_{\ell=0}^{L-1}
    \bar{\mathcal I}_\ell^1\right\|_{L^2}
    \lesssim
    \begin{cases}
      L^{1/2-2\alpha}+\eta_cL^{-\alpha},
          & c_L=a_L=L^{-\alpha},\\
      L^{1/2-\alpha}+\eta_c,
          & |c_L|=\Theta(1).
    \end{cases}
    \label{eq:app-sign-tied-independent-interaction}
\end{equation}

The resulting endpoint rates are summarized in
Table~\ref{tab:app-sign-interaction-endpoints}. Although sign-normalized
updates require different depth-dependent learning rates from SGD, the
accumulated-interaction bounds coincide with those in
Table~\ref{tab:app-train-one-update-interaction-bounds}: the tied choice
$c_L=a_L$ vanishes under both residual scalings, whereas
$|c_L|=\Theta(1)$ removes this forced decay and allows an $O(1)$ learning
contribution. As before, these are upper bounds and do not imply a positive
lower bound.

\begin{table}[tb]
\centering
\caption{
One-update interaction scaling under SGD and sign-normalized updates.
The optimizer-specific effective hidden learning-rate coefficients differ,
while the resulting interaction bounds coincide. For sign-normalized updates,
the actual hidden parameter learning rate is $\eta_L/n$.
}
\label{tab:app-sign-interaction-endpoints}
\begin{tabular}{@{}lcc|cc@{}}
\hline
$a_L=b_L$
& $\eta_L^{\mathrm{SGD}}$
& $\eta_L$
& $c_L=a_L$
& $|c_L|=\Theta(1)$ \\
\hline
$L^{-1/2}$
& $\eta_c$
& $\eta_cL^{-1/2}$
& $O((1+\eta_c)L^{-1/2})$
& $O(1+\eta_c)$ \\

$L^{-1}$
& $\eta_cL$
& $\eta_c$
& $O(L^{-3/2}+\eta_cL^{-1})$
& $O(L^{-1/2}+\eta_c)$ \\
\hline
\end{tabular}
\end{table}
The sharper tied rate relies on cancellation across layers beyond what uniform local bounds alone provide. Indeed, \eqref{eq:app-sign-interaction-Lipschitz-bound} gives only the triangle-inequality scale $O(|c_L|Lb_L)$, which vanishes when $c_L=a_L=b_L=L^{-1}$ but not under $L^{-1/2}$ scaling. For the latter, we assume an orthogonality structure analogous to the Gaussian cross-term cancellation established for the SGD one-update dynamics in Lemma~\ref{lem:app-train-second-forward-Gaussian-cross-terms}, leading to second-moment rather than linear accumulation across depth. The resulting scaling agrees with the empirical decay in Section~\ref{sec:experiments} and Figure~\ref{fig:interaction-depth}. Proving the corresponding cancellation for sign-normalized or Adam updates remains an open direction.

\section{Experimental Details and Additional Results}
\label{app:experimental-details}

This appendix provides the experimental setup and additional results
for Section~\ref{sec:experiments}. The main text reports training and
C4-en validation results at width $n=128$. Here we report additional
experiments at widths $n=256$ and $n=384$.

\subsection{Experimental Setup}
\label{app:experimental-setup}

\paragraph{Models and data.}
All experiments use standard dense Transformers with multi-head
self-attention and normalization. We primarily follow the setup of
\citet{dey2025completep} and consider both Depth-$\mu$P and CompleteP
residual parameterizations. We train models with depths
$L\in\{4,16,64,128\}$ and widths $n\in\{128,256,384\}$ using AdamW on the
English subset of C4. Each run uses a $1$B-token training budget, and
we evaluate on the full C4-en validation split. Within each depth, width,
and residual parameterization, all interaction variants use the same
backbone, optimization setup, and data budget.

\paragraph{Interaction variants.}
For sequential blocks, the MLP input is
$H_\ell=X_\ell+c_L\mathcal A_\ell(X_\ell)$. We compare the tied choice
$c_L=a_L$, explicitly parallel blocks ($c_L=0$), and independent fixed
coefficients $c_L=\Theta(1)$. For adaptive interaction, we replace $c_L$
with an input-dependent gate that acts only on the attention contribution
to the MLP input,
\begin{equation}
    g_\ell(X_\ell)=\sigma_g(X_\ell W_{g,\ell}^{\top}),
    \qquad
    H_\ell=X_\ell+g_\ell(X_\ell)\odot\mathcal A_\ell(X_\ell).
    \label{eq:adaptive-interaction-gate}
\end{equation}
The learned gate projection $W_{g,\ell}$ follows the $\mu$P
parameterization for hidden-layer weights, including the initialization
and learning-rate scaling in Table~1 of \citet{dey2025completep}.
The three gate variants use the same projection architecture and differ
only in the elementwise activation $\sigma_g$. Sigmoid restricts the
gate coefficients to $(0,1)$, while SiLU and the identity activation
used by the linear gate permit both signs.

\paragraph{Training configuration.}
The shared training configuration is summarized in
Table~\ref{tab:app-hparams}. We hold the base learning-rate schedule fixed
across widths and depths and apply the parameter-wise scaling prescribed by
Depth-$\mu$P or CompleteP. The base width and depth in the table are the
reference dimensions for the parameterization.

\begin{table}[ht]
\centering
\caption{
Training hyperparameters shared across experiments, primarily following \citep{dey2025completep} for both CompleteP and Depth-$\mu$P scaling.
}
\label{tab:app-hparams}
\small
\begin{tabular}{lc}
\hline
\textbf{Hyperparameter} & \textbf{Value} \\
\hline
Optimizer & AdamW \\
Peak learning rate & \(6\times 10^{-4}\) \\
Min.\ learning rate & \(6\times 10^{-5}\) \\
LR schedule & linear warmup + cosine decay \\
Warmup & \(152\) steps \\
Adam \((\beta_1,\beta_2)\) & \((0.9,\,0.95)\) \\
Adam \(\varepsilon\) & \(10^{-12}\) \\
Weight decay & \(0.1\) (matrices only) \\
Gradient clip & \(1.0\) \\
Dropout & \(0\) \\
Bias & none \\
Context length & \(512\) \\
Per-GPU batch size & \(16\) \\
Number of GPUs & \(8\) \\
Gradient accumulation & \(1\) \\
Tokens per step & \(65{,}536\) \\
Token budget & \(1\)B \\
Training steps & \(15{,}259\) \\
Precision & bfloat16 \\
Base width / base depth & \(128\) / \(1\) \\
Init.\ std & \(0.02\) \\
Reference seed & \(1335,1336,1337\) \\
\hline
\end{tabular}
\end{table}

\paragraph{Interaction measurement.}
We use the normalized accumulated-interaction measure defined in
Section~\ref{sec:preliminaries}. Unless otherwise stated, interaction
statistics are evaluated at the indicated training checkpoints using the
same models as the corresponding performance experiments.

\subsection{Width Robustness at \texorpdfstring{$n=256$ and $n=384$}{n=256 and n=384}}
\label{app:width-robustness}

We report interaction scaling, tied sequential versus parallel
performance, and gate dynamics at width $n=256$. The fixed-coefficient
and adaptive-gate performance comparisons cover both widths
$n\in\{256,384\}$. All performance comparisons report training and
C4-en validation perplexity.

\begin{figure*}[t]
    \centering

    \begin{minipage}[t]{0.32\textwidth}
        \centering
        \includegraphics[width=\linewidth]
        {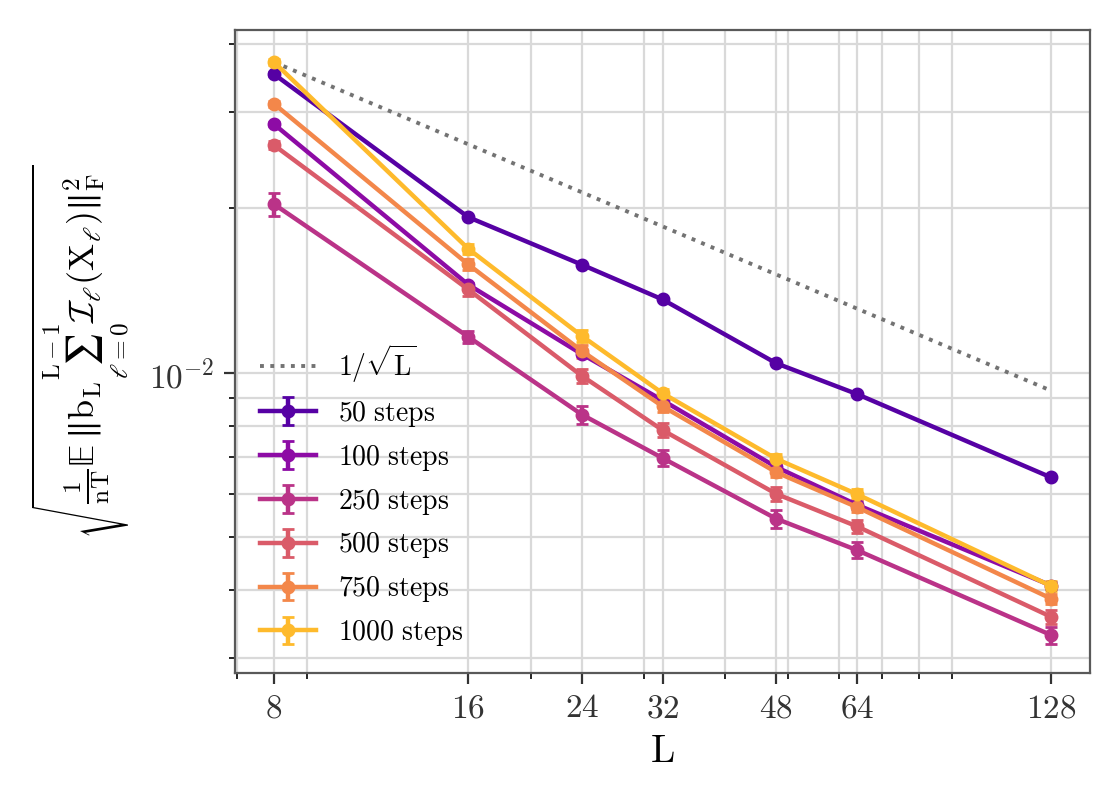}
        \par\small (a) Depth-$\mu$P, tied interaction
    \end{minipage}
    \hfill
    \begin{minipage}[t]{0.32\textwidth}
        \centering
        \includegraphics[width=\linewidth]
        {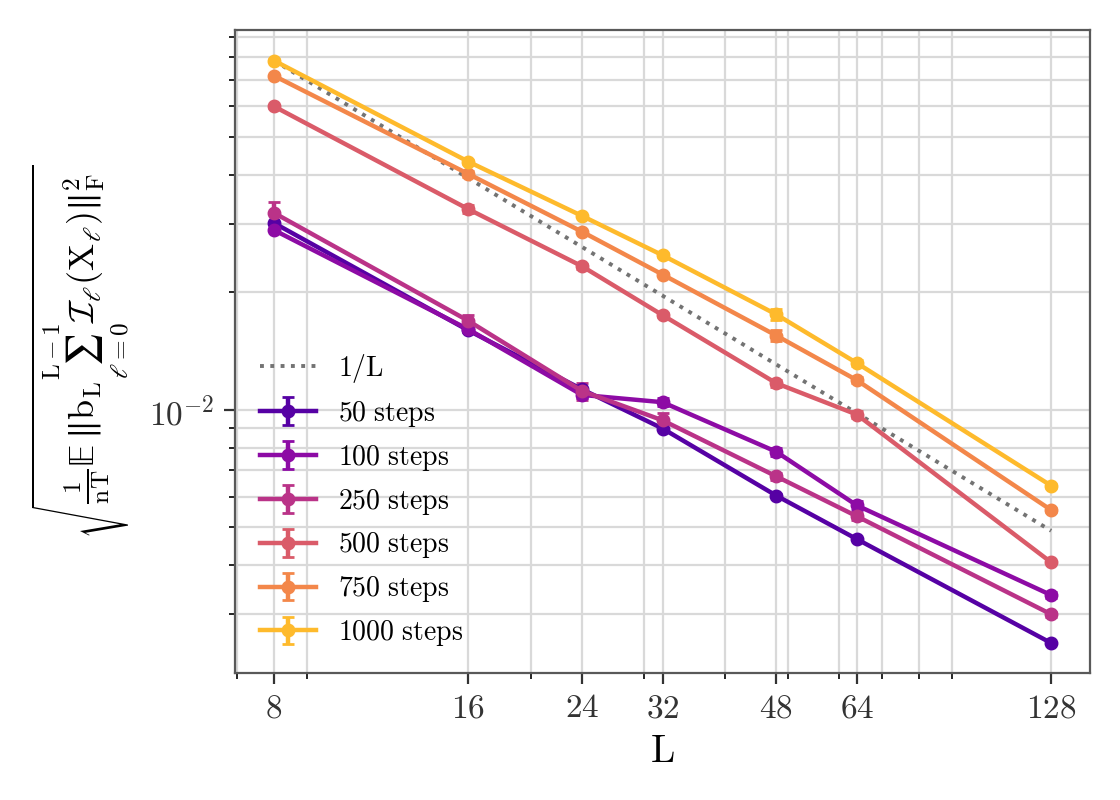}
        \par\small (b) CompleteP, tied interaction
    \end{minipage}
    \hfill
    \begin{minipage}[t]{0.32\textwidth}
        \centering
        \includegraphics[width=\linewidth]{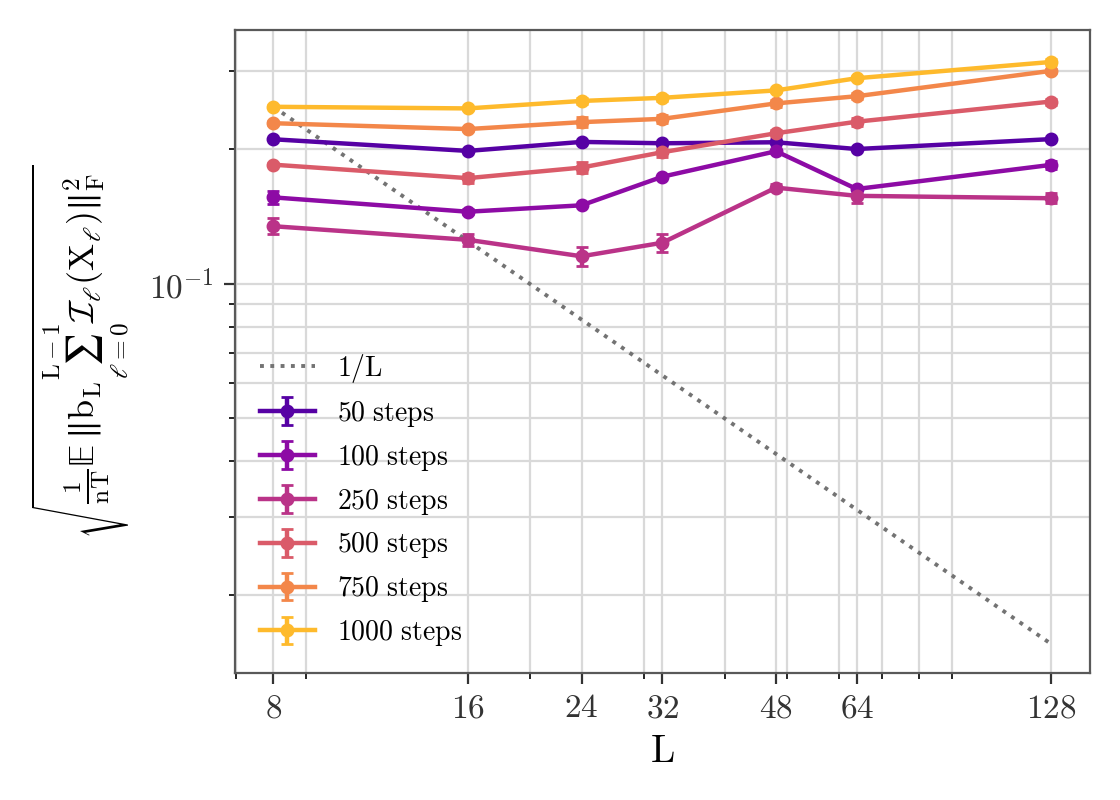}
        \par\small (c) Independent $c_L=\Theta(1)$
    \end{minipage}

    \caption{
        \textbf{Interaction scaling at width $n=256$.}
        Accumulated attention-to-MLP interaction across model depths and
        training checkpoints for the tied and independent choices of $c_L$.
    }
    \label{fig:app-w256-interaction}
\end{figure*}

\paragraph{Interaction scaling.}
Figure~\ref{fig:app-w256-interaction} shows the accumulated interaction
across model depths and training checkpoints at width $n=256$. Once
training begins, the tied interaction decreases approximately as
$L^{-1/2}$ under Depth-$\mu$P and $L^{-1}$ under CompleteP, consistent
with the width-$128$ results in Figure~\ref{fig:interaction-depth}.
With an independent coefficient $c_L=\Theta(1)$, the measured
interaction remains substantial across the tested depths.

\begin{figure*}[t]
    \centering

    \begin{minipage}[t]{0.48\textwidth}
        \centering
        \includegraphics[width=\linewidth]
        {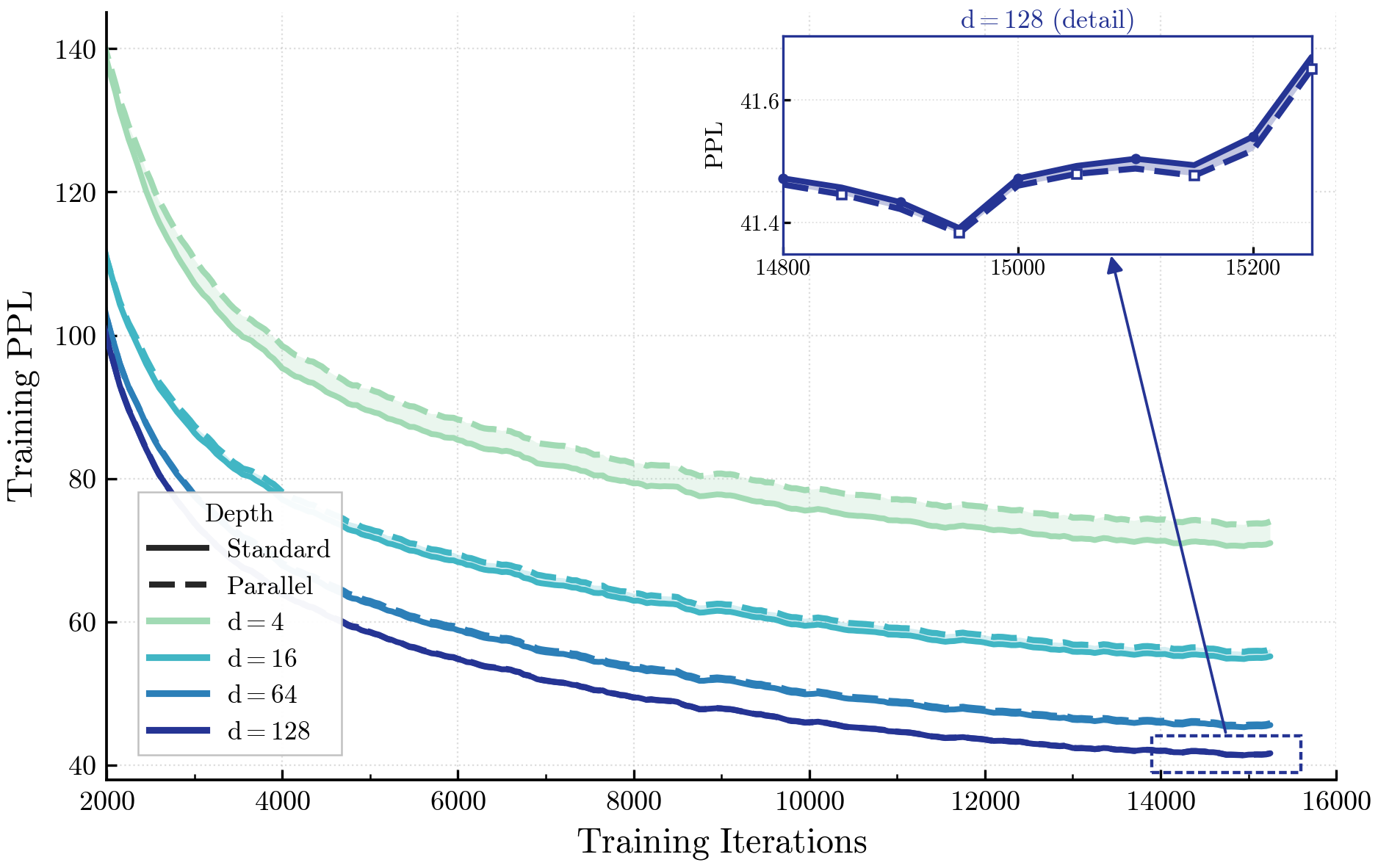}
        \par\small (a) Training perplexity
    \end{minipage}
    \hfill
    \begin{minipage}[t]{0.48\textwidth}
        \centering
        \includegraphics[width=\linewidth]
        {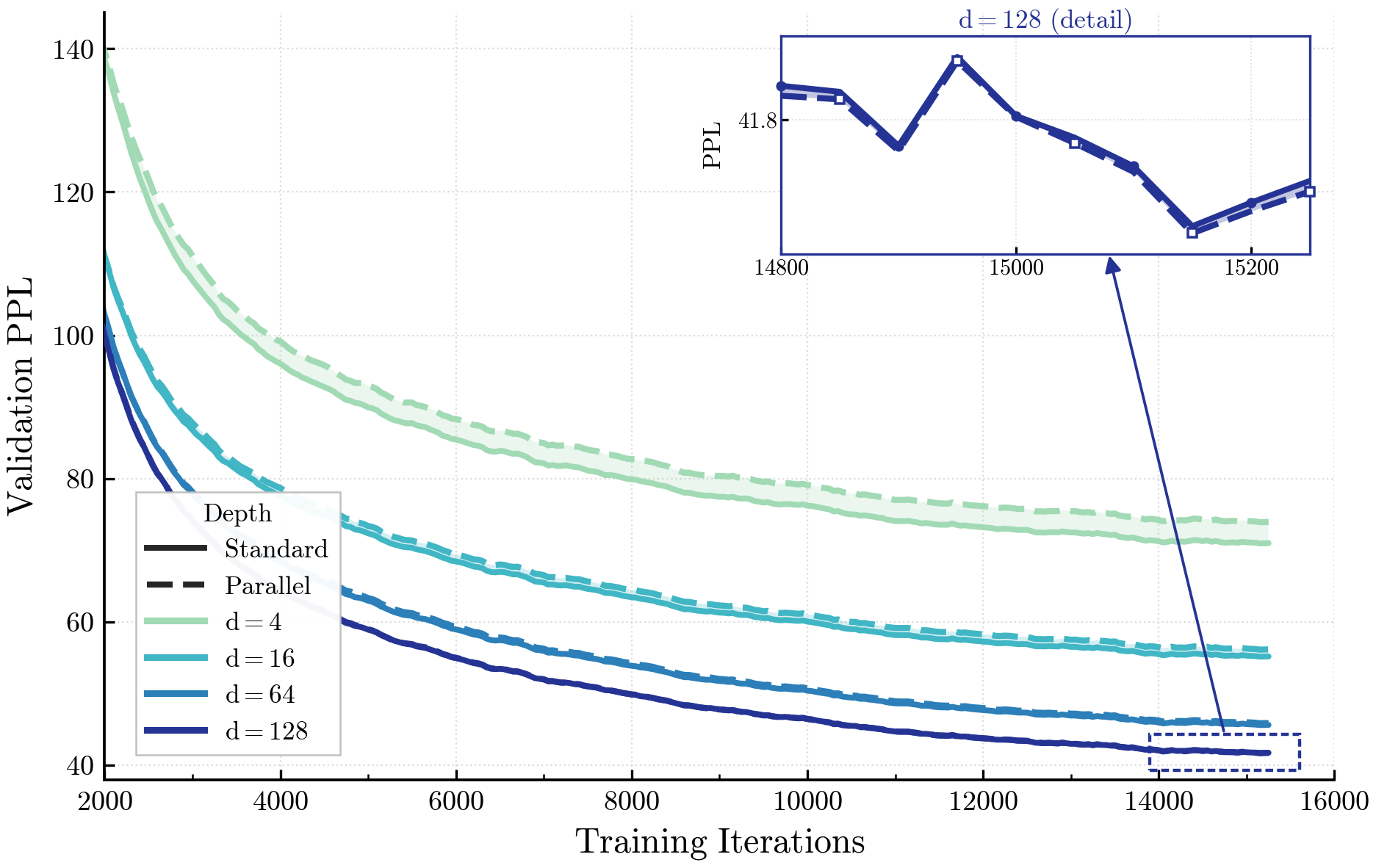}
        \par\small (b) Validation perplexity
    \end{minipage}

    \caption{
        \textbf{Tied sequential versus parallel blocks at width $n=256$.}
        Training and C4-en validation perplexity across model depths.
    }
    \label{fig:app-w256-tied-parallel}
\end{figure*}

\paragraph{Tied sequential versus parallel blocks.}
Figure~\ref{fig:app-w256-tied-parallel} compares the tied sequential model
with the parallel variant ($c_L=0$) at width $n=256$. The tied model's
advantage is most visible at shallow depths, and the gap narrows with
depth in both training and validation, as at width $n=128$.

\begin{figure*}[t]
    \centering
    \begin{minipage}[t]{0.48\textwidth}
        \centering
        \includegraphics[width=\linewidth]
        {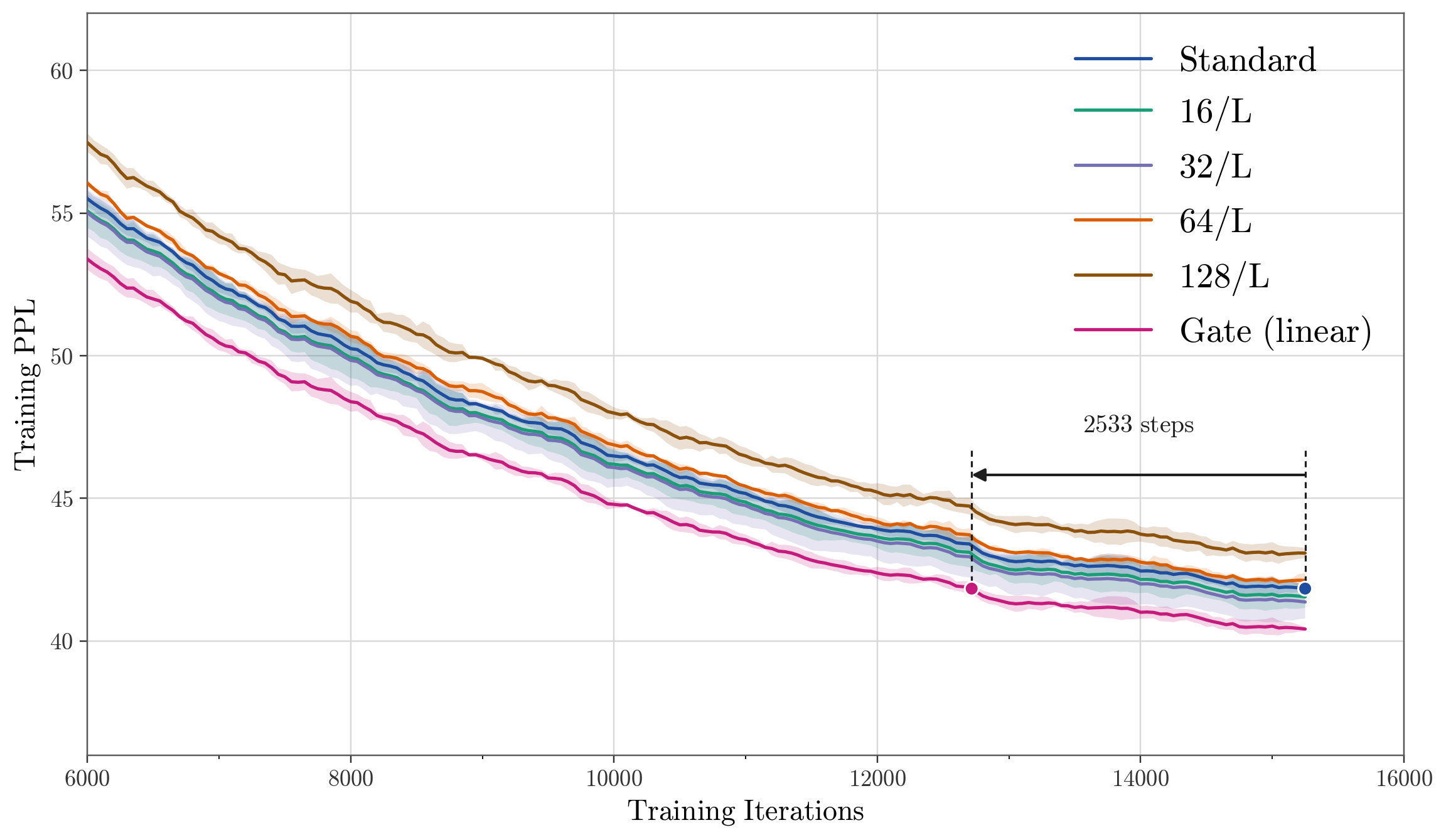}
        \par\small (a) Training, $n=256$
    \end{minipage}
    \hfill
    \begin{minipage}[t]{0.48\textwidth}
        \centering
        \includegraphics[width=\linewidth]
        {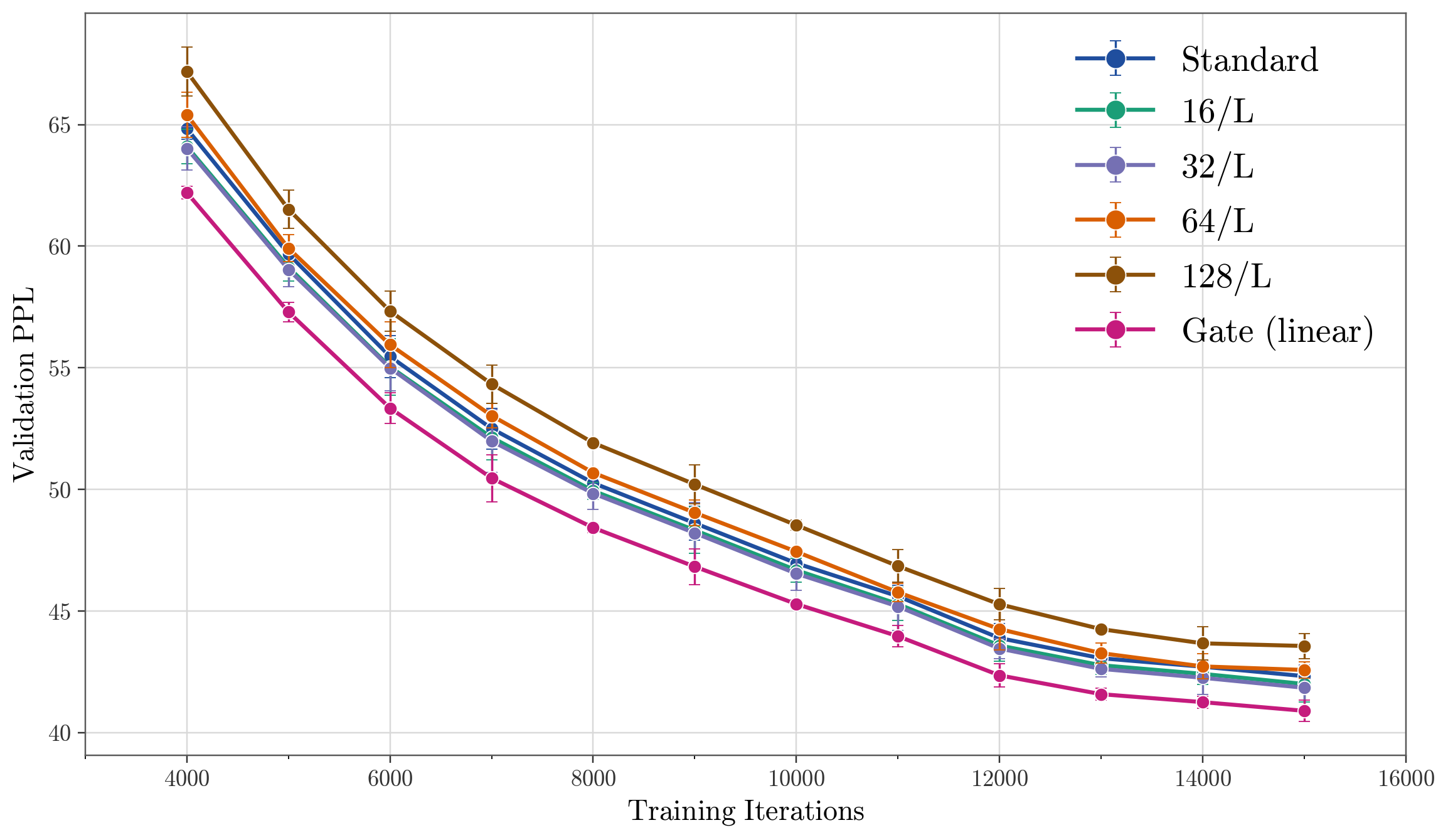}
        \par\small (b) Validation, $n=256$
    \end{minipage}

    \par\medskip
    \begin{minipage}[t]{0.48\textwidth}
        \centering
        \includegraphics[width=\linewidth]
        {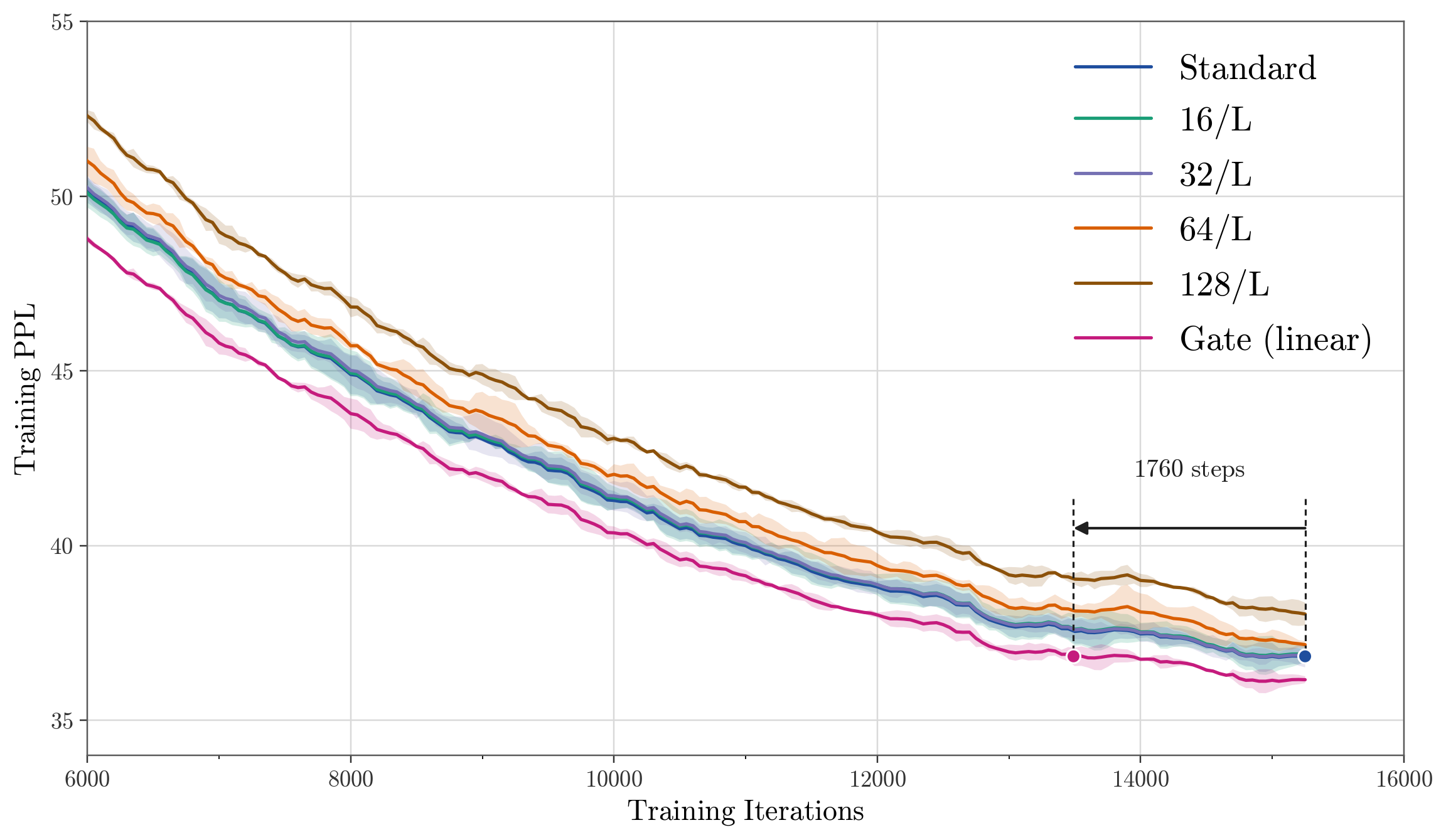}
        \par\small (c) Training, $n=384$
    \end{minipage}
    \hfill
    \begin{minipage}[t]{0.48\textwidth}
        \centering
        \includegraphics[width=\linewidth]
        {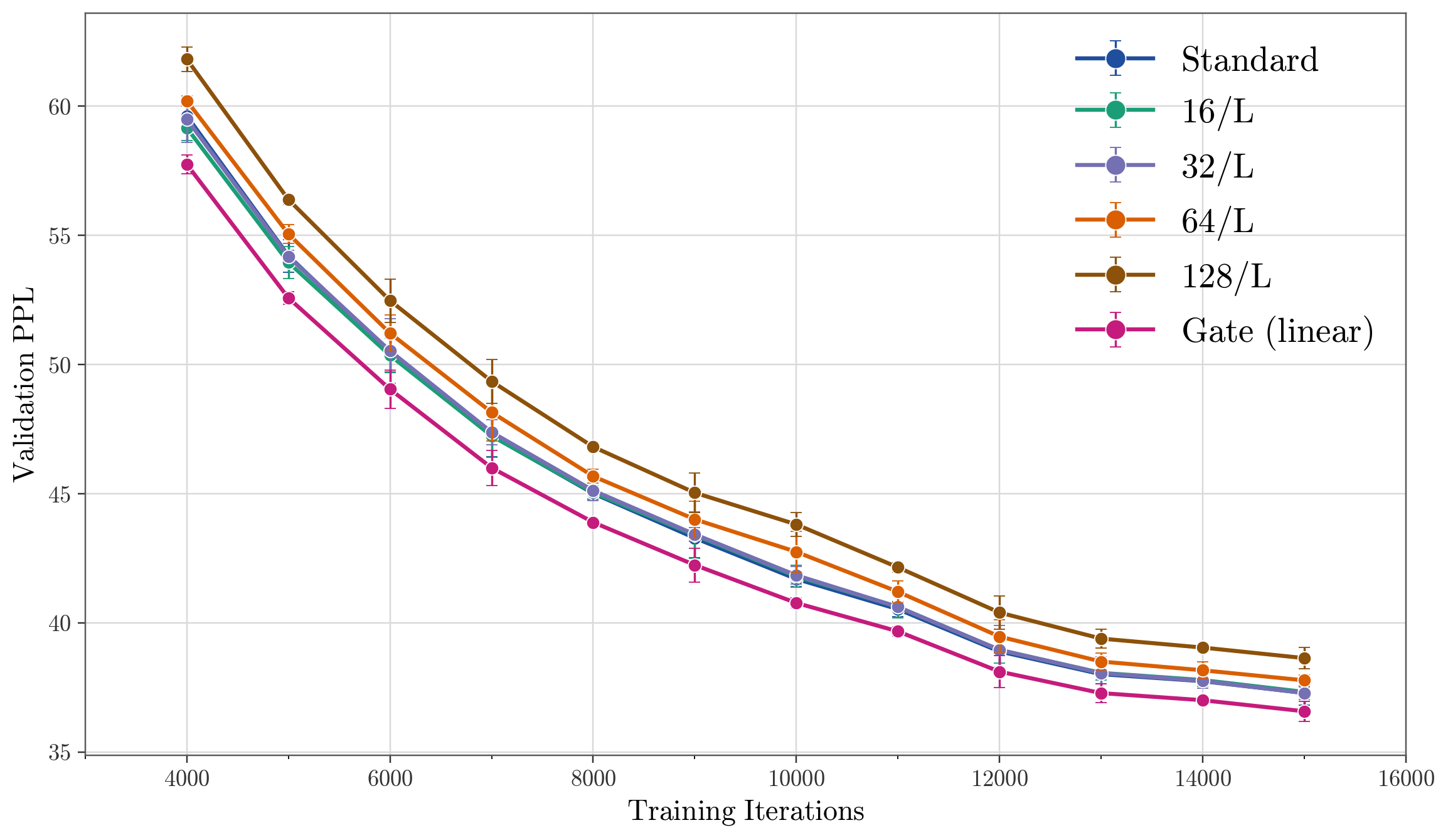}
        \par\small (d) Validation, $n=384$
    \end{minipage}
    \caption{
        \textbf{Fixed interaction coefficients at widths $n=256$ and
        $n=384$.} Training and C4-en validation perplexity for the tied
        baseline and the fixed-coefficient sweep at depth $L=128$.
    }
    \label{fig:app-width-fixed-interaction}
\end{figure*}

\paragraph{Fixed interaction coefficients.}
Figure~\ref{fig:app-width-fixed-interaction} compares the tied baseline
with fixed coefficients $c_L=x/L$ for $x\in\{16,32,64,128\}$ at depth
$L=128$ and widths $n\in\{256,384\}$. Suitable fixed coefficients improve
performance over the tied baseline, but the gains are sensitive to the
interaction strength. Overly strong interaction can degrade performance.

\begin{figure*}[t]
    \centering
    \begin{minipage}[t]{0.48\textwidth}
        \centering
        \includegraphics[width=\linewidth]
        {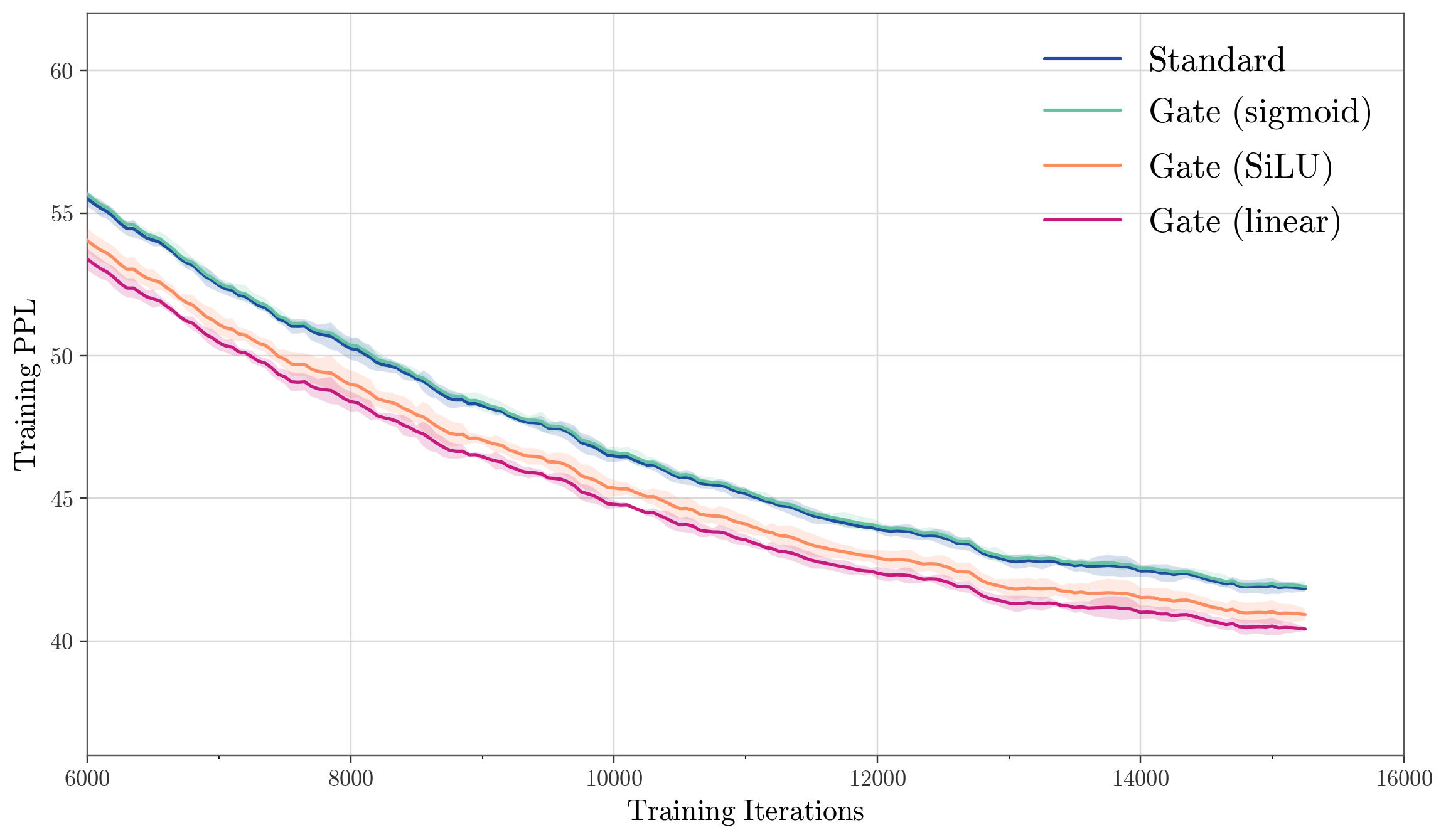}
        \par\small (a) Training, $n=256$
    \end{minipage}
    \hfill
    \begin{minipage}[t]{0.48\textwidth}
        \centering
        \includegraphics[width=\linewidth]
        {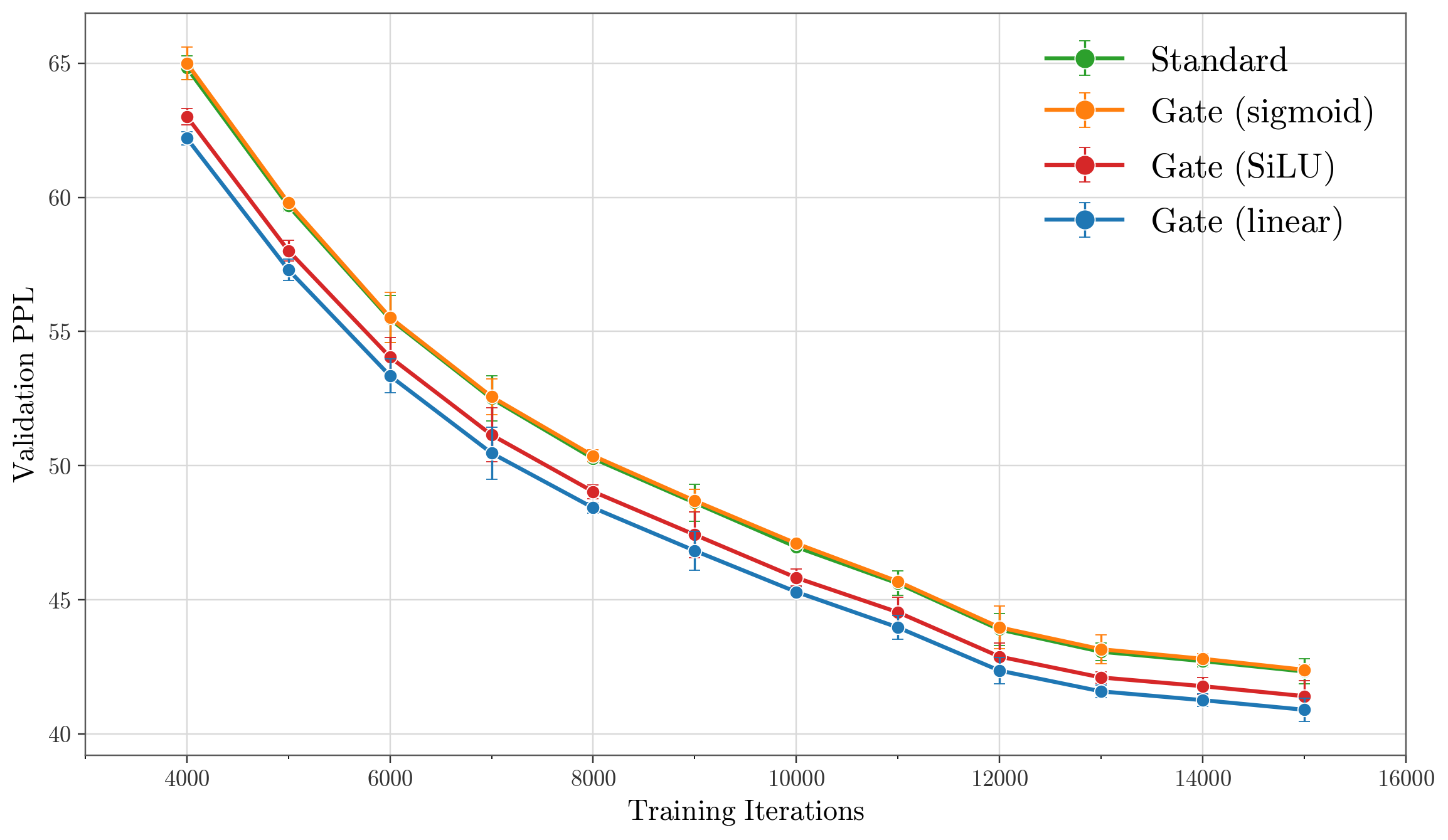}
        \par\small (b) Validation, $n=256$
    \end{minipage}

    \par\medskip
    \begin{minipage}[t]{0.48\textwidth}
        \centering
        \includegraphics[width=\linewidth]
        {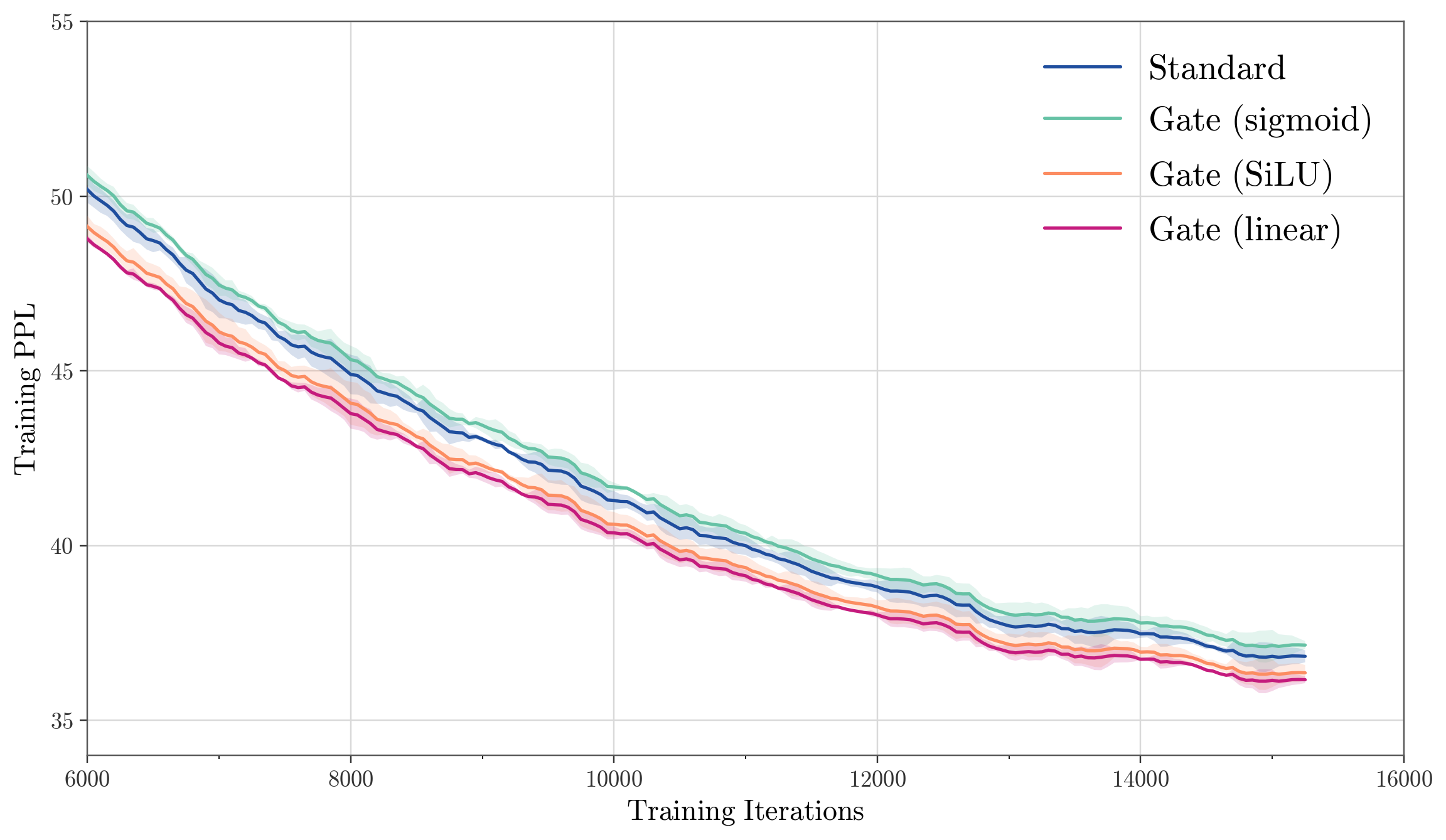}
        \par\small (c) Training, $n=384$
    \end{minipage}
    \hfill
    \begin{minipage}[t]{0.48\textwidth}
        \centering
        \includegraphics[width=\linewidth]
        {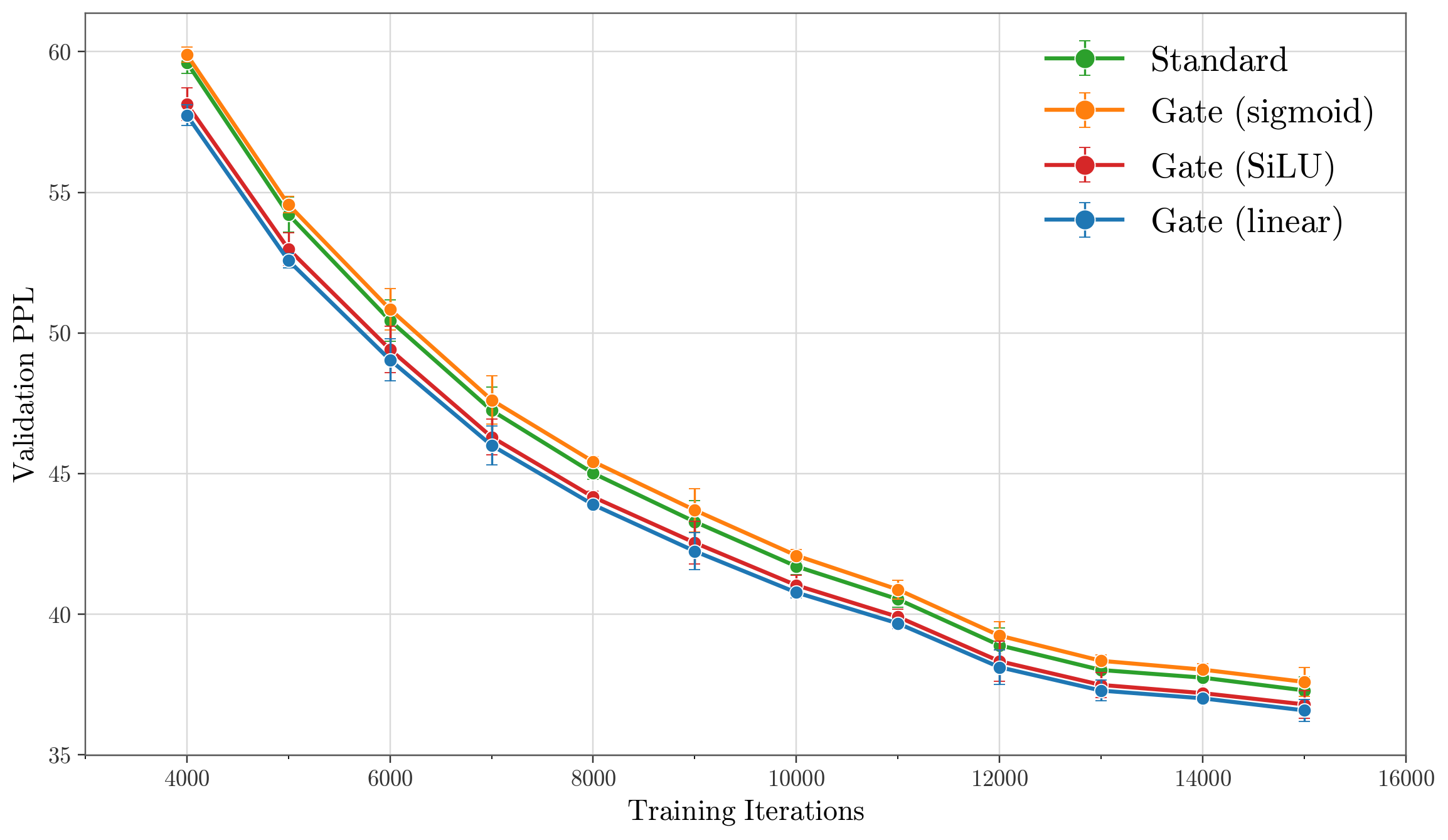}
        \par\small (d) Validation, $n=384$
    \end{minipage}
    \caption{
        \textbf{Adaptive interaction gates at widths $n=256$ and $n=384$.}
        Training and C4-en validation perplexity for the tied baseline
        and the sigmoid, SiLU, and linear gates at depth $L=128$.
    }
    \label{fig:app-width-adaptive-interaction}
\end{figure*}

\paragraph{Adaptive interaction gates.}
Figure~\ref{fig:app-width-adaptive-interaction} compares sigmoid, SiLU,
and linear gates with the tied baseline at depth $L=128$ and widths
$n\in\{256,384\}$. At $n=256$, the signed SiLU and linear gates
outperform the positive-only sigmoid gate, reproducing the ordering
observed at $n=128$. At $n=384$, SiLU and linear gates retain gains over
the tied baseline, while the sigmoid gate yields negligible gains.

\begin{figure*}[t]
    \centering

    \begin{minipage}[t]{0.46\textwidth}
        \centering
        \includegraphics[width=\linewidth]
        {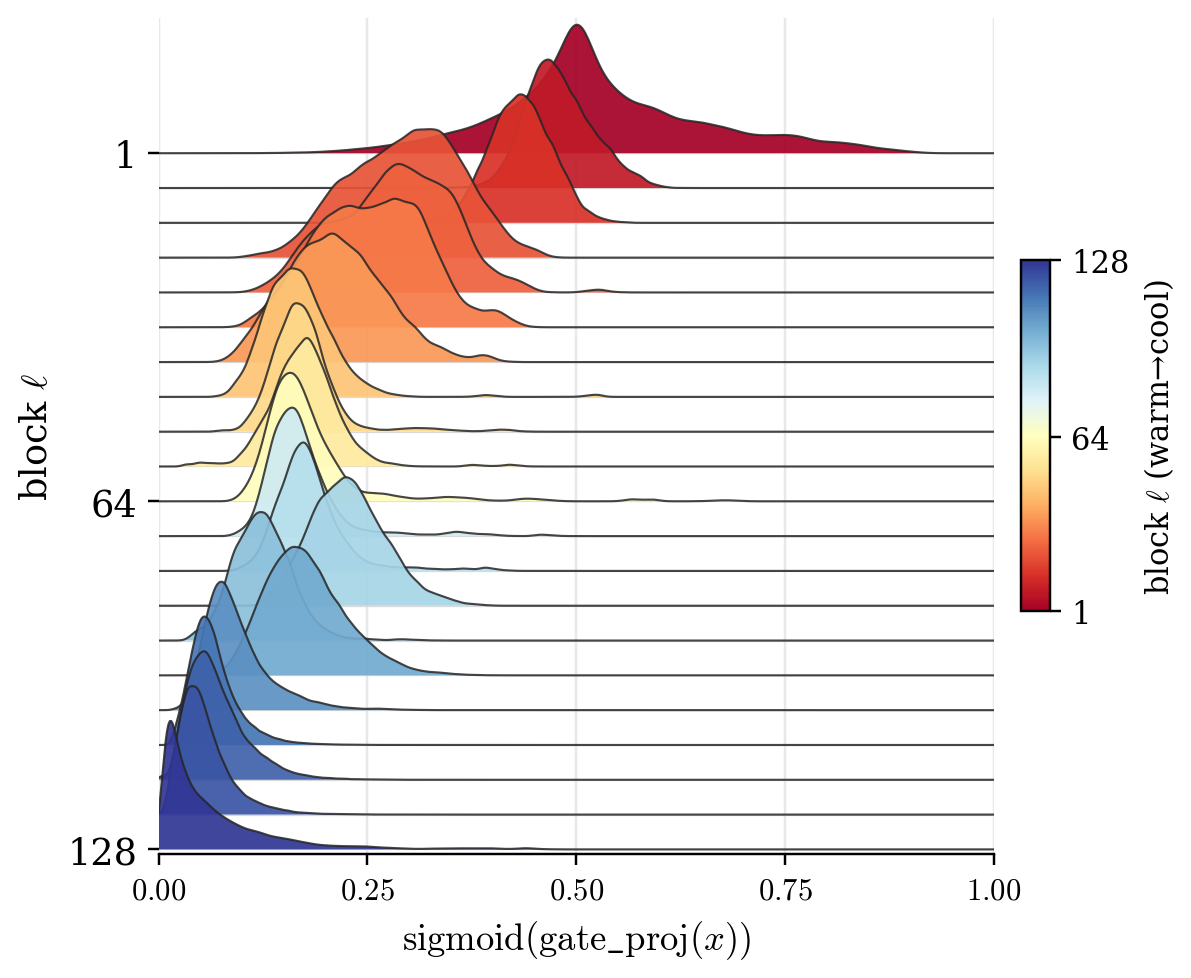}
        \par\small (a) Sigmoid: blocks
    \end{minipage}
    \hfill
    \begin{minipage}[t]{0.46\textwidth}
        \centering
        \includegraphics[width=\linewidth]
        {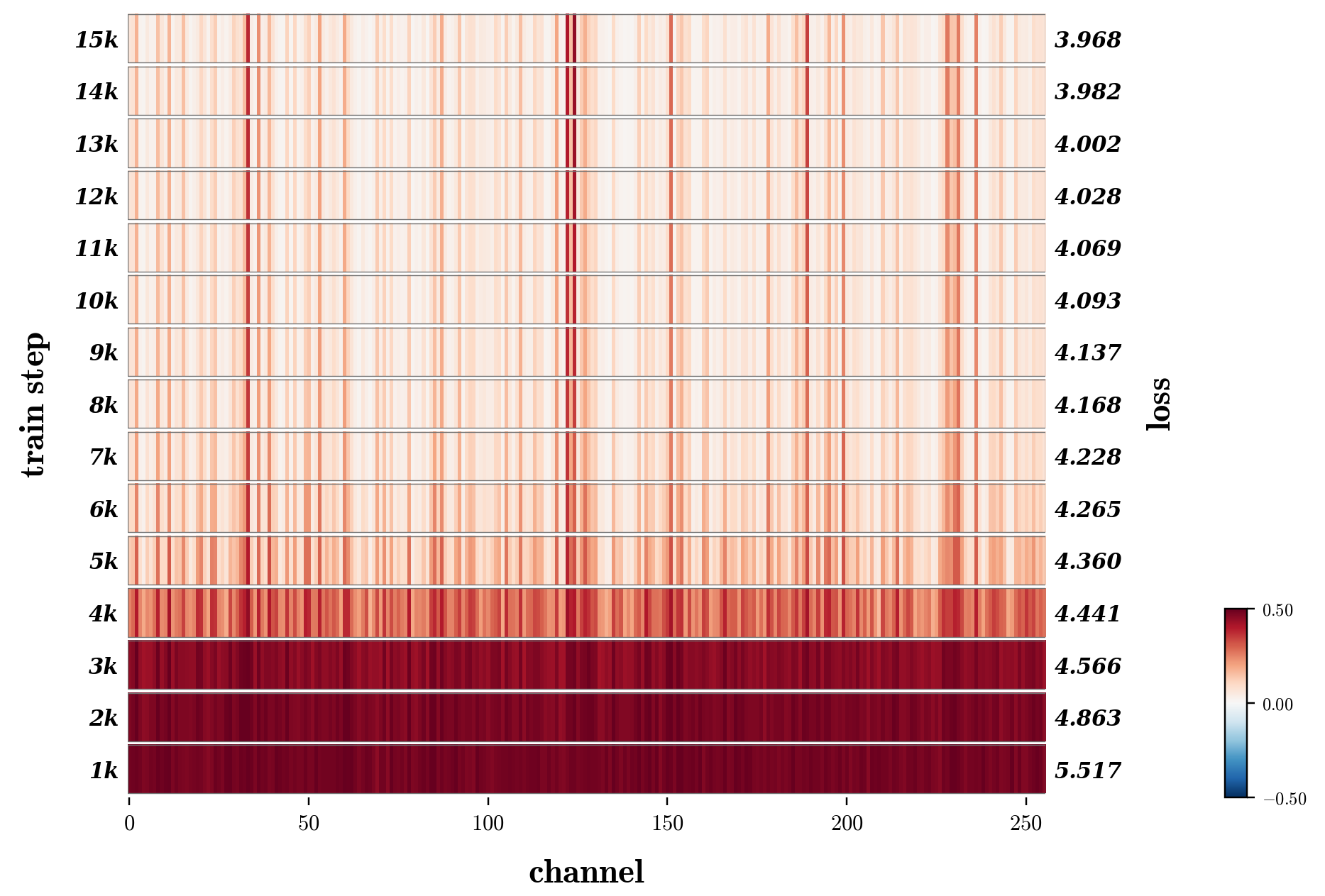}
        \par\small (b) Sigmoid: training
    \end{minipage}

    \par\medskip

    \begin{minipage}[t]{0.46\textwidth}
        \centering
        \includegraphics[width=\linewidth]
        {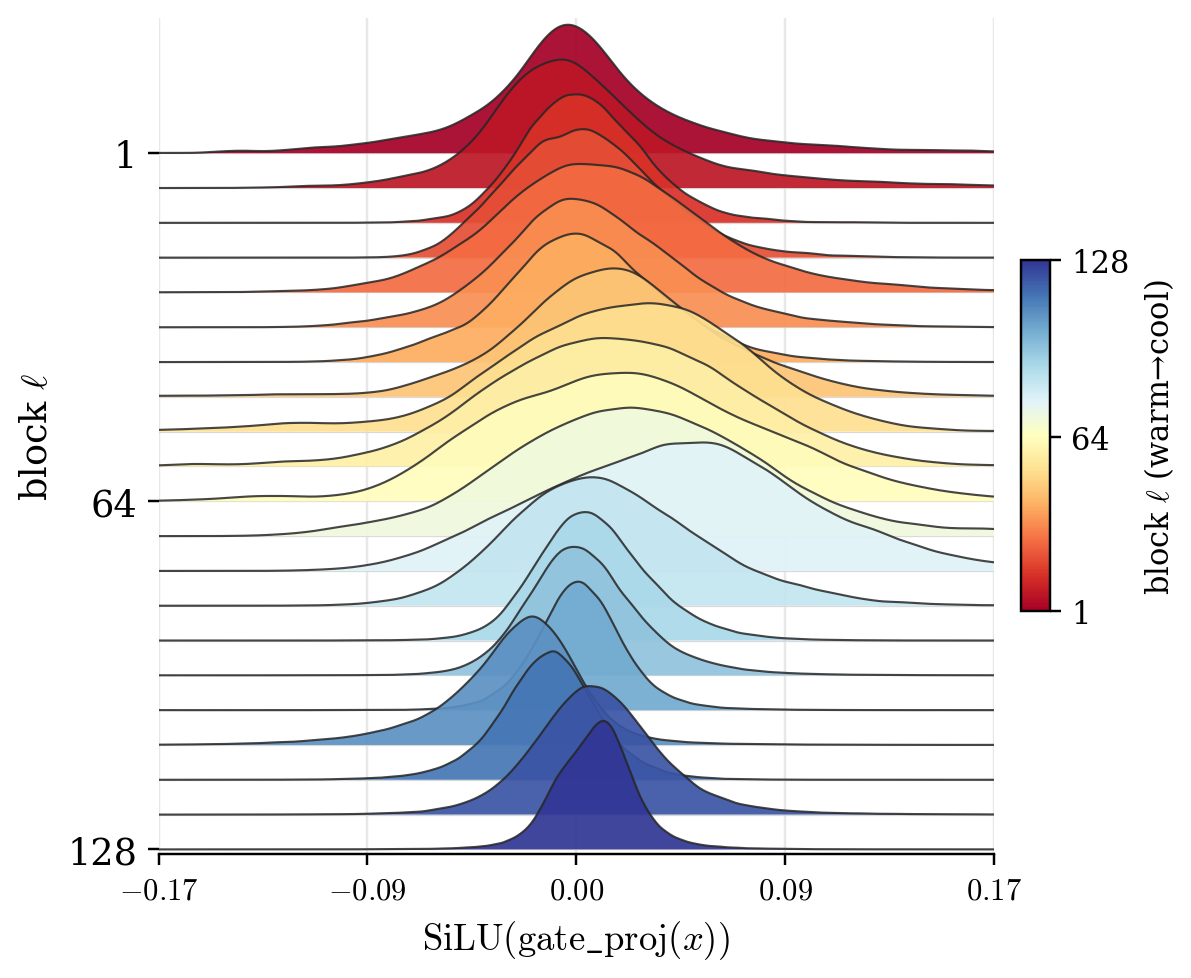}
        \par\small (c) SiLU: blocks
    \end{minipage}
    \hfill
    \begin{minipage}[t]{0.46\textwidth}
        \centering
        \includegraphics[width=\linewidth]
        {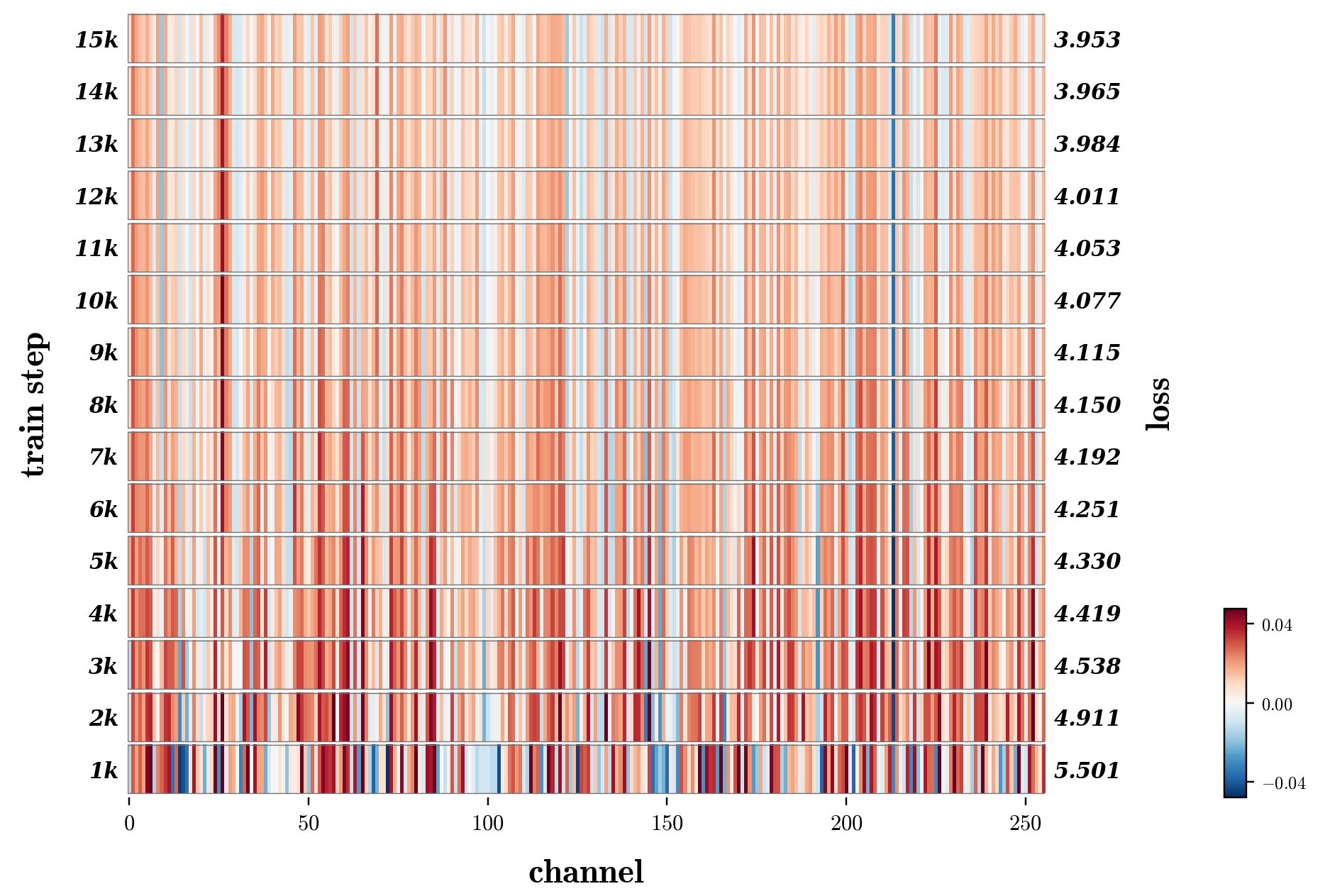}
        \par\small (d) SiLU: training
    \end{minipage}

    \caption{
        \textbf{Adaptive gate dynamics at width $n=256$ and depth $L=128$.}
        Sigmoid gates increasingly concentrate near zero in deeper blocks and
        later training, whereas SiLU gates retain substantial positive and
        negative values across blocks and checkpoints.
    }
    \label{fig:app-w256-gate-dynamics}
\end{figure*}

\paragraph{Adaptive interaction across blocks and training.}
Figure~\ref{fig:app-w256-gate-dynamics} shows how gate values vary
across blocks and training checkpoints at width $n=256$. As at width
$n=128$, sigmoid gate values concentrate near zero in deeper blocks
and later in training, reducing the attention contribution to the MLP
input. SiLU gates retain substantial positive and negative values
across blocks and checkpoints.

\paragraph{Summary.}
The width-$256$ diagnostics reproduce the interaction scaling, the
narrowing tied--parallel gap, and the gate dynamics observed at width
$n=128$. Across the larger-width performance comparisons, gains from
fixed coefficients are sensitive to interaction strength, and SiLU
and linear gates retain gains over the tied baseline at width $n=384$.

\end{document}